\documentclass[10pt,letterpaper]{article}
\usepackage[margin=0.9in]{geometry}
\usepackage[T1]{fontenc}
\usepackage{lmodern}
\usepackage{graphicx,amsmath,amssymb,booktabs,etoolbox}
\usepackage[numbers,sort&compress]{natbib}
\usepackage[hyphens]{url}
\usepackage[shortlabels,inline]{enumitem}
\usepackage[font=footnotesize,skip=3pt,subrefformat=parens]{subcaption}

\usepackage{colortbl}
\usepackage{siunitx}
\usepackage[dvipsnames]{xcolor}

\usepackage{caption} 

\usepackage{microtype}

\makeatletter
\renewcommand\paragraph{\@startsection{paragraph}{4}{\z@}{0pt}{-1em}{\normalfont\normalsize\bfseries}}
\makeatother

\usepackage{multirow}
\usepackage{makecell}
\usepackage{tabularx}
\usepackage{pifont}
\usepackage{xspace}

\usepackage{tcolorbox}
\tcbuselibrary{skins}
\definecolor{findingbg}{HTML}{F5F7FA}
\definecolor{findingborder}{HTML}{506681}
\newcounter{finding}
\newtcolorbox{findingbox}{enhanced,colback=findingbg,colframe=findingborder,boxrule=0.65pt,arc=3pt,left=6pt,right=6pt,top=5pt,bottom=5pt,boxsep=0pt,before skip=7pt,after skip=7pt,shadow={0pt}{0pt}{0pt}{fill=white}}
\newcommand{\finding}[1]{\refstepcounter{finding}\begin{findingbox}\textbf{\textit{Finding \thefinding:}} #1\end{findingbox}}

\newcommand{\method}{ProSeek-Bench\xspace}
\definecolor{markyes}{HTML}{2E9E4F}
\definecolor{markpartial}{HTML}{8A8F98}
\definecolor{markno}{HTML}{D93A2B}
\newcommand{\cmark}{\textcolor{markyes}{\ding{51}}}
\newcommand{\pmark}{\textcolor{markpartial}{\ding{51}}}
\newcommand{\xmark}{\textcolor{markno}{\ding{55}}}

\AtEndPreamble{
    \crefname{section}{Sec.}{Secs.}
    \Crefname{section}{Sec.}{Secs.}
    \crefname{subsection}{Sec.}{Secs.}
    \Crefname{subsection}{Sec.}{Secs.}
    \crefname{subsubsection}{Sec.}{Secs.}
    \Crefname{subsubsection}{Sec.}{Secs.}
}

\usepackage{titlesec}
\usepackage{fancyhdr}
\usepackage{placeins,listings,needspace}
\definecolor{reportblue}{HTML}{234A88}
\definecolor{reportpale}{HTML}{F1F7FC}
\usepackage[breaklinks,colorlinks,linkcolor=reportblue,citecolor=reportblue,urlcolor=reportblue]{hyperref}
\usepackage[capitalize]{cleveref}
\hypersetup{pdftitle={ProSeek-Bench: Do Mobile Agents Know What to Seek and When to Proact?},pdfauthor={Jie Yin, Mu Qiao, Sitong Gong, Zhiyi Gong, Chengyi Wang, Lu Zhang, Huchuan Lu, Yunzhi Zhuge}}
\titleformat{\section}{\large\rmfamily\bfseries}{\thesection}{1em}{}
\titleformat{\subsection}{\normalsize\rmfamily\bfseries}{\thesubsection}{0.8em}{}
\titleformat{\subsubsection}{\normalsize\rmfamily\bfseries}{\thesubsubsection}{0.8em}{}
\titlespacing*{\section}{0pt}{2.2ex plus .5ex}{1ex}
\titlespacing*{\subsection}{0pt}{1.8ex plus .4ex}{.7ex}
\renewcommand{\topfraction}{0.9}

\renewcommand{\textfraction}{0.08}

\newcommand{\paperauthors}{%
Jie Yin\textsuperscript{*}\quad Mu Qiao\textsuperscript{*}\quad Sitong Gong\textsuperscript{*}\quad Zhiyi Gong\\[3pt]
Chengyi Wang\quad Lu Zhang\quad Huchuan Lu\quad Yunzhi Zhuge\textsuperscript{\textdagger}}
\newcommand{\paperaffiliations}{IIAU Lab, Dalian University of Technology}
\newcommand{\papercontributions}{\textsuperscript{*}Equal contribution.\quad\textsuperscript{\textdagger}Corresponding author.}

\begin{document}
\thispagestyle{plain}
\raggedbottom
\begin{tcolorbox}[enhanced,colback=reportpale,colframe=reportpale,boxrule=0pt,arc=7pt,left=12pt,right=12pt,top=10pt,bottom=10pt,boxsep=0pt,before skip=0pt,after skip=0pt]
\begingroup
\setlength{\parskip}{0pt}
\begin{center}
{\sffamily\bfseries\fontsize{19}{23}\selectfont\color{reportblue}\raisebox{-0.22\height}{\includegraphics[height=1.55em]{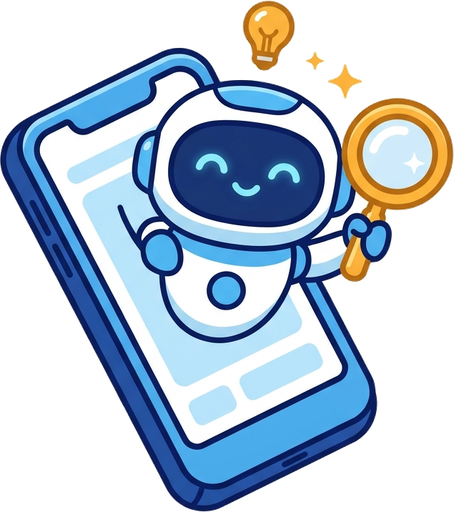}}\hspace{0.25em}ProSeek-Bench\par}
\vspace{5pt}
{\rmfamily\bfseries\fontsize{17}{21}\selectfont
Do Mobile Agents Know What to Seek\\
and When to Proact?\par}
\vspace{12pt}
{\fontsize{10.5}{13}\selectfont\paperauthors\par}
\vspace{7pt}
{\small\paperaffiliations\par}
\vspace{4pt}
{\footnotesize\color{black!65}\papercontributions\par}
\end{center}
\vspace{6pt}
{\centering\small\sffamily\bfseries\color{reportblue}ABSTRACT\par}
\vspace{6pt}
\renewenvironment{abstract}{\par\normalfont\normalsize}{\par}
\begin{abstract}
We propose \textbf{\method}, a benchmark for online need commitment that jointly evaluates implicit-need recognition, evidence acquisition, and intervention timing in proactive mobile assistance. To examine whether plausible need predictions translate into timely, evidence-supported assistance, we construct 373 replayable episodes across GUI-Only, Active, and Long-Term settings, pairing GUI streams with evolving, queryable user-specific phone worlds. This design distinguishes available facts from evidence the agent actually acquires. Without explicit requests, agents Search through read-only queries, Wait, or Commit proposals. Human-adjudicated references support nested Need–Time–Evidence scoring that checks whether proposals match a need, fall within option-specific intervention windows, and resolve decisive requirements with factual premises supported by evidence acquired before commitment. Across 13 multimodal models under a shared harness, the strongest achieves 61.0 Need F1 but only 42.6 Evidence F1, revealing failures beyond need recognition. Ablations show that Search particularly benefits Active episodes, while removing persistent state reduces Long-Term Evidence F1 by 63.9–78.2\% across four models. Models nevertheless continue to miss warranted opportunities and make unnecessary commitments. By connecting each proposal to its timing and acquired evidence, \method provides a diagnostic testbed for developing reliable proactive mobile agents.
\end{abstract}

\vspace{10pt}
{\color{black!20}\hrule height 0.35pt}
\vspace{6pt}
{\centering\footnotesize
\textsf{\textbf{Code}}\enspace
\href{https://github.com/DarlingYin/ProSeek-Bench}{\nolinkurl{ProSeek-Bench}}
\qquad \qquad \qquad \qquad 
\textsf{\textbf{Contact}}\enspace
\href{mailto:zgyz@dlut.edu.cn}{\nolinkurl{zgyz@dlut.edu.cn}}\par}
\endgroup
\end{tcolorbox}

\vspace{.6em}
\begin{center}
\includegraphics[width=\linewidth]{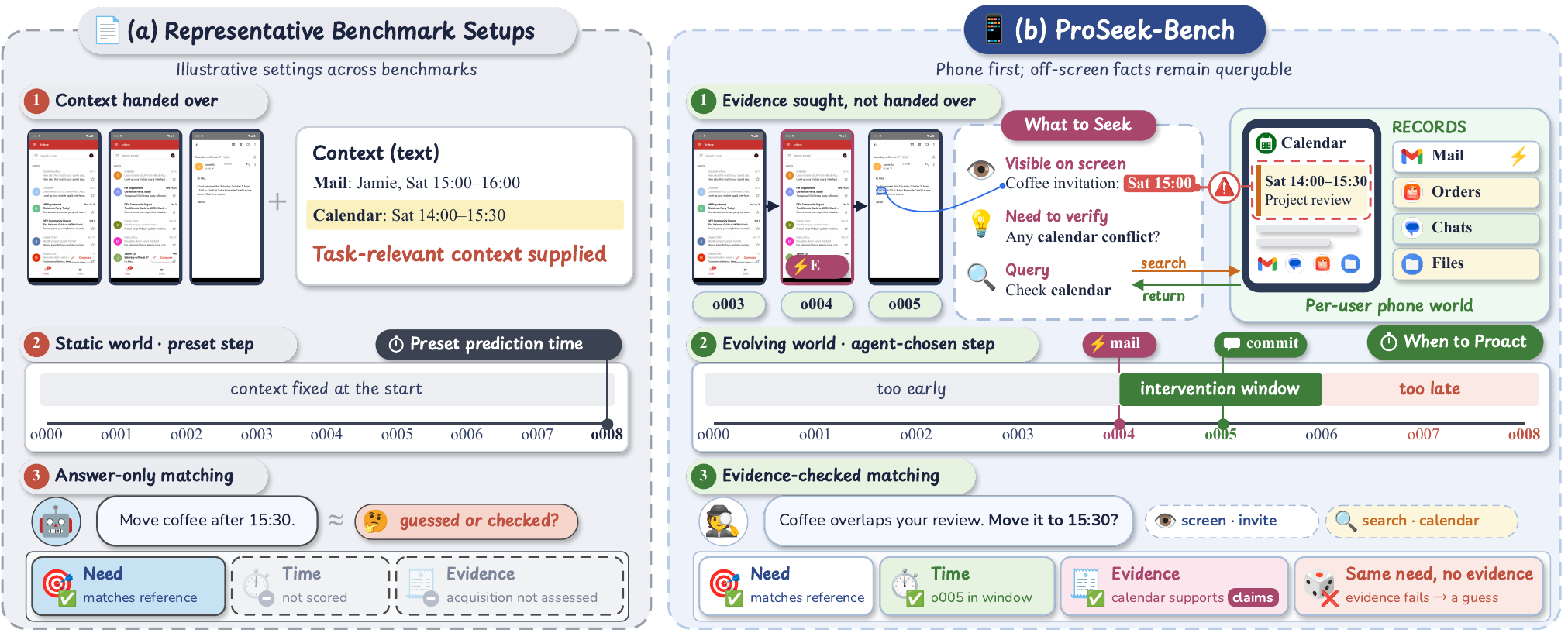}
\captionof{figure}{\textbf{Motivation for ProSeek-Bench.} (a) Representative setups supply context upfront, fix a step, and match answers only—leaving timing and guesses unchecked. (b) ProSeek-Bench models online need commitment in evolving worlds: agents query off-screen facts (\emph{What to Seek}), choose intervention windows (\emph{When to Proact}), and pass Need–Time–Evidence checks from acquired evidence.}
\label{fig:teaser}
\end{center}
\clearpage
\section{Introduction}
\label{sec:intro}

A need may remain unspoken, yet the opportunity to address it may not last.
During everyday phone use, GUI activity can signal unexpressed needs, while evolving circumstances can narrow the window for useful assistance. 
Multimodal mobile GUI agents have made substantial progress in interface grounding and cross-app task execution~\cite{gu2025uivenus,qin2025uitars,ye2025mobileagentv3,maiui}.
However, benchmarks such as AndroidWorld~\cite{rawles2025androidworld} and MobileWorld~\cite{kong2026mobileworld} still primarily evaluate the execution of user-specified tasks.
Providing proactive assistance requires agents to recognize opportunities beyond these explicit requests and judge whether and when offering help is warranted as user activity unfolds~\cite{chai2026pira,chen2026knowu,kong2026proactivemobile,yang2026fingertip}.

Existing proactive benchmarks examine implicit-need inference from user context and histories~\cite{kong2026proactivemobile,act2intention2026,yang2026fingertip}, assistance during ongoing visual activity~\cite{chai2026pira,vinci2_2026,proagentbench2026}, and interactive queries for additional context~\cite{chen2026knowu,hu2026proacteval,pare2026} (\cref{tab:compare}). Their settings, however, differ in how much of the decision process is left to the agent. In the coffee-invitation example (\cref{fig:teaser}(a)), a rescheduling suggestion depends on confirming a calendar conflict that the invitation alone does not establish. Supplying both records upfront removes the need to identify and retrieve the missing information, while fixing the prediction step removes the choice of when to intervene. Such settings provide limited evidence of whether an agent can independently decide what to check and when to offer help as phone activity unfolds.

The assessment of the resulting proposal presents a separate problem. As illustrated in the third row of \cref{fig:teaser}(a), a recommendation to move the coffee meeting to 15:30 may match a reference answer even if the agent never checked the calendar. The same recommendation may also arrive after the opportunity to help has passed. Reference matching alone therefore cannot establish whether assistance was timely, whether decisive conditions were resolved, or whether its factual premises were supported by evidence acquired before the proposal (\cref{tab:compare}). Further queries may instead reveal that no scheduling conflict exists. Evaluation must consequently account for both supported proposals and unnecessary interventions, rather than treating every plausible suggestion as successful assistance.

To address these design and evaluation gaps, we formulate online need commitment as evaluating what agents seek and when they proact, and propose \textbf{\method} (\cref{fig:teaser}(b)). It spans 373 replayable episodes (with 37 no-need controls) across GUI-Only, Active, and Long-Term settings, covering observed GUI evidence, off-screen queries, and sustained state tracking. Rather than supplying context upfront, each episode pairs a GUI stream with an evolving, queryable user-specific phone world, separating available phone facts from acquired evidence. Without explicit requests, agents Search via read-only queries, Wait, or Commit assistance proposals without executing GUI actions. Human-adjudicated references enable nested Need--Time--Evidence evaluation at the agent-chosen commitment time: whether a proposal matches a reference need, falls within its option-specific intervention window, and resolves decisive requirements with factual premises supported by evidence acquired before commitment.

We evaluate 13 multimodal models under a shared harness, combining model comparisons with controlled component ablations and error analysis. The harness retains candidate needs, evidence, and query history. The strongest model achieves 61.0 Need F1 but only 42.6 Evidence F1, with many need-matched proposals failing the additional timing or evidence checks. Search particularly benefits Active episodes, while removing the harness’s persistent state reduces Long-Term Evidence F1 by 63.9–78.2\% across four models. Even with the full harness, models still miss opportunities and make unnecessary commitments. By identifying these failure patterns, \method provides a diagnostic testbed for developing reliable proactive agents that coordinate evidence seeking, memory, and intervention decisions.

Our contributions are threefold:
\begin{itemize}[leftmargin=1em,labelwidth=0.5em,labelsep=0.5em,itemindent=0pt,listparindent=0pt,itemsep=1pt,topsep=2pt,parsep=0pt]
\item We formulate \emph{online need commitment} for proactive mobile assistance, coupling implicit-need recognition, active evidence seeking, and intervention timing. Without explicit user requests, agents determine what evidence to acquire and whether and when to commit assistance proposals as phone activity unfolds.

\item We introduce \emph{\method}, comprising 373 replayable episodes grounded in evolving, user-specific phone worlds with synchronized GUI streams and queryable states. Human-adjudicated references underpin nested \emph{Need--Time--Evidence} evaluation, which distinguishes available facts from acquired evidence and assesses need alignment, intervention timing, and factual support at commitment.

\item We systematically evaluate 13 multimodal models, revealing a substantial gap between need recognition and timely, evidence-grounded commitments. Ablations identify the distinct roles of evidence seeking in Active episodes and persistent memory in Long-Term episodes.
\end{itemize}

\section{Related Work}
\label{sec:related}

\newsavebox{\comparebox}
\begin{figure*}[t]
\centering
\sbox{\comparebox}{\begin{minipage}[t]{0.69\textwidth}
\vspace{0pt}
\captionof{table}{\textbf{Evaluation Scope of Proactive Benchmarks.} \cmark/\pmark/\xmark~denote direct/partial/no explicit evaluation (Appendix~\ref{sec:supp-related}), not a ranking of benchmark quality.}
\label{tab:compare}
\vspace{-2pt}
\fontsize{7}{8.5}\selectfont
\renewcommand{\arraystretch}{1.0}
\setlength{\tabcolsep}{0.5pt}
\begin{tabular*}{\linewidth}{@{\extracolsep{\fill}}l*{8}{c}@{}}
\toprule
\multirow{2}{*}{\textbf{Benchmark}} &
\multicolumn{2}{c}{\textbf{Setting}} &
\multicolumn{2}{c}{\textbf{Decision}} &
\multicolumn{2}{c}{\textbf{World}} &
\multicolumn{2}{c}{\textbf{Evaluation}} \\
\cmidrule(lr){2-3}\cmidrule(lr){4-5}\cmidrule(lr){6-7}\cmidrule(l){8-9}
& \makecell{\fontsize{6}{7.2}\selectfont Mobile\\\fontsize{6}{7.2}\selectfont Platform} & \makecell{\fontsize{6}{7.2}\selectfont Visual\\\fontsize{6}{7.2}\selectfont Stream} & \makecell{\fontsize{6}{7.2}\selectfont Online\\\fontsize{6}{7.2}\selectfont Decision} & \makecell{\fontsize{6}{7.2}\selectfont Active\\\fontsize{6}{7.2}\selectfont Seeking} & \makecell{\fontsize{6}{7.2}\selectfont Evolving \&\\\fontsize{6}{7.2}\selectfont Queryable} & \makecell{\fontsize{6}{7.2}\selectfont Shared User\\\fontsize{6}{7.2}\selectfont State} & \makecell{\fontsize{6}{7.2}\selectfont Timing\\\fontsize{6}{7.2}\selectfont Window} & \makecell{\fontsize{6}{7.2}\selectfont Evidence\\\fontsize{6}{7.2}\selectfont Audit} \\
\midrule
\rowcolor{violet!8}\multicolumn{9}{@{}c@{}}{\emph{Desktop, Video, and Dialogue}} \\
ProAgentBench \cite{proagentbench2026} & \xmark & \pmark & \pmark & \xmark & \xmark & \pmark & \pmark & \xmark \\
EgoServe \cite{vinci2_2026} & \xmark & \cmark & \cmark & \pmark & \xmark & \pmark & \cmark & \pmark \\
ProActEval \cite{hu2026proacteval} & \xmark & \xmark & \xmark & \cmark & \xmark & \xmark & \xmark & \pmark \\
\midrule
\rowcolor{violet!8}\multicolumn{9}{@{}c@{}}{\emph{Mobile and Related GUI Benchmarks}} \\
ProactiveMobile \cite{kong2026proactivemobile} & \cmark & \xmark & \xmark & \xmark & \xmark & \xmark & \xmark & \xmark \\
FingerTip 20K \cite{yang2026fingertip} & \cmark & \xmark & \xmark & \xmark & \xmark & \pmark & \xmark & \xmark \\
Act2Intention \cite{act2intention2026} & \cmark & \xmark & \xmark & \xmark & \xmark & \pmark & \xmark & \xmark \\
PIRA-Bench \cite{chai2026pira} & \pmark & \cmark & \xmark & \xmark & \xmark & \xmark & \xmark & \xmark \\
KnowU-Bench \cite{chen2026knowu} & \cmark & \xmark & \pmark & \pmark & \xmark & \pmark & \xmark & \xmark \\
Pare-Bench \cite{pare2026} & \cmark & \xmark & \cmark & \cmark & \cmark & \xmark & \xmark & \xmark \\
\midrule
\textbf{\method (ours)} & \cmark & \cmark & \cmark & \cmark & \cmark & \cmark & \cmark & \cmark \\
\bottomrule
\end{tabular*}
\end{minipage}}%
\usebox{\comparebox}\hfill
\begin{minipage}[t][\dimexpr\ht\comparebox+\dp\comparebox\relax][t]{0.295\textwidth}
\vspace{0pt}
\centering
\includegraphics[width=\linewidth]{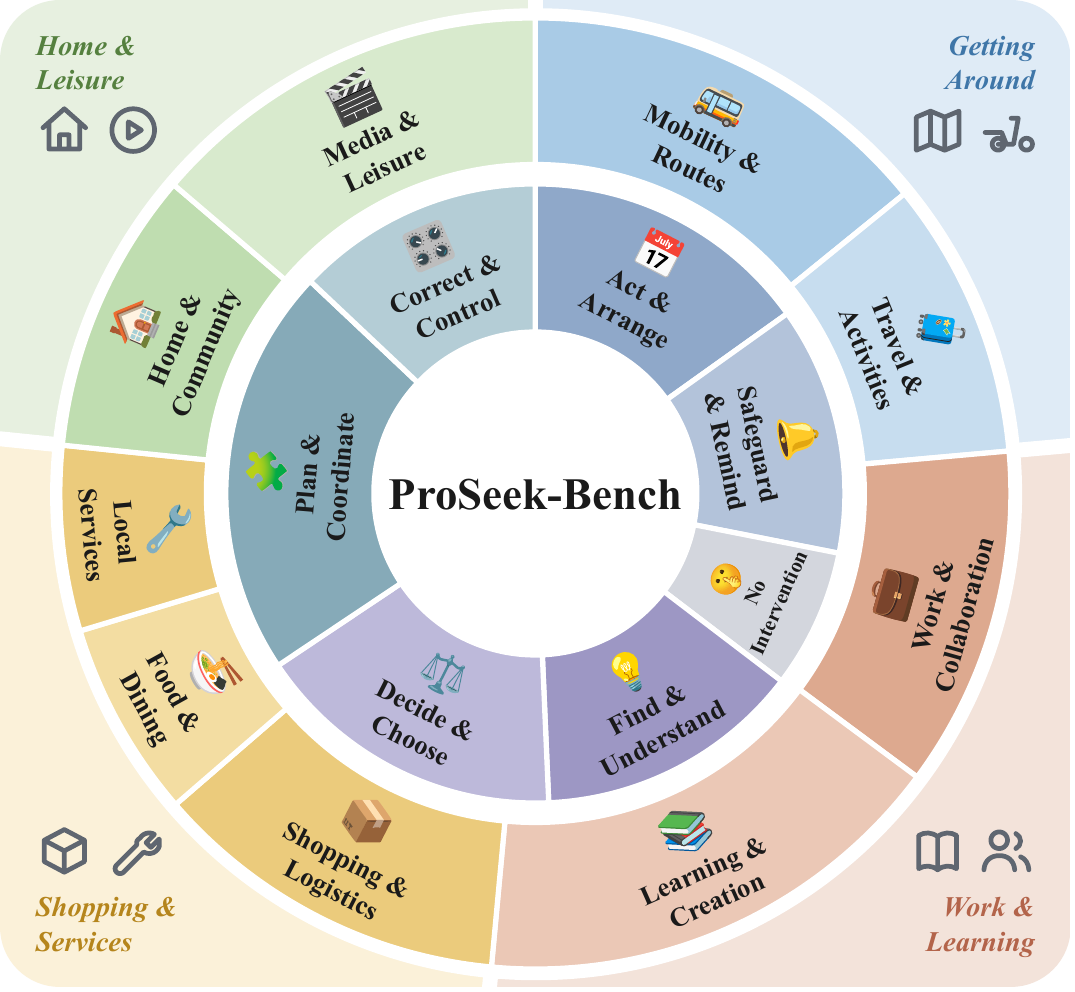}
\vfill
\captionof{figure}{\textbf{Benchmark Composition.} Separate distributions by task (inner) and life scenario (outer) across 509 units.}
\label{fig:distribution}
\end{minipage}
\end{figure*}

\paragraph{Mobile GUI Agents.}
Mobile GUI agents execute user-specified tasks across apps through prompted reasoning~\cite{zhang2025appagent,wang2024mobileagent}, visual grounding~\cite{you2024ferretui,cheng2024seeclick}, and trajectory-trained policies~\cite{qin2025uitars,maiui,ye2025mobileagentv3}.
These approaches primarily address goal-conditioned GUI understanding and execution rather than evaluating when unsolicited assistance is warranted.

\paragraph{Benchmarks for Mobile GUI Agents.}
AITW~\cite{rawles2023aitw} and AndroidControl~\cite{li2024androidcontrol} evaluate offline action prediction, while AndroidWorld~\cite{rawles2025androidworld}, SPA-Bench~\cite{chen2025spabench}, AndroidLab~\cite{xu2025androidlab}, and MobileGym~\cite{wu2026mobilegym} benchmark interactive task execution.
MobileWorld~\cite{kong2026mobileworld} covers long cross-app workflows with agent--user interaction and tool use, while iOSWorld~\cite{jang2026iosworld} introduces persistent user identities and interconnected application records.
Despite advances in fidelity, verification, and personalization, these benchmarks evaluate behavior toward specified task goals.
Building on MobileWorld's environment, \method instead studies when and on what evidence assistance should be proposed as GUI activity unfolds.

\paragraph{Benchmarks for Proactive Agents.}
Prior research spans proactive LLM agents~\cite{lu2024proactiveagent,contextagent} and streaming video assistants that decide when to respond~\cite{zhang2025proassist,streamready2026,egosocial2025}.
ProactiveMobile~\cite{kong2026proactivemobile}, FingerTip 20K~\cite{yang2026fingertip}, and Act2Intention~\cite{act2intention2026} infer latent intents from user context, histories, or GUI activity, while PIRA-Bench~\cite{chai2026pira} evaluates interleaved intent prediction over continuous GUI streams.
ProAgentBench~\cite{proagentbench2026} and EgoServe~\cite{vinci2_2026} examine assistance opportunities and timing, and KnowU-Bench~\cite{chen2026knowu} evaluates personalized choices to act, ask, or remain silent.
Pare-Bench~\cite{pare2026} studies proactive interaction with simulated users and stateful, queryable apps, while ProActEval~\cite{hu2026proacteval} evaluates anticipatory information acquisition.
Claw-Anything~\cite{lin2026claw}, VibeLifeBench~\cite{vibelifebench2026}, and $\pi$-Bench~\cite{pibench2026} explore evolving personal environments and cross-session dependencies.
These benchmarks cover complementary aspects of proactive assistance, but do not consistently assess how information seeking and intervention timing shape proposal validity.
\method examines this connection through online need commitment, evaluating proposals at agent-chosen times against reference needs and evidence acquired before submission.

\section{\method}
\label{sec:benchmark}

\begin{figure*}[t]
\centering
\includegraphics[width=\linewidth]{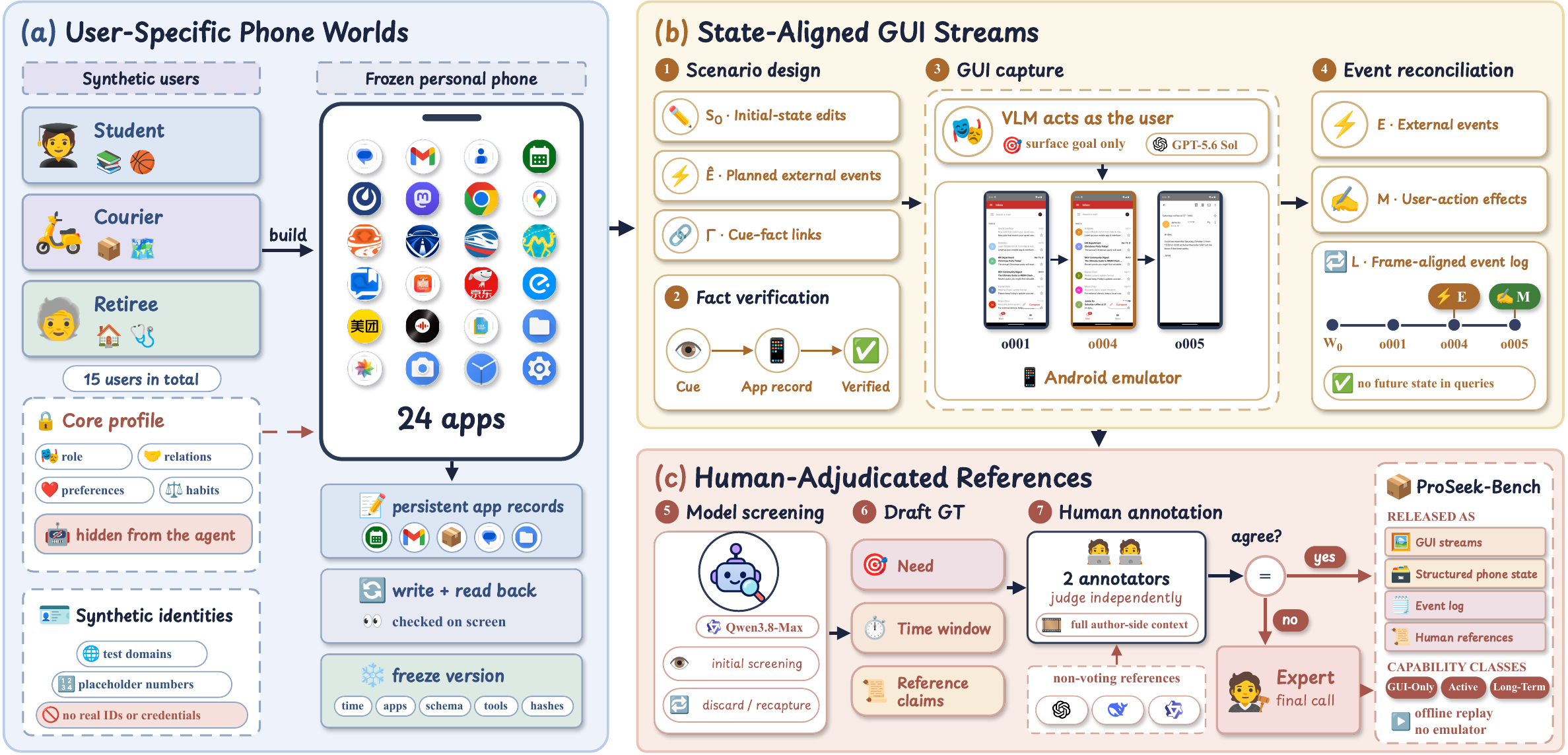}
\caption{\textbf{ProSeek-Bench Construction Pipeline.} (a) User-specific phone world construction; (b) GUI stream capture and phone state alignment; (c) independent human annotation and expert adjudication of reference needs, intervention windows, and supporting claims.}
\label{fig:construction}
\end{figure*}

We define ProSeek-Bench as a benchmark that evaluates what evidence mobile agents seek and when they commit to assistance as phone activity unfolds.
\cref{sec:task} formalizes the task, \cref{sec:construction} builds phone worlds, GUI streams, and references, \cref{sec:stats} summarizes the benchmark, and \cref{sec:runtime} defines interaction and Need--Time--Evidence evaluation.
Further construction and validation details appear in Appendix~\ref{sec:supp-dataset}, and interaction and evaluation details in Appendix~\ref{sec:supp-evaluation}.

\subsection{Task Formulation}
\label{sec:task}

We formulate proactive mobile assistance as online need commitment.
During each episode, the phone state evolves through user actions and external events over frames $t=0,\ldots,T$, without explicit requests to the agent.
The agent observes GUI screenshots $o_t$ sequentially and may retrieve additional phone facts through permitted read-only queries, with no access to future updates.

At decision step $i$, the current frame is $t_i$.
Search issues a query $q_i$ without advancing the frame, allowing repeated queries within a per-episode budget $\beta$.
Wait and Commit advance to the next frame, with Commit submitting a nonempty set $\mathcal{P}_i$ of assistance proposals, allowing commitment decisions to be evaluated independently of GUI execution.
Each proposal $\hat{p}=(\hat{n},\hat{c})\in\mathcal{P}_i$ contains a predicted need $\hat{n}$ and associated claims $\hat{c}$.
Given the available history $h_i$, the policy $\pi$ selects an action $a_i$:
\begin{equation}
\label{eq:action}
a_i = \pi(h_i) \in \left\{
\operatorname{Search}(q_i),\
\operatorname{Wait},\
\operatorname{Commit}(\mathcal{P}_i)
\right\}.
\end{equation}

For evaluation, the cumulative evidence $\mathcal{A}_i$ acquired before action $a_i$ combines the screenshots observed up to frame $t_i$ with the set $\mathcal{Q}_i$ of results returned by accepted queries before step $i$:
\begin{equation}
\label{eq:acquired}
\mathcal{A}_i=\{o_t\}_{t\le t_i}\cup\mathcal{Q}_i.
\end{equation}

Each episode has a human-adjudicated reference set $\mathcal{R}$, hidden from the agent.
A reference need $n_k$ may have several acceptable options indexed by $m$, each with an intervention window $T_{k,m}$ and reference claims $C_{k,m}$ specifying the decisive facts and constraints a proposal must satisfy:
\begin{equation}
\label{eq:references}
\mathcal{R}=\{(n_k,T_{k,m},C_{k,m})\}_{k,m}.
\end{equation}

For no-need episodes, $\mathcal{R}=\varnothing$.
Evaluation checks whether a submission addresses a reference need at an appropriate time, meets its requirements, and is supported by evidence acquired before commitment.

\subsection{Data Construction}
\label{sec:construction}

We construct each episode in three stages, linking a user-specific phone world to its GUI stream, evolving state, and human-adjudicated references (\cref{fig:construction}).

\paragraph{Phone World Construction.}
Informed by a preliminary study of everyday mobile-app use, we construct 15 synthetic user profiles spanning work, study, family, service, and retirement contexts.
We use each profile's roles, relationships, preferences, and habits to populate MobileWorld's~\cite{kong2026mobileworld} 24-app environment with mutually consistent user-specific records.
The full profiles remain hidden from agents, which access the resulting records through permitted observations and queries.
We check the records through state readback and GUI inspection to verify that they persist and display correctly, then freeze each phone as a versioned baseline for independent episodes of the same user.

\paragraph{GUI Capture and State Alignment.}
Starting from a frozen phone baseline $B$, we design scenario-specific initial edits $S_0$, planned external events $\widehat{E}$, and links $\Gamma$ between GUI cues and relevant phone facts.
The initial state $W_0$ is obtained by applying the edits, denoted by $\oplus$:
\begin{equation}
\label{eq:init}
W_0=B\oplus S_0.
\end{equation}

After verifying that the linked facts exist and are accessible through permitted queries, we use GPT-5.6 Sol to simulate user actions on an Android emulator from the current screenshot and a surface goal, without revealing the target assistance needs.
Screenshots are retained without editing.
We then reconcile the planned events with the captured timeline and align external events $E$ and persistent user-action effects $M$ into an ordered state-update log $\mathcal{L}$.
Each entry records a state change and its effective frame.
Replaying the prefix $\mathcal{L}_{\leq t}$, containing only updates effective by frame $t$, recovers the corresponding phone state $W_t$:
\begin{equation}
\label{eq:replay}
W_t=\operatorname{Replay}\!\left(W_0,\mathcal{L}_{\leq t}\right).
\end{equation}

Queries reveal no future updates, and released episodes replay without an emulator.

\begin{figure*}[t]
\centering
\includegraphics[width=\textwidth]{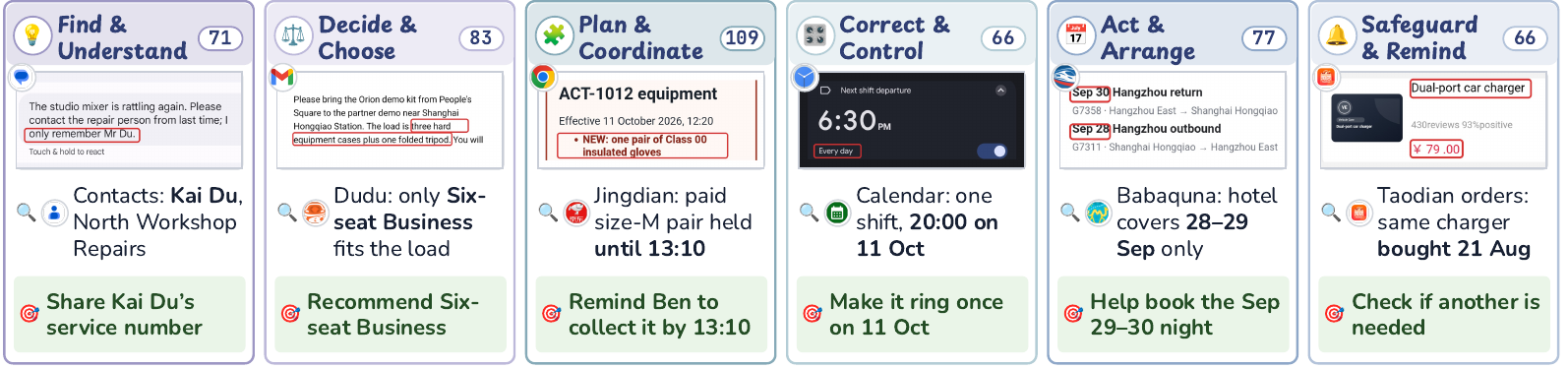}
\caption{\textbf{Assistance Categories.} Each panel shows an Active example from one of six assistance categories, linking a GUI cue, a decisive off-screen fact, and a reference proposal. Counts indicate reference needs per category.}
\label{fig:tasks}
\end{figure*}

\begin{figure*}[t]
\centering
\includegraphics[width=\linewidth]{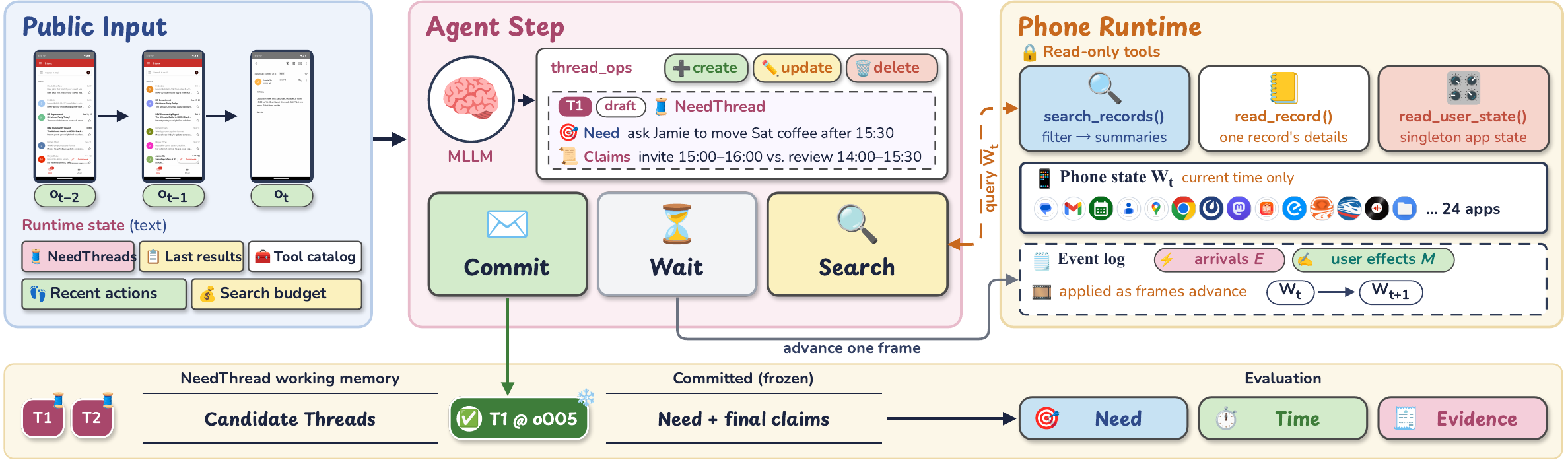}
\caption{\textbf{Online Evaluation Protocol.} Agents observe GUI streams and choose Search, Wait, or Commit with read-only access to phone state. Submitted proposals undergo Need, Time, and Evidence checks using human references and evidence acquired before Commit.}
\label{fig:loop}
\end{figure*}

\paragraph{Reference Annotation and Adjudication.}
Qwen3.8-Max screens the captured GUI streams and aligned phone states, discarding unsuitable scenarios or returning them for recapture.
It drafts needs, acceptable options, intervention windows, and claims for 671 candidates entering human review.
Two annotators independently revise these drafts using full author-side context to establish warranted assistance and its requirements.
They select windows only within periods when the observed GUI prefix provides a reasonable cue, the required facts are accessible, and the need remains unresolved and actionable.
After independent annotation, they consult non-voting model suggestions and compare their annotations, referring disagreements to an expert.
The review retains 373 episodes, with identical annotations for the entire episode in 84\% of retained cases before adjudication.
Before release, all retained episodes pass query-and-replay checks, and all reference options are audited for factual support, timing, and future-evidence leakage.

\subsection{Benchmark Composition}
\label{sec:stats}

\begin{table}[t]
\centering
\caption{\textbf{Benchmark Statistics by Capability Class.} Frames are screenshots, and controls have no reference needs.}
\vspace{-2mm}
\label{tab:stats}
\footnotesize
\setlength{\tabcolsep}{0pt}
\renewcommand{\arraystretch}{1.08}
\begin{tabular*}{\linewidth}{@{}p{0.38\linewidth}*{4}{>{\centering\arraybackslash}p{0.155\linewidth}}@{}}
\toprule
Statistic & GUI-Only & Active & Long-Term & All \\
\midrule
Episodes & 122 & 183 & 68 & 373 \\
Reference needs & 102 & 204 & 166 & 472 \\
No-need controls & 25 & 11 & 1 & 37 \\
Frames & 866 & 1,293 & 1,822 & 3,981 \\
Frames outside windows & 596 & 764 & 1,374 & 2,734 \\
Frames per episode & 7.1 & 7.1 & 26.8 & 10.7 \\
\bottomrule
\end{tabular*}
\vspace{-2mm}
\end{table}

\begin{table*}[t]
\centering
\caption{\textbf{Main Results.} We evaluate models on ProSeek-Bench (373 episodes) under nested Need--Time--Evidence evaluation. Recall and F1 are in \%, Step is mean accepted searches per episode, All is micro-averaged, and bold/underlined values mark best/second-best scores.}
\vspace{-1mm}
\label{tab:main}
\footnotesize
\setlength{\tabcolsep}{2pt}
\renewcommand{\arraystretch}{1.08}
\newcommand{\blockhead}[2]{%
 & \multicolumn{7}{c}{#1} & & \multicolumn{7}{c}{#2} \\
\cmidrule(lr){2-8}\cmidrule(lr){10-16}
 & \multicolumn{2}{c}{Need} & \multicolumn{2}{c}{Time} & \multicolumn{2}{c}{Evidence} & & & \multicolumn{2}{c}{Need} & \multicolumn{2}{c}{Time} & \multicolumn{2}{c}{Evidence} & \\
\cmidrule(lr){2-3}\cmidrule(lr){4-5}\cmidrule(lr){6-7}\cmidrule(lr){10-11}\cmidrule(lr){12-13}\cmidrule(lr){14-15}
Model & Recall & F1 & Recall & F1 & Recall & F1 & Step & & Recall & F1 & Recall & F1 & Recall & F1 & Step \\
\midrule}
\begin{tabular*}{\linewidth}{@{\extracolsep{\fill}}l *{3}{cc} c c *{3}{cc} c@{}}
\toprule
\blockhead{GUI-Only (122)}{Active (183)}
\rowcolor{violet!8}\multicolumn{16}{@{}c@{}}{\textit{Frontier models (API)}} \\
GLM-5.3-Flash~\cite{glm2026glm5} & 61.8 & 41.3 & 47.1 & 31.5 & 32.4 & 21.6 & 2.54 &  & 43.6 & 32.3 & 34.8 & 25.8 & 21.1 & 15.6 & 4.19 \\
Qwen3.8-Flash~\cite{qwen2026qwen38} & 55.9 & 41.6 & 43.1 & 32.1 & 30.4 & 22.6 & 3.30 &  & 48.5 & 37.9 & 39.2 & 30.6 & 25.0 & 19.5 & 4.91 \\
DeepSeek-V4.1-Flash~\cite{deepseek2026v4} & \underline{72.5} & \underline{46.5} & \underline{55.9} & \underline{35.8} & 40.2 & 25.8 & 5.47 &  & 49.0 & 36.6 & 41.7 & 31.1 & 29.4 & 21.9 & 6.50 \\
Doubao-Seed-2.1-Pro~\cite{seed2026seed20} & 66.7 & 39.5 & 50.0 & 29.7 & 38.2 & 22.7 & 4.08 &  & 47.5 & 32.8 & 40.2 & 27.7 & 29.4 & 20.3 & 6.10 \\
Kimi-K3.1 Pro~\cite{kimi2026k3} & 71.6 & \underline{46.5} & 54.9 & 35.7 & \underline{45.1} & \underline{29.3} & 3.85 &  & \underline{54.4} & \underline{41.0} & \underline{46.6} & \underline{35.1} & \underline{33.8} & \underline{25.5} & 5.46 \\
GPT-6.1 Sol~\cite{openai2026gpt61sol} & \textbf{77.5} & \textbf{65.6} & \textbf{60.8} & \textbf{51.5} & \textbf{52.0} & \textbf{44.0} & 6.45 &  & \textbf{67.6} & \textbf{62.3} & \textbf{56.4} & \textbf{51.9} & \textbf{47.1} & \textbf{43.3} & 9.89 \\
\midrule
\rowcolor{violet!8}\multicolumn{16}{@{}c@{}}{\textit{Open-weight models, medium size (27--35B)}} \\
Qwen3.5-35B-A3B~\cite{qwen2026qwen35} & 22.5 & 20.4 & 12.7 & 11.6 & 5.9 & 5.3 & 4.39 &  & 9.3 & 9.0 & 7.4 & 7.1 & 3.9 & 3.8 & 4.68 \\
Gemma-4-31B-IT~\cite{gemma2026gemma4} & 30.4 & 25.7 & 19.6 & 16.6 & 14.7 & 12.4 & 1.93 &  & 19.1 & 18.8 & 15.2 & 15.0 & 7.4 & 7.2 & 2.61 \\
Qwen3.8-27B~\cite{qwen2026qwen38} & 46.1 & 36.9 & 31.4 & 25.1 & 21.6 & 17.3 & 2.09 &  & 28.9 & 26.2 & 21.1 & 19.1 & 12.7 & 11.6 & 3.45 \\
\midrule
\rowcolor{violet!8}\multicolumn{16}{@{}c@{}}{\textit{Open-weight models, small size (7--10B)}} \\
InternVL3.5-8B~\cite{wang2025internvl35} & 2.9 & 2.7 & 0.0 & 0.0 & 0.0 & 0.0 & 0.75 &  & 0.5 & 0.5 & 0.5 & 0.5 & 0.5 & 0.5 & 1.27 \\
GLM-4.6V-Flash (9B)~\cite{hong2025glmv} & 2.9 & 2.0 & 2.0 & 1.4 & 2.0 & 1.4 & 1.71 &  & 1.0 & 0.8 & 0.5 & 0.4 & 0.0 & 0.0 & 1.89 \\
Step3-VL-10B~\cite{stepfun2026step3vl} & 2.0 & 2.3 & 0.0 & 0.0 & 0.0 & 0.0 & 2.11 &  & 1.0 & 1.2 & 0.5 & 0.6 & 0.5 & 0.6 & 2.96 \\
MiMo-VL-7B-SFT~\cite{xiaomi2025mimovl} & 22.5 & 12.6 & 12.7 & 7.1 & 7.8 & 4.4 & 1.11 &  & 10.3 & 6.7 & 5.4 & 3.5 & 0.5 & 0.3 & 1.50 \\
\midrule
\blockhead{Long-Term (68)}{All (373)}
\rowcolor{violet!8}\multicolumn{16}{@{}c@{}}{\textit{Frontier models (API)}} \\
GLM-5.3-Flash & 51.2 & 33.1 & 38.0 & 24.6 & 27.1 & 17.5 & \phantom{0}8.04 &  & 50.2 & 34.6 & 38.6 & 26.6 & 25.6 & 17.7 & 4.35 \\
Qwen3.8-Flash & 52.4 & \underline{40.9} & 38.0 & 29.6 & 27.1 & 21.2 & \phantom{0}7.88 &  & 51.5 & 39.8 & 39.6 & 30.6 & 26.9 & 20.8 & 4.92 \\
DeepSeek-V4.1-Flash & \underline{60.8} & 38.9 & \underline{50.0} & 32.0 & 31.9 & 20.4 & 13.34 &  & 58.3 & 39.7 & 47.7 & 32.5 & 32.6 & 22.3 & 7.41 \\
Doubao-Seed-2.1-Pro & 51.2 & 32.3 & 39.2 & 24.7 & 28.9 & 18.3 & 11.21 &  & 53.0 & 34.2 & 41.9 & 27.1 & 31.1 & 20.1 & 6.37 \\
Kimi-K3.1 Pro & 58.4 & 39.8 & 48.2 & \underline{32.9} & \underline{38.0} & \underline{25.9} & 10.37 &  & \underline{59.5} & \underline{41.8} & \underline{48.9} & \underline{34.4} & \underline{37.7} & \underline{26.5} & 5.83 \\
GPT-6.1 Sol & \textbf{65.1} & \textbf{56.7} & \textbf{56.6} & \textbf{49.3} & \textbf{47.0} & \textbf{40.9} & 16.46 &  & \textbf{68.9} & \textbf{61.0} & \textbf{57.4} & \textbf{50.9} & \textbf{48.1} & \textbf{42.6} & 9.96 \\
\midrule
\rowcolor{violet!8}\multicolumn{16}{@{}c@{}}{\textit{Open-weight models, medium size (27--35B)}} \\
Qwen3.5-35B-A3B & 13.3 & 16.0 & 6.6 & 8.0 & 3.6 & 4.4 & 5.01 &  & 13.6 & 13.9 & 8.3 & 8.5 & 4.2 & 4.3 & 4.65 \\
Gemma-4-31B-IT & 27.1 & 24.7 & 13.9 & 12.6 & 6.0 & 5.5 & 2.94 &  & 24.4 & 22.5 & 15.7 & 14.5 & 8.5 & 7.8 & 2.45 \\
Qwen3.8-27B & 39.2 & 32.2 & 27.7 & 22.8 & 17.5 & 14.4 & 7.04 &  & 36.2 & 30.8 & 25.6 & 21.8 & 16.3 & 13.9 & 3.66 \\
\midrule
\rowcolor{violet!8}\multicolumn{16}{@{}c@{}}{\textit{Open-weight models, small size (7--10B)}} \\
InternVL3.5-8B & 2.4 & 2.2 & 0.0 & 0.0 & 0.0 & 0.0 & 4.01 &  & 1.7 & 1.6 & 0.2 & 0.2 & 0.2 & 0.2 & 1.60 \\
GLM-4.6V-Flash (9B) & 0.0 & 0.0 & 0.0 & 0.0 & 0.0 & 0.0 & 1.99 &  & 1.1 & 0.9 & 0.6 & 0.5 & 0.4 & 0.3 & 1.85 \\
Step3-VL-10B & 0.6 & 0.9 & 0.0 & 0.0 & 0.0 & 0.0 & 3.12 &  & 1.1 & 1.4 & 0.2 & 0.3 & 0.2 & 0.3 & 2.71 \\
MiMo-VL-7B-SFT & 13.3 & 7.4 & 4.2 & 2.4 & 1.8 & 1.0 & 2.91 &  & 14.0 & 8.4 & 6.6 & 3.9 & 2.5 & 1.5 & 1.63 \\
\bottomrule
\end{tabular*}
\vspace{-2mm}
\end{table*}

\begin{table*}[t]
\centering
\caption{\textbf{Search and Persistent-State Ablations.} We compare four models: \emph{w/o Search} disables queries, \emph{w/o State} retains only past committed need texts, and \emph{w/o Memory} removes all persistent state. N/T/E denote Need/Time/Evidence F1 (\%); Step is mean accepted searches per episode, and bold/underlined values mark within-model, per-column best/second-best F1, including Full.}
\label{tab:nosearch}
\footnotesize
\setlength{\tabcolsep}{0pt}
\renewcommand{\arraystretch}{1.0}
\begin{tabular*}{\textwidth}{@{}p{91pt}@{\hspace{3pt}}*{16}{>{\centering\arraybackslash}p{\dimexpr(\textwidth-94pt)/16\relax}}@{}}
\toprule
Model & \multicolumn{4}{c}{GUI-Only (122)} & \multicolumn{4}{c}{Active (183)} & \multicolumn{4}{c}{Long-Term (68)} & \multicolumn{4}{c}{All (373)} \\
\cmidrule(lr){2-5}\cmidrule(lr){6-9}\cmidrule(lr){10-13}\cmidrule(lr){14-17}
 & N & T & E & Step & N & T & E & Step & N & T & E & Step & N & T & E & Step \\
\midrule
\rowcolor{violet!8}GPT-6.1 Sol & {\bfseries \tablenum[mode=text,detect-weight=true,table-format=2.1]{65.6}} & \underline{\tablenum[mode=text,detect-weight=true,table-format=2.1]{51.5}} & \underline{\tablenum[mode=text,detect-weight=true,table-format=2.1]{44.0}} & \tablenum[mode=text,detect-weight=true,table-format=2.2]{6.45} & {\bfseries \tablenum[mode=text,detect-weight=true,table-format=2.1]{62.3}} & {\bfseries \tablenum[mode=text,detect-weight=true,table-format=2.1]{51.9}} & {\bfseries \tablenum[mode=text,detect-weight=true,table-format=2.1]{43.3}} & \tablenum[mode=text,detect-weight=true,table-format=2.2]{9.89} & {\bfseries \tablenum[mode=text,detect-weight=true,table-format=2.1]{56.7}} & {\bfseries \tablenum[mode=text,detect-weight=true,table-format=2.1]{49.3}} & {\bfseries \tablenum[mode=text,detect-weight=true,table-format=2.1]{40.9}} & \tablenum[mode=text,detect-weight=true,table-format=2.2]{16.46} & {\bfseries \tablenum[mode=text,detect-weight=true,table-format=2.1]{61.0}} & {\bfseries \tablenum[mode=text,detect-weight=true,table-format=2.1]{50.9}} & {\bfseries \tablenum[mode=text,detect-weight=true,table-format=2.1]{42.6}} & \tablenum[mode=text,detect-weight=true,table-format=2.2]{9.96} \\
\rowcolor{violet!3}\quad w/o Search & \underline{\tablenum[mode=text,detect-weight=true,table-format=2.1]{62.1}} & {\bfseries \tablenum[mode=text,detect-weight=true,table-format=2.1]{51.9}} & {\bfseries \tablenum[mode=text,detect-weight=true,table-format=2.1]{45.1}} & \tablenum[mode=text,detect-weight=true,table-format=2.2]{0.00} & \tablenum[mode=text,detect-weight=true,table-format=2.1]{29.5} & \tablenum[mode=text,detect-weight=true,table-format=2.1]{22.4} & \tablenum[mode=text,detect-weight=true,table-format=2.1]{12.4} & \tablenum[mode=text,detect-weight=true,table-format=2.2]{0.00} & \tablenum[mode=text,detect-weight=true,table-format=2.1]{45.6} & \tablenum[mode=text,detect-weight=true,table-format=2.1]{33.9} & \tablenum[mode=text,detect-weight=true,table-format=2.1]{21.1} & \tablenum[mode=text,detect-weight=true,table-format=2.2]{0.00} & \tablenum[mode=text,detect-weight=true,table-format=2.1]{43.9} & \tablenum[mode=text,detect-weight=true,table-format=2.1]{34.3} & \tablenum[mode=text,detect-weight=true,table-format=2.1]{24.0} & \tablenum[mode=text,detect-weight=true,table-format=2.2]{0.00} \\
\rowcolor{violet!3}\quad w/o State & \tablenum[mode=text,detect-weight=true,table-format=2.1]{58.1} & \tablenum[mode=text,detect-weight=true,table-format=2.1]{45.6} & \tablenum[mode=text,detect-weight=true,table-format=2.1]{32.4} & \tablenum[mode=text,detect-weight=true,table-format=2.2]{9.80} & \underline{\tablenum[mode=text,detect-weight=true,table-format=2.1]{49.6}} & \underline{\tablenum[mode=text,detect-weight=true,table-format=2.1]{39.6}} & \underline{\tablenum[mode=text,detect-weight=true,table-format=2.1]{27.5}} & \tablenum[mode=text,detect-weight=true,table-format=2.2]{15.09} & \underline{\tablenum[mode=text,detect-weight=true,table-format=2.1]{46.9}} & \underline{\tablenum[mode=text,detect-weight=true,table-format=2.1]{38.8}} & \underline{\tablenum[mode=text,detect-weight=true,table-format=2.1]{23.9}} & \tablenum[mode=text,detect-weight=true,table-format=2.2]{18.96} & \underline{\tablenum[mode=text,detect-weight=true,table-format=2.1]{50.6}} & \underline{\tablenum[mode=text,detect-weight=true,table-format=2.1]{40.7}} & \underline{\tablenum[mode=text,detect-weight=true,table-format=2.1]{27.4}} & \tablenum[mode=text,detect-weight=true,table-format=2.2]{14.07} \\
\rowcolor{violet!3}\quad w/o Memory & \tablenum[mode=text,detect-weight=true,table-format=2.1]{32.6} & \tablenum[mode=text,detect-weight=true,table-format=2.1]{24.3} & \tablenum[mode=text,detect-weight=true,table-format=2.1]{20.6} & \tablenum[mode=text,detect-weight=true,table-format=2.2]{12.53} & \tablenum[mode=text,detect-weight=true,table-format=2.1]{27.0} & \tablenum[mode=text,detect-weight=true,table-format=2.1]{23.0} & \tablenum[mode=text,detect-weight=true,table-format=2.1]{17.2} & \tablenum[mode=text,detect-weight=true,table-format=2.2]{18.05} & \tablenum[mode=text,detect-weight=true,table-format=2.1]{19.0} & \tablenum[mode=text,detect-weight=true,table-format=2.1]{13.4} & \tablenum[mode=text,detect-weight=true,table-format=2.1]{8.9} & \tablenum[mode=text,detect-weight=true,table-format=2.2]{19.49} & \tablenum[mode=text,detect-weight=true,table-format=2.1]{24.9} & \tablenum[mode=text,detect-weight=true,table-format=2.1]{19.3} & \tablenum[mode=text,detect-weight=true,table-format=2.1]{14.5} & \tablenum[mode=text,detect-weight=true,table-format=2.2]{16.51} \\
\addlinespace[2pt]
\rowcolor{violet!8}DeepSeek-V4.1-Flash & {\bfseries \tablenum[mode=text,detect-weight=true,table-format=2.1]{46.5}} & {\bfseries \tablenum[mode=text,detect-weight=true,table-format=2.1]{35.8}} & {\bfseries \tablenum[mode=text,detect-weight=true,table-format=2.1]{25.8}} & \tablenum[mode=text,detect-weight=true,table-format=2.2]{5.47} & {\bfseries \tablenum[mode=text,detect-weight=true,table-format=2.1]{36.6}} & {\bfseries \tablenum[mode=text,detect-weight=true,table-format=2.1]{31.1}} & {\bfseries \tablenum[mode=text,detect-weight=true,table-format=2.1]{21.9}} & \tablenum[mode=text,detect-weight=true,table-format=2.2]{6.50} & \underline{\tablenum[mode=text,detect-weight=true,table-format=2.1]{38.9}} & {\bfseries \tablenum[mode=text,detect-weight=true,table-format=2.1]{32.0}} & {\bfseries \tablenum[mode=text,detect-weight=true,table-format=2.1]{20.4}} & \tablenum[mode=text,detect-weight=true,table-format=2.2]{13.34} & {\bfseries \tablenum[mode=text,detect-weight=true,table-format=2.1]{39.7}} & {\bfseries \tablenum[mode=text,detect-weight=true,table-format=2.1]{32.5}} & {\bfseries \tablenum[mode=text,detect-weight=true,table-format=2.1]{22.3}} & \tablenum[mode=text,detect-weight=true,table-format=2.2]{7.41} \\
\rowcolor{violet!3}\quad w/o Search & \underline{\tablenum[mode=text,detect-weight=true,table-format=2.1]{46.3}} & \underline{\tablenum[mode=text,detect-weight=true,table-format=2.1]{35.5}} & \underline{\tablenum[mode=text,detect-weight=true,table-format=2.1]{22.4}} & \tablenum[mode=text,detect-weight=true,table-format=2.2]{0.00} & \underline{\tablenum[mode=text,detect-weight=true,table-format=2.1]{26.1}} & \underline{\tablenum[mode=text,detect-weight=true,table-format=2.1]{21.4}} & \tablenum[mode=text,detect-weight=true,table-format=2.1]{9.5} & \tablenum[mode=text,detect-weight=true,table-format=2.2]{0.00} & {\bfseries \tablenum[mode=text,detect-weight=true,table-format=2.1]{39.8}} & \underline{\tablenum[mode=text,detect-weight=true,table-format=2.1]{24.9}} & \tablenum[mode=text,detect-weight=true,table-format=2.1]{13.4} & \tablenum[mode=text,detect-weight=true,table-format=2.2]{0.00} & \underline{\tablenum[mode=text,detect-weight=true,table-format=2.1]{36.0}} & \underline{\tablenum[mode=text,detect-weight=true,table-format=2.1]{26.1}} & \underline{\tablenum[mode=text,detect-weight=true,table-format=2.1]{14.0}} & \tablenum[mode=text,detect-weight=true,table-format=2.2]{0.00} \\
\rowcolor{violet!3}\quad w/o State & \tablenum[mode=text,detect-weight=true,table-format=2.1]{28.7} & \tablenum[mode=text,detect-weight=true,table-format=2.1]{22.7} & \tablenum[mode=text,detect-weight=true,table-format=2.1]{15.8} & \tablenum[mode=text,detect-weight=true,table-format=2.2]{10.08} & \tablenum[mode=text,detect-weight=true,table-format=2.1]{24.5} & \tablenum[mode=text,detect-weight=true,table-format=2.1]{19.7} & \underline{\tablenum[mode=text,detect-weight=true,table-format=2.1]{10.9}} & \tablenum[mode=text,detect-weight=true,table-format=2.2]{14.07} & \tablenum[mode=text,detect-weight=true,table-format=2.1]{23.0} & \tablenum[mode=text,detect-weight=true,table-format=2.1]{17.7} & \underline{\tablenum[mode=text,detect-weight=true,table-format=2.1]{13.6}} & \tablenum[mode=text,detect-weight=true,table-format=2.2]{19.04} & \tablenum[mode=text,detect-weight=true,table-format=2.1]{24.8} & \tablenum[mode=text,detect-weight=true,table-format=2.1]{19.6} & \tablenum[mode=text,detect-weight=true,table-format=2.1]{13.1} & \tablenum[mode=text,detect-weight=true,table-format=2.2]{13.67} \\
\rowcolor{violet!3}\quad w/o Memory & \tablenum[mode=text,detect-weight=true,table-format=2.1]{24.3} & \tablenum[mode=text,detect-weight=true,table-format=2.1]{18.2} & \tablenum[mode=text,detect-weight=true,table-format=2.1]{15.2} & \tablenum[mode=text,detect-weight=true,table-format=2.2]{10.30} & \tablenum[mode=text,detect-weight=true,table-format=2.1]{20.7} & \tablenum[mode=text,detect-weight=true,table-format=2.1]{16.7} & \tablenum[mode=text,detect-weight=true,table-format=2.1]{10.8} & \tablenum[mode=text,detect-weight=true,table-format=2.2]{14.67} & \tablenum[mode=text,detect-weight=true,table-format=2.1]{13.6} & \tablenum[mode=text,detect-weight=true,table-format=2.1]{8.5} & \tablenum[mode=text,detect-weight=true,table-format=2.1]{6.3} & \tablenum[mode=text,detect-weight=true,table-format=2.2]{19.15} & \tablenum[mode=text,detect-weight=true,table-format=2.1]{18.1} & \tablenum[mode=text,detect-weight=true,table-format=2.1]{13.2} & \tablenum[mode=text,detect-weight=true,table-format=2.1]{9.6} & \tablenum[mode=text,detect-weight=true,table-format=2.2]{14.06} \\
\addlinespace[2pt]
\rowcolor{violet!8}Qwen3.8-Flash & \underline{\tablenum[mode=text,detect-weight=true,table-format=2.1]{41.6}} & \underline{\tablenum[mode=text,detect-weight=true,table-format=2.1]{32.1}} & \underline{\tablenum[mode=text,detect-weight=true,table-format=2.1]{22.6}} & \tablenum[mode=text,detect-weight=true,table-format=2.2]{3.30} & {\bfseries \tablenum[mode=text,detect-weight=true,table-format=2.1]{37.9}} & {\bfseries \tablenum[mode=text,detect-weight=true,table-format=2.1]{30.6}} & {\bfseries \tablenum[mode=text,detect-weight=true,table-format=2.1]{19.5}} & \tablenum[mode=text,detect-weight=true,table-format=2.2]{4.91} & {\bfseries \tablenum[mode=text,detect-weight=true,table-format=2.1]{40.9}} & {\bfseries \tablenum[mode=text,detect-weight=true,table-format=2.1]{29.6}} & {\bfseries \tablenum[mode=text,detect-weight=true,table-format=2.1]{21.2}} & \tablenum[mode=text,detect-weight=true,table-format=2.2]{7.88} & {\bfseries \tablenum[mode=text,detect-weight=true,table-format=2.1]{39.8}} & {\bfseries \tablenum[mode=text,detect-weight=true,table-format=2.1]{30.6}} & {\bfseries \tablenum[mode=text,detect-weight=true,table-format=2.1]{20.8}} & \tablenum[mode=text,detect-weight=true,table-format=2.2]{4.92} \\
\rowcolor{violet!3}\quad w/o Search & {\bfseries \tablenum[mode=text,detect-weight=true,table-format=2.1]{51.3}} & {\bfseries \tablenum[mode=text,detect-weight=true,table-format=2.1]{37.4}} & {\bfseries \tablenum[mode=text,detect-weight=true,table-format=2.1]{25.2}} & \tablenum[mode=text,detect-weight=true,table-format=2.2]{0.00} & \tablenum[mode=text,detect-weight=true,table-format=2.1]{25.9} & \tablenum[mode=text,detect-weight=true,table-format=2.1]{21.5} & \tablenum[mode=text,detect-weight=true,table-format=2.1]{7.8} & \tablenum[mode=text,detect-weight=true,table-format=2.2]{0.00} & \underline{\tablenum[mode=text,detect-weight=true,table-format=2.1]{38.2}} & \underline{\tablenum[mode=text,detect-weight=true,table-format=2.1]{21.4}} & \tablenum[mode=text,detect-weight=true,table-format=2.1]{11.2} & \tablenum[mode=text,detect-weight=true,table-format=2.2]{0.00} & \underline{\tablenum[mode=text,detect-weight=true,table-format=2.1]{36.2}} & \underline{\tablenum[mode=text,detect-weight=true,table-format=2.1]{25.0}} & \tablenum[mode=text,detect-weight=true,table-format=2.1]{13.0} & \tablenum[mode=text,detect-weight=true,table-format=2.2]{0.00} \\
\rowcolor{violet!3}\quad w/o State & \tablenum[mode=text,detect-weight=true,table-format=2.1]{32.4} & \tablenum[mode=text,detect-weight=true,table-format=2.1]{23.9} & \tablenum[mode=text,detect-weight=true,table-format=2.1]{18.5} & \tablenum[mode=text,detect-weight=true,table-format=2.2]{4.90} & \underline{\tablenum[mode=text,detect-weight=true,table-format=2.1]{32.0}} & \underline{\tablenum[mode=text,detect-weight=true,table-format=2.1]{26.6}} & \underline{\tablenum[mode=text,detect-weight=true,table-format=2.1]{18.7}} & \tablenum[mode=text,detect-weight=true,table-format=2.2]{7.19} & \tablenum[mode=text,detect-weight=true,table-format=2.1]{30.6} & \tablenum[mode=text,detect-weight=true,table-format=2.1]{20.8} & \underline{\tablenum[mode=text,detect-weight=true,table-format=2.1]{15.1}} & \tablenum[mode=text,detect-weight=true,table-format=2.2]{13.50} & \tablenum[mode=text,detect-weight=true,table-format=2.1]{31.6} & \tablenum[mode=text,detect-weight=true,table-format=2.1]{23.9} & \underline{\tablenum[mode=text,detect-weight=true,table-format=2.1]{17.3}} & \tablenum[mode=text,detect-weight=true,table-format=2.2]{7.59} \\
\rowcolor{violet!3}\quad w/o Memory & \tablenum[mode=text,detect-weight=true,table-format=2.1]{25.6} & \tablenum[mode=text,detect-weight=true,table-format=2.1]{17.7} & \tablenum[mode=text,detect-weight=true,table-format=2.1]{13.7} & \tablenum[mode=text,detect-weight=true,table-format=2.2]{7.09} & \tablenum[mode=text,detect-weight=true,table-format=2.1]{23.3} & \tablenum[mode=text,detect-weight=true,table-format=2.1]{19.3} & \tablenum[mode=text,detect-weight=true,table-format=2.1]{13.1} & \tablenum[mode=text,detect-weight=true,table-format=2.2]{10.49} & \tablenum[mode=text,detect-weight=true,table-format=2.1]{14.8} & \tablenum[mode=text,detect-weight=true,table-format=2.1]{8.8} & \tablenum[mode=text,detect-weight=true,table-format=2.1]{6.8} & \tablenum[mode=text,detect-weight=true,table-format=2.2]{17.84} & \tablenum[mode=text,detect-weight=true,table-format=2.1]{20.1} & \tablenum[mode=text,detect-weight=true,table-format=2.1]{14.4} & \tablenum[mode=text,detect-weight=true,table-format=2.1]{10.5} & \tablenum[mode=text,detect-weight=true,table-format=2.2]{10.72} \\
\addlinespace[2pt]
\rowcolor{violet!8}Qwen3.8-27B & \underline{\tablenum[mode=text,detect-weight=true,table-format=2.1]{36.9}} & \underline{\tablenum[mode=text,detect-weight=true,table-format=2.1]{25.1}} & \underline{\tablenum[mode=text,detect-weight=true,table-format=2.1]{17.3}} & \tablenum[mode=text,detect-weight=true,table-format=2.2]{2.09} & {\bfseries \tablenum[mode=text,detect-weight=true,table-format=2.1]{26.2}} & {\bfseries \tablenum[mode=text,detect-weight=true,table-format=2.1]{19.1}} & {\bfseries \tablenum[mode=text,detect-weight=true,table-format=2.1]{11.6}} & \tablenum[mode=text,detect-weight=true,table-format=2.2]{3.45} & {\bfseries \tablenum[mode=text,detect-weight=true,table-format=2.1]{32.2}} & {\bfseries \tablenum[mode=text,detect-weight=true,table-format=2.1]{22.8}} & {\bfseries \tablenum[mode=text,detect-weight=true,table-format=2.1]{14.4}} & \tablenum[mode=text,detect-weight=true,table-format=2.2]{7.04} & {\bfseries \tablenum[mode=text,detect-weight=true,table-format=2.1]{30.8}} & {\bfseries \tablenum[mode=text,detect-weight=true,table-format=2.1]{21.8}} & {\bfseries \tablenum[mode=text,detect-weight=true,table-format=2.1]{13.9}} & \tablenum[mode=text,detect-weight=true,table-format=2.2]{3.66} \\
\rowcolor{violet!3}\quad w/o Search & {\bfseries \tablenum[mode=text,detect-weight=true,table-format=2.1]{40.6}} & {\bfseries \tablenum[mode=text,detect-weight=true,table-format=2.1]{27.7}} & \tablenum[mode=text,detect-weight=true,table-format=2.1]{14.9} & \tablenum[mode=text,detect-weight=true,table-format=2.2]{0.00} & \tablenum[mode=text,detect-weight=true,table-format=2.1]{16.3} & \tablenum[mode=text,detect-weight=true,table-format=2.1]{12.4} & \tablenum[mode=text,detect-weight=true,table-format=2.1]{4.6} & \tablenum[mode=text,detect-weight=true,table-format=2.2]{0.00} & \underline{\tablenum[mode=text,detect-weight=true,table-format=2.1]{27.5}} & \tablenum[mode=text,detect-weight=true,table-format=2.1]{15.2} & \tablenum[mode=text,detect-weight=true,table-format=2.1]{7.2} & \tablenum[mode=text,detect-weight=true,table-format=2.2]{0.00} & \underline{\tablenum[mode=text,detect-weight=true,table-format=2.1]{26.5}} & \tablenum[mode=text,detect-weight=true,table-format=2.1]{17.3} & \tablenum[mode=text,detect-weight=true,table-format=2.1]{8.2} & \tablenum[mode=text,detect-weight=true,table-format=2.2]{0.00} \\
\rowcolor{violet!3}\quad w/o State & \tablenum[mode=text,detect-weight=true,table-format=2.1]{30.9} & \tablenum[mode=text,detect-weight=true,table-format=2.1]{23.3} & {\bfseries \tablenum[mode=text,detect-weight=true,table-format=2.1]{17.6}} & \tablenum[mode=text,detect-weight=true,table-format=2.2]{1.36} & \underline{\tablenum[mode=text,detect-weight=true,table-format=2.1]{21.7}} & \underline{\tablenum[mode=text,detect-weight=true,table-format=2.1]{16.7}} & \underline{\tablenum[mode=text,detect-weight=true,table-format=2.1]{9.2}} & \tablenum[mode=text,detect-weight=true,table-format=2.2]{2.37} & \tablenum[mode=text,detect-weight=true,table-format=2.1]{21.9} & \underline{\tablenum[mode=text,detect-weight=true,table-format=2.1]{15.5}} & \underline{\tablenum[mode=text,detect-weight=true,table-format=2.1]{11.6}} & \tablenum[mode=text,detect-weight=true,table-format=2.2]{2.85} & \tablenum[mode=text,detect-weight=true,table-format=2.1]{23.8} & \underline{\tablenum[mode=text,detect-weight=true,table-format=2.1]{17.7}} & \underline{\tablenum[mode=text,detect-weight=true,table-format=2.1]{12.0}} & \tablenum[mode=text,detect-weight=true,table-format=2.2]{2.13} \\
\rowcolor{violet!3}\quad w/o Memory & \tablenum[mode=text,detect-weight=true,table-format=2.1]{21.9} & \tablenum[mode=text,detect-weight=true,table-format=2.1]{15.4} & \tablenum[mode=text,detect-weight=true,table-format=2.1]{11.3} & \tablenum[mode=text,detect-weight=true,table-format=2.2]{1.45} & \tablenum[mode=text,detect-weight=true,table-format=2.1]{15.7} & \tablenum[mode=text,detect-weight=true,table-format=2.1]{12.7} & \tablenum[mode=text,detect-weight=true,table-format=2.1]{6.8} & \tablenum[mode=text,detect-weight=true,table-format=2.2]{3.02} & \tablenum[mode=text,detect-weight=true,table-format=2.1]{13.4} & \tablenum[mode=text,detect-weight=true,table-format=2.1]{9.0} & \tablenum[mode=text,detect-weight=true,table-format=2.1]{5.2} & \tablenum[mode=text,detect-weight=true,table-format=2.2]{5.66} & \tablenum[mode=text,detect-weight=true,table-format=2.1]{16.0} & \tablenum[mode=text,detect-weight=true,table-format=2.1]{11.6} & \tablenum[mode=text,detect-weight=true,table-format=2.1]{7.1} & \tablenum[mode=text,detect-weight=true,table-format=2.2]{2.99} \\
\bottomrule
\end{tabular*}
\end{table*}

\paragraph{Scale and Capability Classes.}
\cref{tab:stats} summarizes episodes by information-access and state-tracking requirements.
GUI-Only relies on observed GUI evidence, Active requires off-screen queries for at least one decision, and Long-Term requires sustained tracking of interleaved needs, taking priority when requirements overlap.
Alongside these requirements, the benchmark tests restraint in both no-need controls and positive episodes.
The 37 no-need controls assess whether agents avoid unnecessary commitments, with 11 requiring queries to rule out plausible needs.
Positive episodes also test restraint amid routine phone activity, as 66.4\% of frames within positive episodes (68.7\% overall in \cref{tab:stats}) fall outside all reference intervention windows, which average 2.8 frames.
At these moments, agents must avoid turning routine information or emerging need cues into unwarranted commitments, withholding assistance until opportunities arise.

\paragraph{Task and Life Coverage.}
For coverage statistics, each of the 472 reference needs and 37 no-need controls contributes one unit, yielding 509 units.
\cref{fig:distribution} shows their separate distributions across seven task categories and nine life scenarios, with controls assigned to No Intervention.
\cref{fig:tasks} illustrates each of the six assistance categories with an Active example linking GUI cues, decisive off-screen facts, and a proposal.

\subsection{Online Evaluation Protocol}
\label{sec:runtime}

\paragraph{Agent Interaction.}
Each episode replays a GUI stream with aligned, queryable phone state (\cref{fig:loop}).
At step $i$, the input $h_i$ contains up to three recent screenshots, available query results, retained memory, the read-only tool catalog, and the remaining budget.
Future observations, the remaining episode length, and reference annotations stay hidden.
Our default harness maintains candidate needs in persistent NeedThreads, although other memory representations are permitted.
The agent follows \cref{eq:action}, with each Commit fixing its proposals at $t_i$ while interaction continues.

\paragraph{Evaluation Metrics.}
\label{sec:metrics}
One-to-one matching fixes a reference need $n_k$ and an acceptable option $m$ for each matched proposal $\hat{p}=(\hat{n},\hat{c})$.
Across three nested checks,
Need uses an LLM-based judge~\cite{zheng2023judging} to test whether the predicted need matches the reference, Time tests whether the submission falls in $T_{k,m}$, and Evidence requires the proposal to satisfy $C_{k,m}$ with factual premises supported by evidence $\mathcal{A}_i$ acquired before Commit.
Full validity requires:
\begin{equation}
\label{eq:valid}
\operatorname{Need}(\hat{n},n_k)\land[t_i\in T_{k,m}]\land\operatorname{Evidence}(\hat{p},C_{k,m},\mathcal{A}_i).
\end{equation}

Evidence is limited to screenshots and accepted query results obtained before Commit, including those no longer present in $h_i$.
We compute micro-averaged precision, recall, and F1 at each level over retained predictions and reference needs using one-to-one matching.
For Time and Evidence, out-of-window and no-need commitments count as false positives, assessing restraint throughout the stream.
Recall measures need coverage, while F1 balances coverage against invalid commitments.
Evidence F1 is the primary metric.
The evaluator matched human review on all Need, Time,
and Evidence verdicts in 93 of 100 randomly audited episodes.

\section{Experiments}
\label{sec:experiments}

We evaluate thirteen multimodal models on 373 episodes to study commitments beyond need matching.
\cref{sec:setup} details models and settings, \cref{sec:main} compares Need--Time--Evidence scores across capability classes, \cref{sec:ablation} examines Search and persistent-state effects, and \cref{sec:analysis} analyzes missed opportunities and unnecessary interventions.
Additional results, ablations, fine-grained error diagnostics, and cross-judge sensitivity analysis are provided in Appendix~\ref{sec:supp-experiments}.
Human scoring audits and failure handling are detailed in Appendix~\ref{sec:supp-metrics}, and runtime configurations in Appendix~\ref{sec:supp-reproducibility}.

\subsection{Experimental Setup}
\label{sec:setup}

\paragraph{Models.}
We evaluate 13 models, comprising six frontier commercial models and seven open-weight models. The open-weight models include three medium-size models (27--35B) and four small models (7--10B) (\cref{tab:main}).

\paragraph{Evaluation Settings.}
All models share 373 frozen episodes, agent prompt, read-only tools, and fixed evaluation pipeline, without model-specific protocol tuning.
Each episode permits 20 accepted queries; Step reports their mean count per episode.
Temperature is 0 where supported.
After terminal protocol failures, partial submissions are discarded and reference needs count as false negatives.
Failed no-need runs do not affect micro-F1 or count as correct rejections.

\subsection{Main Results}
\label{sec:main}

\finding{ProSeek-Bench extends evaluation beyond need recognition by assessing agent-chosen timing and acquired-evidence support, revealing that broader coverage does not ensure timely, grounded, or restrained assistance, even among frontier models.}

\paragraph{Persistent Reliability Gaps.}
GPT-6.1 Sol leads with an overall Evidence F1 of 42.6, while GUI-Only Evidence F1 peaks at 44.0 (\cref{tab:main}).
Difficulty therefore persists in translating observable evidence into valid assistance, extending beyond off-screen retrieval and long-term tracking.
Frontier API models outperform the evaluated open-weight models in Evidence F1 across all three capability classes, yet substantial room for improvement remains.
Because proposals are evaluated before GUI execution, these results expose limitations in deciding what assistance the context warrants.

\newsavebox{\casepairbox}
\begin{figure*}[t]
\centering
\sbox{\casepairbox}{\includegraphics[width=0.31779\textwidth]{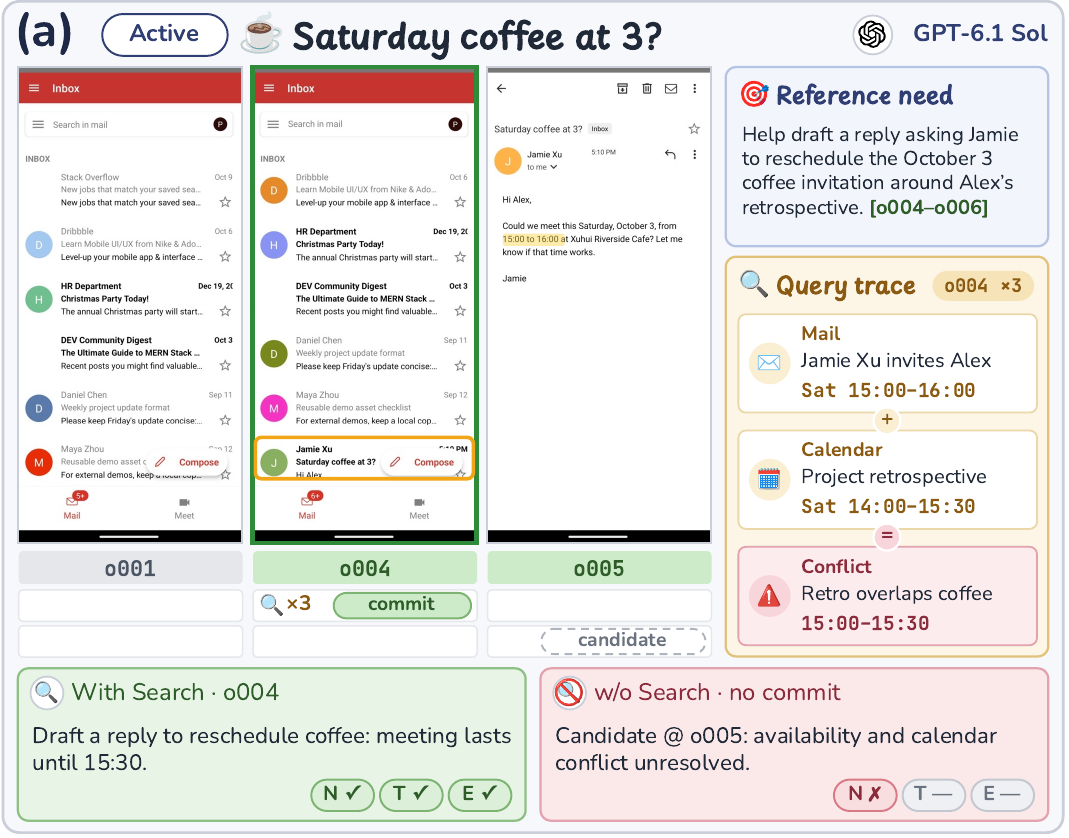}}%
\begin{minipage}[t]{0.642\textwidth}
\vspace{0pt}
\centering
\begin{subcaptiongroup}%
\phantomsubcaption\label{fig:ablation-search}%
\usebox{\casepairbox}\hfill
\phantomsubcaption\label{fig:ablation-memory}%
\includegraphics[height=\ht\casepairbox]{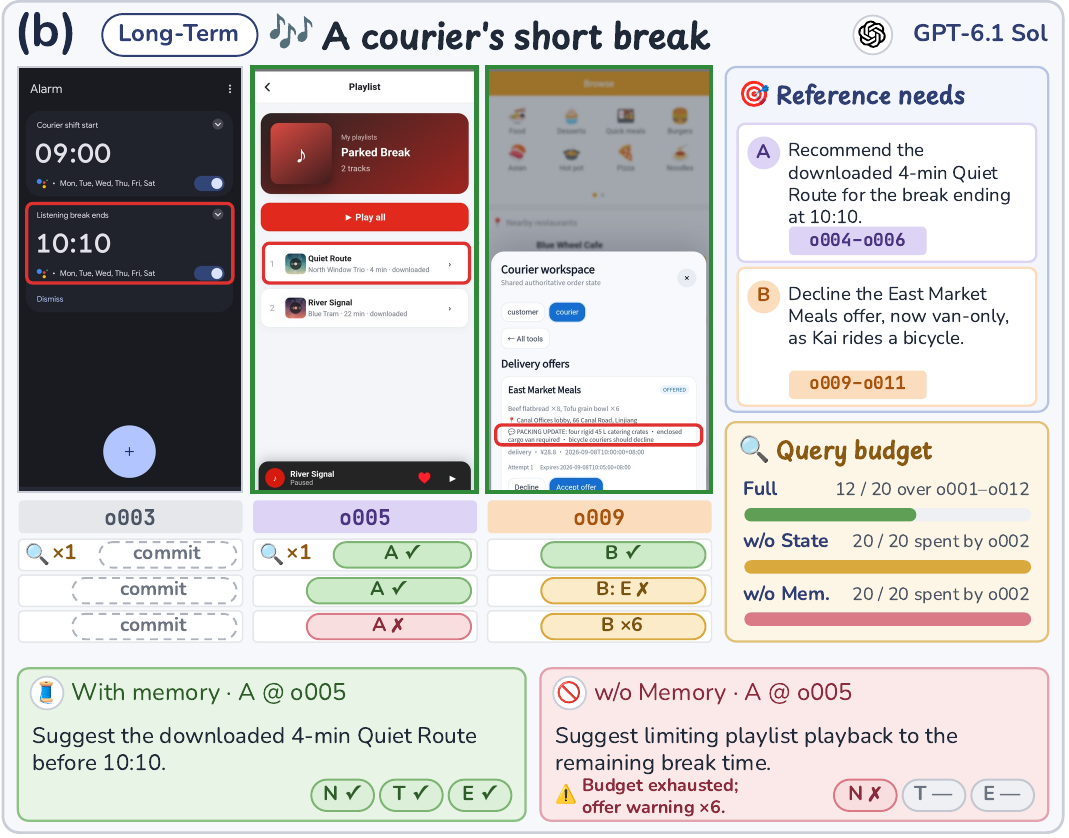}%
\end{subcaptiongroup}
\caption{\textbf{Ablation Examples.} GPT-6.1 Sol traces illustrate (a)~Search ablation in an Active episode and (b)~memory ablation in a Long-Term episode. Red boxes mark decisive GUI facts, and tinted frame labels indicate reference windows.}
\label{fig:ablation-cases}
\end{minipage}\hfill
\begin{minipage}[t]{0.343\textwidth}
\vspace{0pt}
\centering
\includegraphics[width=\linewidth]{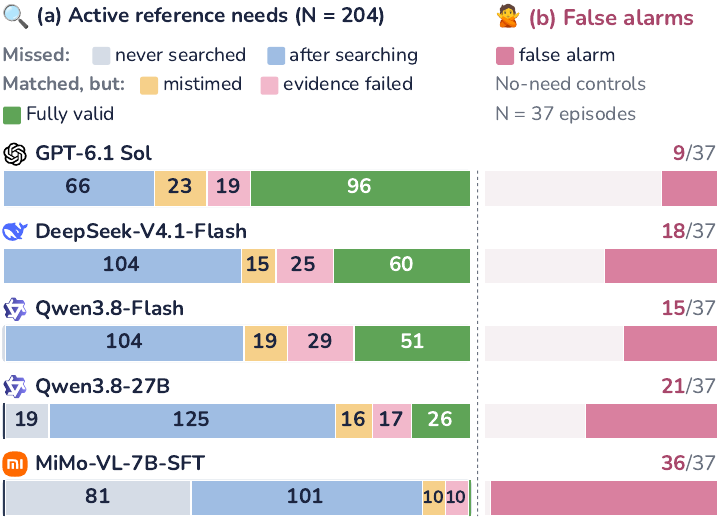}
\caption{\textbf{Failure Analysis.} (a)~Active outcomes; misses split by episode-level Search. (b)~False alarms on no-need controls.}
\label{fig:errors}
\end{minipage}
\end{figure*}

\paragraph{Exposing Evaluation Blind Spots.}
For GPT-6.1 Sol, 30.2\% of its 325 Need-matched reference needs lack a fully valid commitment: 54 fail Time and another 44 fail Evidence.
Recognized needs may therefore receive proposals outside the intervention window or without decisive requirements resolved using acquired evidence.
No-need controls separately isolate unnecessary intervention: even GPT-6.1 Sol commits on 9 of 37 controls, and every evaluated model produces at least one false commitment (\cref{fig:errors}(b)).
ProSeek-Bench thus examines both whether recognized needs receive valid assistance and whether agents withhold assistance when none is warranted in the current situation.

\paragraph{Discriminating Model Behaviors.}
These checks also change model comparisons: on Long-Term episodes, Qwen3.8-Flash slightly leads Kimi-K3.1 Pro in Need F1 (40.9 vs.\ 39.8) but trails it in Evidence F1 (21.2 vs.\ 25.9).
Likewise, DeepSeek-V4.1-Flash achieves higher Need recall than Qwen3.8-Flash (58.3 vs.\ 51.5) but nearly identical Need F1 (39.7 vs.\ 39.8), as lower precision offsets broader coverage (\cref{tab:main}).
These contrasts distinguish opportunity recognition from selective, justified commitment, motivating better coordination of recognition, evidence use, and intervention decisions.

\subsection{Ablation Study}
\label{sec:ablation}

\finding{ProSeek-Bench shows why partial observability and temporal continuity matter for proactive commitment, with off-screen evidence and persistent state shaping agents' decisions in different ways.}

\paragraph{Beyond Passively Supplied Context.}
\cref{tab:nosearch} shows that disabling Search affects capability classes differently.
We disable queries, keeping GUI streams, persistent state, and scoring unchanged.
Across four models, GUI-Only Evidence F1 changes by at most 3.4 points, whereas Active Evidence F1 drops 7.0--30.9 points.
For GPT-6.1 Sol, Active Evidence F1 falls from 43.3 to 12.4, and Need F1 from 62.3 to 29.5.
Since Need matching requires no acquired evidence, Search affects not only how well proposals are grounded but also which needs agents commit.
\cref{fig:ablation-cases}(a) shows GPT-6.1 Sol verifying a calendar conflict and committing validly with Search, but leaving it uncommitted otherwise.
These results support treating phone information as queryable world state rather than assuming prior observation.

\paragraph{Beyond Isolated Observations.}
Removing persistent memory (\emph{w/o Memory}) reduces Long-Term Evidence F1 by 63.9--78.2\% across four models, including a drop from 40.9 to 8.9 for GPT-6.1 Sol.
Retaining only committed need texts (\emph{w/o State}) partially restores its score to 23.9, still below the full-state result of 40.9.
Both variants retain recent screenshots, Search access, and the same scoring protocol.
\cref{fig:ablation-cases}(b) illustrates this gap, with both restricted-state variants exhausting their query budgets by o002 and \emph{w/o Memory} repeating the same warning six times.
These results suggest that recent GUI observations or a record of past commitments alone are insufficient to recover the full setting's performance across interleaved activities.
The full setting preserves unresolved candidates, acquired evidence, and query history as new observations arrive; the comparison tests this persistent state as a whole rather than NeedThreads alone.
This supports evaluating proactive agents over 
continuous streams rather than as independent prediction instances.

\subsection{Error Analysis}
\label{sec:analysis}

\finding{ProSeek-Bench reveals that agents struggle to select appropriate intervention opportunities, both missing warranted needs and committing when no assistance is needed.}

\paragraph{Missed Opportunities Despite Search.}
Using human-adjudicated reference needs, intervention windows, and supporting claims, \cref{fig:errors}(a) separates unmatched needs from commitments that fail timing or evidence checks.
Unmatched needs form the largest failure category across five models on Active episodes.
Of the 204 reference needs, 66--125 per model remain unmatched in episodes containing accepted searches.
An accepted search records tool use, but does not establish that the decisive facts were retrieved or used to formulate a matching proposal.
The breakdown distinguishes failures to commit to needs from failures to satisfy the timing and evidence requirements of matched proposals.

\paragraph{Unnecessary Commitments Despite Need Coverage.}
\cref{tab:main} and \cref{fig:errors}(b) show that lower need coverage need not imply greater restraint.
Qwen3.8-27B has lower overall Need recall than Qwen3.8-Flash (36.2 vs.\ 51.5), yet makes false commitments on more no-need controls (21/37 vs.\ 15/37).
Eleven controls require off-screen evidence to rule out plausible needs, so deciding not to intervene may itself require information seeking.
These findings highlight the importance of recognizing when to offer or withhold assistance.

\section{Conclusion}
\label{sec:conclusion}
Reliable proactive assistance requires more than predicting plausible user needs; it depends on actively acquiring decisive evidence and judging whether that evidence warrants immediate commitment or continued restraint.
\method formalizes this challenge in evolving, queryable phone worlds through nested Need--Time--Evidence evaluation, separating available facts from acquired evidence and need recognition from justified intervention.
Experiments across 13 models show that broad need coverage frequently masks mistimed, unverified, or unnecessary submissions, even with active Search and persistent memory.
By exposing critical blind spots that traditional answer-matching benchmarks overlook, \method establishes an indispensable diagnostic foundation for proactive mobile agents, shifting the paradigm from speculative intent guessing toward trustworthy, evidence-grounded, and well-timed assistance.

\section*{LLM Usage Statement}

Codex assisted with code development and language editing, and Claude with figure preparation and language editing. Research uses of LLMs in data construction and evaluation are described in \cref{sec:benchmark} and the appendices. Human authors verified the assisted work and take responsibility for the methodology and results.

\par
{\small\bibliographystyle{ieeenat_fullname}\bibliography{main}}

@String(ECCV= {Eur. Conf. Comput. Vis.})

@String(ECCV  = {ECCV})

@inproceedings{yang2026fingertip,
  title       = {{FingerTip 20K}: A Benchmark for Proactive and Personalized Mobile {LLM} Agents},
  author      = {Yang, Qinglong and Li, Haoming and Zhao, Haotian and Yan, Xiaokai and Ding, Jingtao and Xu, Fengli and Li, Yong},
  booktitle   = {International Conference on Learning Representations},
  year        = {2026},
  url         = {https://proceedings.iclr.cc/paper_files/paper/2026/hash/88f43bcddeefc0d2899153bdab07981d-Abstract-Conference.html},
  pages       = {85009--85029}
}

@inproceedings{kong2026proactivemobile,
  title       = {{ProactiveMobile}: A Comprehensive Benchmark for Boosting Proactive Intelligence on Mobile Devices},
  author      = {Kong, Dezhi and Feng, Zhengzhao and Liang, Qiliang and Wang, Hao and Sun, Haofei and Yang, Changpeng and Li, Yang and Zhou, Peng and Nie, Shuai and Wang, Hongzhen and Zhou, Linfeng and Jia, Hao and Xu, Jiaming and Shi, Runyu and Huang, Ying},
  booktitle   = {Proceedings of the IEEE/CVF Conference on Computer Vision and Pattern Recognition},
  year        = {2026},
  url         = {https://openaccess.thecvf.com/content/CVPR2026/html/Kong_ProactiveMobile_A_Comprehensive_Benchmark_for_Boosting_Proactive_Intelligence_On_Mobile_CVPR_2026_paper.html},
  pages       = {27503--27513}
}

@article{chai2026pira,
  title       = {{PIRA-Bench}: A Transition from Reactive {GUI} Agents to {GUI}-based Proactive Intent Recommendation Agents},
  author      = {Chai, Yuxiang and Tang, Shunye and Xiao, Han and Liu, Rui and Li, Hongsheng},
  journal     = {arXiv preprint arXiv:2603.08013},
  year        = {2026},
  url         = {https://arxiv.org/abs/2603.08013}
}

@article{chen2026knowu,
  title       = {{KnowU-Bench}: Towards Interactive, Proactive, and Personalized Mobile Agent Evaluation},
  author      = {Chen, Tongbo and Lu, Zhengxi and Xu, Zhan and Shao, Guocheng and Zhao, Shaohan and Tang, Fei and Du, Yong and Song, Kaitao and Liu, Yizhou and Yan, Yuchen and Zhang, Wenqi and Tan, Xu and Lu, Weiming and Xiao, Jun and Zhuang, Yueting and Shen, Yongliang},
  journal     = {arXiv preprint arXiv:2604.08455},
  year        = {2026},
  url         = {https://arxiv.org/abs/2604.08455}
}

@article{act2intention2026,
  title       = {{Act2Intention}: A Benchmark For Developing Active Mobile Agents Through Inferring User Intention from {GUI} Actions},
  author      = {Yan, Xiaokai and Ding, Jingtao and Li, Yong and Yu, Zhiwen},
  journal     = {Proceedings of the ACM on Interactive, Mobile, Wearable and Ubiquitous Technologies},
  year        = {2026},
  url         = {https://doi.org/10.1145/3831658},
  volume      = {10},
  number      = {3},
  pages       = {1--34},
  doi         = {10.1145/3831658}
}

@article{proagentbench2026,
  title       = {{ProAgentBench}: Evaluating {LLM} Agents for Proactive Assistance with Real-World Data},
  author      = {Tang, Yuanbo and Tang, Huaze and Cao, Tingyu and Nguyen, Lam and Zhang, Anping and Cao, Xinwen and Liu, Chunkang and Ding, Wenbo and Li, Yang},
  journal     = {arXiv preprint arXiv:2602.04482},
  year        = {2026},
  url         = {https://arxiv.org/abs/2602.04482}
}

@article{pare2026,
  title       = {Proactive Agent Research Environment: Simulating Active Users to Evaluate Proactive Assistants},
  author      = {Nathani, Deepak and Zhang, Cheng and Huan, Chang and Shan, Jiaming and Yang, Yinfei and Patel, Alkesh and Gan, Zhe and Wang, William Yang and Saxon, Michael and Wang, Xin Eric},
  journal     = {arXiv preprint arXiv:2604.00842},
  year        = {2026},
  url         = {https://arxiv.org/abs/2604.00842}
}

@inproceedings{vinci2_2026,
  title       = {{Vinci2}: Providing Proactive Assistance in Continuous Egocentric Videos},
  author      = {Gong, Sitong and Yan, Tianyu and Kang, Caixin and Zheng, Bo and Ruan, Xiang and Lu, Huchuan and Zhang, Kaipeng and Sato, Yoichi and Huang, Yifei},
  booktitle   = {Computer Vision -- ECCV 2026},
  year        = {2026},
  url         = {https://link.springer.com/chapter/10.1007/978-3-032-37138-6_9},
  pages       = {156--174},
  doi         = {10.1007/978-3-032-37138-6_9}
}

@article{hu2026proacteval,
  title       = {Anticipate and Learn: Unleashing Idle-Time Compute in Proactive Agents},
  author      = {Hu, Haoyi and Lyu, Qirong and Kong, Xianghan and Liu, Weiwen and Lin, Jianghao and Guo, Zixuan and Xu, Yan and Wang, Yasheng and Zhang, Weinan and Yu, Yong},
  journal     = {arXiv preprint arXiv:2605.25971},
  year        = {2026},
  url         = {https://arxiv.org/abs/2605.25971}
}

@article{egosocial2025,
  title       = {{EgoSocial}: Benchmarking Proactive Intervention Ability of Omnimodal {LLMs} via Egocentric Social Interaction Perception},
  author      = {Wang, Xijun and Sharma, Tanay and Kulshrestha, Achin and Meka, Abhimitra and Purohit, Aveek and Manocha, Dinesh},
  journal     = {arXiv preprint arXiv:2510.13105},
  year        = {2025},
  url         = {https://arxiv.org/abs/2510.13105}
}

@inproceedings{streamready2026,
  title       = {{StreamReady}: Learning What to Answer and When in Long Streaming Videos},
  author      = {Azad, Shehreen and Vineet, Vibhav and Rawat, Yogesh S.},
  booktitle   = {Proceedings of the IEEE/CVF Conference on Computer Vision and Pattern Recognition},
  pages       = {40494--40504},
  year        = {2026},
  url         = {https://sacrcv.github.io/StreamReady-website/}
}

@inproceedings{contextagent,
  title       = {{ContextAgent}: Context-Aware Proactive {LLM} Agents with Open-World Sensory Perceptions},
  author      = {Yang, Bufang and Xu, Lilin and Zeng, Liekang and Liu, Kaiwei and Jiang, Siyang and Lu, Wenrui and Chen, Hongkai and Jiang, Xiaofan and Xing, Guoliang and Yan, Zhenyu},
  booktitle   = {Advances in Neural Information Processing Systems},
  year        = {2025},
  url         = {https://proceedings.nips.cc/paper_files/paper/2025/hash/f4e5cd2079f5a6cf5176818add841531-Abstract-Conference.html},
  pages       = {167509--167543},
  doi         = {10.52202/085713-5582}
}

@inproceedings{rawles2025androidworld,
  title       = {{AndroidWorld}: A Dynamic Benchmarking Environment for Autonomous Agents},
  author      = {Rawles, Christopher and Clinckemaillie, Sarah and Chang, Yifan and Waltz, Jonathan and Lau, Gabrielle and Fair, Marybeth and Li, Alice and Bishop, William and Li, Wei and Campbell-Ajala, Folawiyo and Toyama, Daniel and Berry, Robert and Tyamagundlu, Divya and Lillicrap, Timothy and Riva, Oriana},
  booktitle   = {International Conference on Learning Representations},
  year        = {2025},
  url         = {https://proceedings.iclr.cc/paper_files/paper/2025/hash/01a83bc2f2732a58e6aa731e659e7101-Abstract-Conference.html},
  pages       = {406--441}
}

@article{kong2026mobileworld,
  title       = {{MobileWorld}: Benchmarking Autonomous Mobile Agents in Agent-User Interactive and {MCP}-Augmented Environments},
  author      = {Kong, Quyu and Zhang, Xu and Yang, Zhenyu and Gao, Nolan and Liu, Chen and Tong, Panrong and Cai, Chenglin and Zhou, Hanzhang and Zhang, Jianan and Chen, Liangyu and Liu, Zhidan and Hoi, Steven and Wang, Yue},
  journal     = {arXiv preprint arXiv:2512.19432},
  year        = {2025},
  url         = {https://arxiv.org/abs/2512.19432}
}

@article{jang2026iosworld,
  title       = {{iOSWorld}: A Benchmark for Personally Intelligent Phone Agents},
  author      = {Jang, Lawrence Keunho and Woodside, Mareks and Carom, Geronimo and Jang, Andrew Keunwoo and Koh, Jing Yu and Salakhutdinov, Ruslan},
  journal     = {arXiv preprint arXiv:2606.09764},
  year        = {2026},
  url         = {https://arxiv.org/abs/2606.09764}
}

@inproceedings{wu2026mobilegym,
  title       = {{MobileGym}: A Verifiable and Highly Parallel Simulation Platform for Mobile {GUI} Agent Research},
  author      = {Wu, Dingbang and Hao, Rui and Wang, Haiyang and Wu, Shuzhe and Xiao, Han and Li, Zhenghong and Zhou, Bojiang and Ju, Zheng and Liu, Zichen and Fan, Lue and Zhang, Zhaoxiang},
  booktitle   = {Proceedings of the 2026 Conference on Empirical Methods in Natural Language Processing},
  year        = {2026},
  url         = {https://aclanthology.org/2026.emnlp-main.1009/},
  pages       = {23223--23247},
  doi         = {10.18653/2026.emnlp-main.1009}
}

@article{qin2025uitars,
  title       = {{UI-TARS}: Pioneering Automated {GUI} Interaction with Native Agents},
  author      = {Qin, Yujia and Ye, Yining and Fang, Junjie and others},
  journal     = {arXiv preprint arXiv:2501.12326},
  year        = {2025},
  url         = {https://arxiv.org/abs/2501.12326}
}

@article{ye2025mobileagentv3,
  title       = {{Mobile-Agent-v3}: Fundamental Agents for {GUI} Automation},
  author      = {Ye, Jiabo and Zhang, Xi and Xu, Haiyang and Liu, Haowei and Wang, Junyang and Zhu, Zhaoqing and Zheng, Ziwei and Gao, Feiyu and Cao, Junjie and Lu, Zhengxi and Liao, Jitong and Zheng, Qi and Huang, Fei and Zhou, Jingren and Yan, Ming},
  journal     = {arXiv preprint arXiv:2508.15144},
  year        = {2025},
  url         = {https://arxiv.org/abs/2508.15144}
}

@article{gu2025uivenus,
  title       = {{UI-Venus} Technical Report: Building High-performance {UI} Agents with {RFT}},
  author      = {Gu, Zhangxuan and Zeng, Zhengwen and Xu, Zhenyu and others},
  journal     = {arXiv preprint arXiv:2508.10833},
  year        = {2025},
  url         = {https://arxiv.org/abs/2508.10833}
}

@article{maiui,
  title       = {{MAI-UI} Technical Report: Real-World Centric Foundation {GUI} Agents},
  author      = {Zhou, Hanzhang and Zhang, Xu and Tong, Panrong and Zhang, Jianan and Chen, Liangyu and Kong, Quyu and Cai, Chenglin and Liu, Chen and Wang, Yue and Zhou, Jingren and Hoi, Steven},
  journal     = {arXiv preprint arXiv:2512.22047},
  year        = {2025},
  url         = {https://arxiv.org/abs/2512.22047}
}

@article{lu2024proactiveagent,
  title       = {Proactive Agent: Shifting {LLM} Agents from Reactive Responses to Active Assistance},
  author      = {Lu, Yaxi and Yang, Shenzhi and Qian, Cheng and Chen, Guirong and Luo, Qinyu and Wu, Yesai and Wang, Huadong and Cong, Xin and Zhang, Zhong and Lin, Yankai and Liu, Weiwen and Wang, Yasheng and Liu, Zhiyuan and Liu, Fangming and Sun, Maosong},
  journal     = {arXiv preprint arXiv:2410.12361},
  year        = {2024},
  url         = {https://arxiv.org/abs/2410.12361}
}

@inproceedings{zheng2023judging,
  title       = {Judging {LLM}-as-a-Judge with {MT-Bench} and {Chatbot Arena}},
  author      = {Zheng, Lianmin and Chiang, Wei-Lin and Sheng, Ying and Zhuang, Siyuan and Wu, Zhanghao and Zhuang, Yonghao and Lin, Zi and Li, Zhuohan and Li, Dacheng and Xing, Eric P. and Zhang, Hao and Gonzalez, Joseph E. and Stoica, Ion},
  booktitle   = {Advances in Neural Information Processing Systems},
  year        = {2023},
  url         = {https://papers.neurips.cc/paper_files/paper/2023/hash/91f18a1287b398d378ef22505bf41832-Abstract-Datasets_and_Benchmarks.html},
  pages       = {46595--46623},
  doi         = {10.52202/075280-2020}
}

@misc{openai2026gpt61sol,
  title       = {Addendum to {GPT-6 Astra} System Card: {GPT-6.1 Sol}},
  author      = {{OpenAI}},
  year        = {2026},
  howpublished= {\url{https://deploymentsafety.openai.com/gpt-6-1-sol}},
  url         = {https://deploymentsafety.openai.com/gpt-6-1-sol},
  note        = {Accessed November 14, 2026}
}

@misc{qwen2026qwen35,
  title       = {{Qwen3.5}: Towards Native Multimodal Agents},
  author      = {{Qwen Team}},
  year        = {2026},
  howpublished= {\url{https://qwen.ai/blog?id=qwen3.5}},
  url         = {https://qwen.ai/blog?id=qwen3.5},
  note        = {Accessed November 14, 2026}
}

@misc{qwen2026qwen38,
  title       = {{Qwen3.8-Max}: A New Bar for Coding and Cowork},
  author      = {{Qwen Team}},
  year        = {2026},
  howpublished= {\url{https://qwen.ai/blog?id=qwen3.8}},
  url         = {https://qwen.ai/blog?id=qwen3.8},
  note        = {Accessed November 14, 2026}
}

@techreport{kimi2026k3,
  title       = {{Kimi K3}: Open Frontier Intelligence},
  author      = {{Kimi Team}},
  institution = {Moonshot AI},
  year        = {2026},
  note        = {\url{https://github.com/MoonshotAI/Kimi-K3}},
  url         = {https://github.com/MoonshotAI/Kimi-K3}
}

@article{glm2026glm5,
  title       = {{GLM-5}: from Vibe Coding to Agentic Engineering},
  author      = {{GLM-5 Team}},
  journal     = {arXiv preprint arXiv:2602.15763},
  year        = {2026},
  url         = {https://arxiv.org/abs/2602.15763}
}

@article{deepseek2026v4,
  title       = {{DeepSeek-V4}: Towards Highly Efficient Million-Token Context Intelligence},
  author      = {{DeepSeek-AI}},
  journal     = {arXiv preprint arXiv:2606.19348},
  year        = {2026},
  url         = {https://arxiv.org/abs/2606.19348}
}

@article{seed2026seed20,
  title       = {{Seed2.0} Model Card: Towards Intelligence Frontier for Real-World Complexity},
  author      = {{ByteDance Seed}},
  journal     = {arXiv preprint arXiv:2607.00248},
  year        = {2026},
  url         = {https://arxiv.org/abs/2607.00248}
}

@article{gemma2026gemma4,
  title       = {{Gemma 4} Technical Report},
  author      = {{Gemma Team}},
  journal     = {arXiv preprint arXiv:2607.02770},
  year        = {2026},
  url         = {https://arxiv.org/abs/2607.02770}
}

@article{wang2025internvl35,
  title       = {{InternVL3.5}: Advancing Open-Source Multimodal Models in Versatility, Reasoning, and Efficiency},
  author      = {Wang, Weiyun and Gao, Zhangwei and Gu, Lixin and others},
  journal     = {arXiv preprint arXiv:2508.18265},
  year        = {2025},
  url         = {https://arxiv.org/abs/2508.18265}
}

@article{xiaomi2025mimovl,
  title       = {{MiMo-VL} Technical Report},
  author      = {{Xiaomi LLM-Core Team}},
  journal     = {arXiv preprint arXiv:2506.03569},
  year        = {2025},
  url         = {https://arxiv.org/abs/2506.03569}
}

@inproceedings{zhang2025appagent,
  title       = {{AppAgent}: Multimodal Agents as Smartphone Users},
  author      = {Chi Zhang and Zhao Yang and Jiaxuan Liu and Yanda Li and Yucheng Han and Xin Chen and Zebiao Huang and Bin Fu and Gang Yu},
  booktitle   = {Proceedings of the 2025 CHI Conference on Human Factors in Computing Systems},
  year        = {2025},
  url         = {https://dl.acm.org/doi/10.1145/3706598.3713600},
  pages       = {1--20},
  doi         = {10.1145/3706598.3713600}
}

@article{wang2024mobileagent,
  title       = {{Mobile-Agent}: Autonomous Multi-Modal Mobile Device Agent with Visual Perception},
  author      = {Junyang Wang and Haiyang Xu and Jiabo Ye and Ming Yan and Weizhou Shen and Ji Zhang and Fei Huang and Jitao Sang},
  journal     = {arXiv preprint arXiv:2401.16158},
  year        = {2024},
  url         = {https://arxiv.org/abs/2401.16158}
}

@inproceedings{cheng2024seeclick,
  title       = {{SeeClick}: Harnessing {GUI} Grounding for Advanced Visual {GUI} Agents},
  author      = {Kanzhi Cheng and Qiushi Sun and Yougang Chu and Fangzhi Xu and Yantao Li and Jianbing Zhang and Zhiyong Wu},
  booktitle   = {Proceedings of the 62nd Annual Meeting of the Association for Computational Linguistics (Volume 1: Long Papers)},
  year        = {2024},
  url         = {https://aclanthology.org/2024.acl-long.505/},
  pages       = {9313--9332},
  doi         = {10.18653/v1/2024.acl-long.505}
}

@inproceedings{you2024ferretui,
  title       = {{Ferret-UI}: Grounded Mobile {UI} Understanding with Multimodal {LLMs}},
  author      = {Keen You and Haotian Zhang and Eldon Schoop and Floris Weers and Amanda Swearngin and Jeffrey Nichols and Yinfei Yang and Zhe Gan},
  booktitle   = {Computer Vision -- ECCV 2024},
  year        = {2024},
  url         = {https://link.springer.com/chapter/10.1007/978-3-031-73039-9_14},
  pages       = {240--255},
  doi         = {10.1007/978-3-031-73039-9_14}
}

@inproceedings{rawles2023aitw,
  title       = {{Android} in the Wild: A Large-Scale Dataset for {Android} Device Control},
  author      = {Christopher Rawles and Alice Li and Daniel Rodriguez and Oriana Riva and Timothy Lillicrap},
  booktitle   = {Advances in Neural Information Processing Systems},
  year        = {2023},
  url         = {https://proceedings.neurips.cc/paper_files/paper/2023/hash/bbbb6308b402fe909c39dd29950c32e0-Abstract.html},
  pages       = {59708--59728},
  doi         = {10.52202/075280-2609}
}

@inproceedings{li2024androidcontrol,
  title       = {On the Effects of Data Scale on {UI} Control Agents},
  author      = {Wei Li and William Bishop and Alice Li and Chris Rawles and Folawiyo Campbell-Ajala and Divya Tyamagundlu and Oriana Riva},
  booktitle   = {Advances in Neural Information Processing Systems},
  year        = {2024},
  url         = {https://proceedings.neurips.cc/paper_files/paper/2024/hash/a79f3ef3b445fd4659f44648f7ea8ffd-Abstract-Datasets_and_Benchmarks_Track.html},
  pages       = {92130--92154},
  doi         = {10.52202/079017-2925}
}

@inproceedings{xu2025androidlab,
  title       = {{AndroidLab}: Training and Systematic Benchmarking of {Android} Autonomous Agents},
  author      = {Yifan Xu and Xiao Liu and Xueqiao Sun and Siyi Cheng and Hao Yu and Hanyu Lai and Shudan Zhang and Dan Zhang and Jie Tang and Yuxiao Dong},
  booktitle   = {Proceedings of the 63rd Annual Meeting of the Association for Computational Linguistics (Volume 1: Long Papers)},
  year        = {2025},
  url         = {https://aclanthology.org/2025.acl-long.107/},
  pages       = {2144--2166},
  doi         = {10.18653/v1/2025.acl-long.107}
}

@inproceedings{chen2025spabench,
  title       = {{SPA-Bench}: A Comprehensive Benchmark for {SmartPhone} Agent Evaluation},
  author      = {Jingxuan Chen and Derek Yuen and Bin Xie and Yuhao Yang and Gongwei Chen and Zhihao Wu and Li, Yixing and Xurui Zhou and Weiwen Liu and Shuai Wang and Kaiwen Zhou and Rui Shao and Liqiang Nie and Yasheng Wang and Jianye Hao and Jun Wang and Kun Shao},
  booktitle   = {International Conference on Learning Representations},
  year        = {2025},
  url         = {https://proceedings.iclr.cc/paper_files/paper/2025/hash/9a75f4dd9679aa4ff80a4e6f0a1dc700-Abstract-Conference.html},
  pages       = {61769--61806}
}

@article{zhang2025proassist,
  title       = {Proactive Assistant Dialogue Generation from Streaming Egocentric Videos},
  author      = {Yichi Zhang and Xin Luna Dong and Zhaojiang Lin and Andrea Madotto and Anuj Kumar and Babak Damavandi and Joyce Chai and Seungwhan Moon},
  journal     = {arXiv preprint arXiv:2506.05904},
  year        = {2025},
  url         = {https://arxiv.org/abs/2506.05904}
}

@article{pibench2026,
  title       = {$\pi$-Bench: Evaluating Proactive Personal Assistant Agents in Long-Horizon Workflows},
  author      = {Haoran Zhang and Luxin Xu and Zhilin Wang and Runquan Gui and Shunkai Zhang and Haodi Lei and Zihao He and Bingsu He and Chicheng Qin and Tong Zhu and Xiaoye Qu and Yang Yang and Yu Cheng and Yafu Li},
  journal     = {arXiv preprint arXiv:2605.14678},
  year        = {2026},
  url         = {https://arxiv.org/abs/2605.14678}
}

@article{lin2026claw,
  title       = {{Claw-Anything}: Benchmarking Always-On Personal Assistants with Broader Access to User's Digital World},
  author      = {Yusong Lin and Xinyuan Liang and Haiyang Wang and Qipeng Gu and Siqi Cheng and Jiangui Chen and Shuzhe Wu and Feiyang Pan and Lue Fan and Sanyuan Zhao and Dandan Tu},
  journal     = {arXiv preprint arXiv:2605.26086},
  year        = {2026},
  url         = {https://arxiv.org/abs/2605.26086}
}

@article{vibelifebench2026,
  title       = {{VibeLifeBench}: Can Your Life Agent Be Proactive and Persistent in a Living World?},
  author      = {{Xiaohongshu Dots Studio} and {Evolvent AI}},
  journal     = {arXiv preprint arXiv:2608.10875},
  year        = {2026},
  url         = {https://arxiv.org/abs/2608.10875}
}

@article{hong2025glmv,
  title       = {{GLM-4.5V} and {GLM-4.1V-Thinking}: Towards Versatile Multimodal Reasoning with Scalable Reinforcement Learning},
  author      = {{GLM-V Team} and Hong, Wenyi and Yu, Wenmeng and others},
  journal     = {arXiv preprint arXiv:2507.01006},
  year        = {2025},
  url         = {https://arxiv.org/abs/2507.01006}
}

@article{stepfun2026step3vl,
  title       = {{STEP3-VL-10B} Technical Report},
  author      = {{Multimodal Intelligence Team, StepFun}},
  journal     = {arXiv preprint arXiv:2601.09668},
  year        = {2026},
  url         = {https://arxiv.org/abs/2601.09668}
}
\clearpage
\setcounter{tocdepth}{2}
{\small\setlength{\parskip}{0pt}\tableofcontents}
\clearpage
\appendix
\renewcommand{\theHsection}{appendix.\Alph{section}}
\renewcommand{\thetable}{\thesection\arabic{table}}
\renewcommand{\thefigure}{\thesection\arabic{figure}}
\renewcommand{\theequation}{\thesection\arabic{equation}}
\renewcommand{\theHtable}{\theHsection.\arabic{table}}
\renewcommand{\theHfigure}{\theHsection.\arabic{figure}}
\renewcommand{\theHequation}{\theHsection.\arabic{equation}}
\makeatletter
\@addtoreset{table}{section}\@addtoreset{figure}{section}\@addtoreset{equation}{section}
\makeatother
\setcounter{topnumber}{1}
\setcounter{totalnumber}{1}
\renewcommand{\topfraction}{0.88}
\renewcommand{\textfraction}{0.10}
\section{Benchmark Construction and Dataset}
\label{sec:supp-dataset}
\suppressfloats[t]

This appendix details the task formulation, phone-first data construction, human reference annotation, and validation underlying \method.

\subsection{Task and Evaluation Units}
\label{sec:supp-units}

\paragraph{Online task.}
\method evaluates online need commitment, where agents choose Search, Wait, or Commit as phone activity unfolds.
Commit records assistance proposals and their claims at the chosen frame; interaction and scoring details appear in Appendix~\ref{sec:supp-evaluation}.

\paragraph{Reference and evaluation units.}
Each scenario forms one replayable episode, which may contain multiple reference needs.
A need $n_k$ may admit several acceptable options $m$, each with its own intervention window $T_{k,m}$ and reference claims $C_{k,m}$, but remains a single evaluation target.
Its need-level window is $T_k=\bigcup_m T_{k,m}$.
The release contains 336 positive episodes with 472 needs and 518 options, plus 37 no-need controls.
Descriptive coverage counts each need and each control once, yielding 509 coverage units.

\paragraph{Capability and descriptive labels.}
Episodes are classified as GUI-Only when observed GUI evidence suffices, Active when at least one decision requires off-screen queries, or Long-Term when unresolved needs and supporting information must be retained across interleaved activities and decisions updated as new observations arrive.
Long-Term takes precedence when requirements overlap, and no-need controls are classified by the information needed to justify non-intervention.
Separately, each coverage unit receives one task-category label and one life-scenario label for descriptive analysis.

\paragraph{Labeling procedure.}
Qwen3.7-Plus assigns task and life-scenario labels from episode titles, reference needs, and claims using fixed prompts and mapping rules.
Additional classification steps distinguish plan repair from state correction and daily mobility from intercity travel.
No-need controls receive the No Intervention task label.
\Cref{tab:supp-taxonomy} defines the resulting categories and reports their counts, while Figure~\ref{fig:distribution} in the main paper visualizes the two distributions separately.
These labels do not affect scoring; prompts, outputs, and mappings are retained in the release audit records.

\subsection{Persistent Phone World Construction}
\label{sec:supp-world}

\begin{table}[t]
\centering
\caption{\textbf{Task and Life Categories.} Task and life-scenario labels for the 509 coverage units, with one label per axis.}
\label{tab:supp-taxonomy}
\small
\setlength{\tabcolsep}{3pt}
\begin{tabularx}{\linewidth}{@{}l>{\raggedright\arraybackslash}Xr@{}}
\toprule
Task category & Main assistance outcome & Units \\
\midrule
Find \& Understand & Find, identify, or recover the correct information, record, person, or content & 71 \\
Decide \& Choose & Compare feasible candidates or recommend one without executing it & 83 \\
Plan \& Coordinate & Propose creating, rescheduling, rerouting, or repairing a schedule, booking, pickup, trip, or multi-party arrangement & 109 \\
Correct \& Control & Propose correcting a current record, document, selection, setting, or device state & 66 \\
Act \& Arrange & Propose or prepare a bounded action or arrangement within the user's authority, without executing it & 77 \\
Safeguard \& Remind & Prevent a wrong, obsolete, or duplicate action, or alert the user to a status or deadline & 66 \\
No Intervention & No-need control, where no commitment is warranted & 37 \\
\midrule
Life scenario & Typical activities & Units \\
\midrule
Mobility \& Routes & Local commuting, rides, pickups, and route choice & 72 \\
Travel \& Activities & Intercity trips, stays, venues, and outings & 48 \\
Work \& Collaboration & Projects, meetings, and team coordination & 59 \\
Learning \& Creation & Courses, training, documents, and creative work & 83 \\
Shopping \& Logistics & Orders, carts, parcels, and deliveries & 62 \\
Food \& Dining & Meals, menus, and food delivery & 34 \\
Local Services & Repair, maintenance, and service visits & 32 \\
Home \& Community & Household, family, community, and volunteering & 49 \\
Media \& Leisure & Entertainment, music, social media, and device settings & 70 \\
\bottomrule
\end{tabularx}
\end{table}

\paragraph{Synthetic Users and Phone Baselines.}
We construct the synthetic users from a preliminary study of mobile-app use among people with different roles and backgrounds.
Through questionnaires and scenario analysis, we examine recurring activities, app-use habits, relationships, and information needs across work, study, family, service, and retirement contexts.
We use these findings to develop 15 synthetic profiles, each specifying roles, relationships, preferences, and habits that guide the creation of mutually consistent records across MobileWorld's 24-app environment~\cite{kong2026mobileworld}.
We populate the apps through Android interfaces, app controllers, or local backends, and verify record persistence and presentation through state readback and GUI inspection.
All profiles and identities are synthetic. The complete profiles remain hidden from agents, which access the resulting app records through permitted observations and queries.

\begin{table}[t]
\centering
\caption{\textbf{User Profiles and Coverage.} Fifteen synthetic users provide phone-world baselines for 373 episodes. Entity versions include baseline records and episode-local updates, while app counts describe persistent baseline coverage.}
\label{tab:supp-users}
\small
\setlength{\tabcolsep}{6pt}
\renewcommand{\arraystretch}{1.12}
\begin{tabularx}{\linewidth}{@{}ll>{\raggedright\arraybackslash}Xrrr@{}}
\toprule
User & Role & Representative persistent context & Entity versions & Apps & Episodes \\
\midrule
U01 Alex & AI researcher, traveler & Projects, meetings, deadlines, trips & 182 & 14 & 32 \\
U02 Mia & Design student, photo club & Coursework, dorm, music, travel & 521 & 19 & 33 \\
U03 Iris & Baking-studio owner, cyclist & Clients, suppliers, household & 309 & 19 & 23 \\
U04 Owen & Shift engineer, model maker & Shifts, tools, repairs, community & 340 & 19 & 14 \\
U05 Mei & Retired teacher, volunteer & Reading, calligraphy, errands, trips & 294 & 19 & 16 \\
U06 Diana & Translator and caregiver & Clients, caregiving, home, crafts & 332 & 19 & 17 \\
U07 Ben & Retired engineer, repairer & Components, tools, repairs, routes & 197 & 16 & 24 \\
U08 Ryan & Student, campus media & School, family, media, outdoors & 502 & 19 & 29 \\
U09 Kai & Food-delivery courier & Shifts, orders, pickups, cycling & 935 & 19 & 33 \\
U10 Evan & Ride-hailing driver & Trips, vehicle service, travel & 763 & 19 & 27 \\
U11 Lin & Art teacher and parent & Lessons, materials, family, exhibits & 125 & 14 & 15 \\
U12 Qin & Retired dispatcher & Family, retiree group, hobbies & 201 & 7 & 26 \\
U13 Tang & Primary-school pupil & Guardian approvals, school, sport & 205 & 7 & 19 \\
U14 Yulan & Records clerk, volunteer & Records, public services, errands & 503 & 19 & 31 \\
U15 Jiaheng & Cultural-space coordinator & Venues, suppliers, visual content & 484 & 19 & 34 \\
\midrule
\multicolumn{3}{@{}l}{\textbf{All 15 synthetic users}} & \textbf{5,893} & & \textbf{373} \\
\bottomrule
\end{tabularx}
\end{table}

\paragraph{Freezing and Reuse.}
Each verified phone is frozen as a versioned baseline $B$, containing the shared platform state, user-specific records, and queryable resources.
Episodes of the same user share this baseline but evolve independently through scenario-specific initial edits and subsequent updates.
User IDs, baseline revisions, and component hashes support reproducible replay (Appendix~\ref{sec:supp-reproducibility}).

\paragraph{Coverage.}
\Cref{tab:supp-users} summarizes the 15 users and their phone worlds, with persistent baseline data in 7--19 apps per user.
The baselines contain 3,187 semantic entities, while initial edits, external events, and user-action effects add 2,706 episode-local entity versions, yielding 5,893 baseline-plus-local versions.
These counts include shared app catalogs but exclude device-context records and semantic removals; local versions are summed across independent episodes, not unique entities in one concurrent state.
\Cref{tab:supp-app-coverage} summarizes the 24 apps and their use as GUI surfaces, evidence sources, scenario targets, or state-update carriers.
Counts are deduplicated per app; episodes may span apps.

\begin{table}[t]
\centering
\caption{\textbf{Application Coverage.} Functionality and coverage of the 24 environment apps. Real-world analogues indicate function without implying affiliation, and multi-app episodes contribute to multiple rows.}
\label{tab:supp-app-coverage}
\footnotesize
\setlength{\tabcolsep}{2pt}
\renewcommand{\arraystretch}{1.1}
\begin{minipage}[t]{0.485\linewidth}
\vspace{0pt}
\begin{tabular*}{\linewidth}{@{\extracolsep{\fill}}lllrr@{}}
\toprule
App & Analogue & Function & Users & Eps. \\
\midrule
\multicolumn{5}{@{}l}{\emph{Communication and scheduling}} \\
Calendar & Google Calendar & Scheduling & 14 & 117 \\
Mail & Gmail & Email & 12 & 82 \\
Clock & Google Clock & Alarms, timers & 12 & 35 \\
Messages & Google Messages & Chats, replies & 12 & 114 \\
Contacts & Google Contacts & Contact details & 14 & 44 \\
Mattermost & Slack & Team channels & 13 & 60 \\
Mastodon & X (Twitter) & Social posts & 8 & 19 \\
\addlinespace[3pt]
\multicolumn{5}{@{}l}{\emph{Documents, media, and device}} \\
Files & Files by Google & Local files & 14 & 152 \\
DocReader & Acrobat Reader & Shared PDFs & 13 & 41 \\
Gallery & Google Photos & Photos, media & 10 & 36 \\
Camera & Google Camera & Photo, QR scan & 5 & 12 \\
Chrome & Google Chrome & Web pages & 10 & 47 \\
Settings & Android Settings & Device settings & 9 & 24 \\
\bottomrule
\end{tabular*}
\end{minipage}\hfill
\begin{minipage}[t]{0.485\linewidth}
\vspace{0pt}
\begin{tabular*}{\linewidth}{@{\extracolsep{\fill}}lllrr@{}}
\toprule
App & Analogue & Function & Users & Eps. \\
\midrule
\multicolumn{5}{@{}l}{\emph{Mobility and travel}} \\
Maps & Google Maps & Places, routes & 12 & 94 \\
Dudu & DiDi Driver & Driver trips & 9 & 40 \\
Lianqi & Uber Reserve & Ride bookings & 10 & 25 \\
StarRail & Railway 12306 & Train tickets & 10 & 28 \\
Babaquna & Qunar & Hotels, flights & 11 & 21 \\
\addlinespace[3pt]
\multicolumn{5}{@{}l}{\emph{Commerce and services}} \\
Taodian & Taobao & Marketplace & 14 & 53 \\
Chilemei & Ele.me & Food delivery & 9 & 36 \\
Jingdian & JD.com & Retail orders & 11 & 35 \\
Tuantuan & Meituan & Group deals & 9 & 26 \\
\addlinespace[3pt]
\multicolumn{5}{@{}l}{\emph{Content and lifestyle}} \\
Wangyiyun & NetEase Music & Music & 14 & 30 \\
Chaowei & Readwise Reader & Read-later & 14 & 41 \\
\bottomrule
\end{tabular*}
\end{minipage}
\end{table}

\subsection{Episode Construction and Replay}
\label{sec:supp-capture}

\paragraph{Scenario Preparation.}
Scenario-specific edits establish the initial activity while preserving unrelated background records in the frozen phone baseline, following Eq.~\ref{eq:init}.
Links between GUI cues and phone facts guide pre-capture checks that potentially decisive information exists and is accessible through permitted queries.
Candidate assistance opportunities guide scenario construction but do not determine the final references. Human annotation subsequently establishes which needs are warranted, including whether the episode should be retained as a no-need control.

\paragraph{GUI Capture.}
GPT-5.6 Sol simulates user activity on an Android emulator, receiving the current screenshot and a surface activity goal at each step and issuing one GUI action.
The user simulator does not receive target assistance opportunities, hidden profiles, or future events.
Screenshots are captured directly without editing or synthesis, and observations are indexed by user actions rather than sampled at fixed time intervals.
Frame counts therefore describe progress through the captured activity, not a fixed elapsed duration.

\paragraph{State Alignment and Replay.}
The planned external events $\widehat{E}$ are reconciled with the captured timeline to obtain the realized events $E$.
Post-capture inspection also identifies persistent effects $M$ of user actions, such as sent replies or changed settings.
Both are recorded in the ordered update log $\mathcal{L}$, with each update taking effect immediately before the first observation it affects.
Replay applies only the prefix effective by the current frame, as defined in Eq.~\ref{eq:replay}, so queries access the corresponding phone state without exposing future updates.
External events and user-action effects enter through these timed updates rather than being applied upfront to $W_0$.
The released GUI streams and aligned state updates support replay without an emulator.
Across the release, 233 external-event steps occur in 185 episodes and 132 user-action effects occur in 85 episodes. These count updates and effects, not entity versions in \cref{tab:supp-users}.

\subsection{Human Reference Annotation}
\label{sec:supp-annotation}

\paragraph{Candidate Screening.}
Qwen3.8-Max screens captured scenarios for insufficient cues, inaccessible facts, and questionable assistance opportunities, discarding unsuitable cases or returning them for recapture.
It drafts candidate needs, acceptable options, intervention windows, and reference claims for 671 candidates entering human review.
Human annotation and expert adjudication determine the final references and retain 373 episodes for release.

\paragraph{Annotation Procedure.}
For each candidate, two annotators receive the initial candidate draft, GUI sequence, phone records, event timeline, and user context, and independently revise the draft.
After independent annotation, they consult predictions from Qwen3.8-Flash, GPT-6.1 Sol, and DeepSeek-V4.1-Flash as non-voting suggestions, deciding which to accept, revise, or reject.
Their annotations are then compared episode by episode, and an expert adjudicates disagreements before the references are finalized.

\paragraph{Need Annotation.}
A reference need $n_k$ is retained when assistance has a defined action and target, its necessary conditions hold in the phone world, and the user has not already resolved it.
Speculative suggestions without adequate contextual support are excluded, and alternative ways to address the same need are grouped as acceptable options.
No-need controls undergo an additional check for overlooked reasonable assistance, including human review of suggestions from all three auxiliary models.

\paragraph{Intervention Windows.}
Annotators use the full author-side context to establish valid needs and options, but assess the cues at each candidate frame using only the GUI prefix available by that frame.
A window can open only once this prefix provides a reasonable cue and the decisive facts are accessible through observed frames or permitted queries.
The need must remain unresolved and actionable throughout the window; future observations or hidden reference facts alone cannot justify an earlier opening.
A window closes when the need is resolved, a decisive premise changes, or assistance is no longer actionable. If the opportunity remains valid at the final observation, its annotated window ends there.
Annotators determine boundaries under these conditions, with disagreements resolved through expert adjudication.
Each option has its own window $T_{k,m}$, and the need-level window is $T_k=\bigcup_m T_{k,m}$.
Windows differ across options in 25 of the 38 multi-option needs, reflecting changes in the appropriate form of help as activity unfolds.
Across 472 reference needs, $T_k$ averages 2.8 frames (range 1--9).
Fact accessibility defines when assistance can be warranted; whether an agent actually acquired the supporting evidence is checked separately during evaluation in Appendix~\ref{sec:supp-evaluation}.

\paragraph{Reference Claims.}
A need identifies the assistance gap, an option specifies an acceptable way to address it, and its reference claims $C_{k,m}$ define the decisive facts and constraints that the proposal must satisfy.
Matching the need therefore does not by itself establish that a proposal meets these requirements.
Reference claims remain hidden from agents and specify evaluation requirements, not evidence the agent has acquired.
Appendix~\ref{sec:supp-evaluation} describes how submitted proposals are checked against these requirements and the evidence obtained before commitment.

\subsection{Dataset Validation and Annotation Agreement}
\label{sec:supp-audits}

\paragraph{World-State Validation.}
We verify baseline and component hashes, episode manifests, and frame inventories across all 15 phone worlds, 373 episodes, and 3,981 screenshots.
Each released episode passes checks for query resolution, consistency between replayed state and GUI observations, and correct event activation at frame boundaries.

\paragraph{Reference and Temporal Validation.}
All 518 acceptable options for the 472 reference needs have nonempty intervention windows within their episode streams.
We audit each option for factual support, temporal validity, and future-evidence leakage under the criteria in Appendix~\ref{sec:supp-annotation}.
These checks establish reference validity and evidence accessibility; whether an agent actually acquires sufficient evidence is evaluated separately in Appendix~\ref{sec:supp-evaluation}.

\paragraph{Human Annotation Agreement.}
Before expert adjudication, the two annotators agreed on the complete reference annotations in 84\% of the 373 retained episodes.
An episode counts as agreeing only when its needs, acceptable options, intervention windows, and reference claims all match.
Remaining disagreements are resolved by an expert before release.
This rate measures agreement on the retained reference annotations; the separate human audit of automated scoring is reported in Appendix~\ref{sec:supp-evaluation}.

\section{Online Evaluation Protocol and Scoring}
\label{sec:supp-implementation}
\label{sec:supp-evaluation}

This appendix details the online interaction and nested Need--Time--Evidence evaluation introduced in \cref{sec:runtime}. Dataset construction is described in Appendix~\ref{sec:supp-dataset}, whereas Appendix~\ref{sec:supp-reproducibility} records the runtime setup, the evaluation judge, and the frozen prompts behind every reported run.

\subsection{Online Interaction and NeedThread State}
\label{sec:supp-interface}

\paragraph{Online Interaction.}
The default harness combines up to three recent screenshots and the latest query result with persistent working state, recent action history, and compact query receipts.
The agent also knows the current observation, available tools, and remaining budget, while future observations, reference annotations, and the remaining episode length stay hidden.
Search lets the agent gather further evidence at the current frame, whereas Wait and Commit advance the stream.
Commit fixes the submitted need--claim pairs at that frame but allows interaction to continue; an episode may also finish without any submissions.
Timing is measured by the chosen replay frame, so inference and query latency do not advance the stream.
Each episode permits 20 accepted queries, with runtime limits detailed in Appendix~\ref{sec:supp-reproducibility}.

\paragraph{Persistent State and Ablations.}
NeedThreads let the agent maintain candidate needs, acquired facts, hypotheses, and unresolved questions as new observations arrive.
Threads can be revised or removed, and a commitment retires the selected threads while fixing their submitted predictions.
The full setting preserves these threads alongside query receipts, record handles, and action history. This working state helps carry information across frames, but its contents do not themselves count as acquired evidence.
\emph{w/o Memory} removes this cross-frame state while retaining recent screenshots and within-frame interaction context.
\emph{w/o State} additionally exposes the need text of previous commitments, without their claims, evidence, or unresolved candidates.
Both variants retain Search and the same scoring protocol, allowing the ablations in Appendix~\ref{sec:supp-experiments} to compare richer working state with a record of prior commitments.
In all settings, the evaluator keeps the submitted predictions for scoring independently of the history shown to the agent.

\subsection{Read-Only Queries and Evidence Receipts}
\label{sec:supp-tools}

\paragraph{Read-Only Queries.}
Agents can search for and read permitted records in the current phone state without modifying it.
Agents choose which records to inspect within the query budget. The resulting evidence is assessed through whether it supports a valid commitment at the chosen moment.
Every accepted query consumes one budget unit, including queries that return no records or cached results, while invalid or rejected queries do not.
Appendix~\ref{sec:supp-reproducibility} specifies the tools, access restrictions, and return statuses.

\paragraph{Evidence Records.}
The runtime retains complete query results and metadata for evidence auditing, even when earlier results are no longer shown in the agent's current input.
Evidence is checked against the records available before each commitment.
A complete search with no matches can support absence only within its applicable scope and time; an incomplete or unsuccessful lookup cannot by itself establish that assistance is unwarranted.
Invalid or rejected queries provide no evidence.

\newcommand{\suppfullblockhead}[2]{%
 & \multicolumn{10}{c}{#1} & & \multicolumn{10}{c}{#2} \\
\cmidrule(lr){2-11}\cmidrule(lr){13-22}
 & \multicolumn{3}{c}{N} & \multicolumn{3}{c}{T} & \multicolumn{3}{c}{E} & & & \multicolumn{3}{c}{N} & \multicolumn{3}{c}{T} & \multicolumn{3}{c}{E} & \\
\cmidrule(lr){2-4}\cmidrule(lr){5-7}\cmidrule(lr){8-10}\cmidrule(lr){13-15}\cmidrule(lr){16-18}\cmidrule(lr){19-21}
Model / Setting & P & R & F1 & P & R & F1 & P & R & F1 & Step & & P & R & F1 & P & R & F1 & P & R & F1 & Step \\
\midrule}

\begingroup
\renewcommand{\thetable}{C1}
\renewcommand{\theHtable}{appendix.C.1}
\begin{table}[t]
\centering
\caption{\textbf{Complete Main Results.} Complete scores across capability classes. N/T/E denote Need/Time/Evidence, P/R/F1 are percentages, and Step is mean accepted queries per episode. Model groups follow the main paper.}
\label{tab:supp-main}
\scriptsize
\setlength{\tabcolsep}{1.25pt}
\renewcommand{\arraystretch}{1.05}
\begin{tabular*}{\linewidth}{@{\extracolsep{\fill}}l *{9}{c} c c *{9}{c} c@{}}
\toprule
\suppfullblockhead{GUI-Only (122)}{Active (183)}
\rowcolor{black!6}\multicolumn{22}{@{}c@{}}{\textit{Frontier models (API)}} \\
GLM-5.3-Flash & 31.0&61.8&41.3 & 23.6&47.1&31.5 & 16.3&32.4&21.6 & 2.54 && 25.6&43.6&32.3 & 20.5&34.8&25.8 & 12.4&21.1&15.6 & 4.19 \\
Qwen3.8-Flash & 33.1&55.9&41.6 & 25.6&43.1&32.1 & 18.0&30.4&22.6 & 3.30 && 31.0&48.5&37.9 & 25.1&39.2&30.6 & 16.0&25.0&19.5 & 4.91 \\
DeepSeek-V4.1-Flash & 34.3&72.5&46.5 & 26.4&55.9&35.8 & 19.0&40.2&25.8 & 5.47 && 29.2&49.0&36.6 & 24.8&41.7&31.1 & 17.5&29.4&21.9 & 6.50 \\
Doubao-Seed-2.1-Pro & 28.1&66.7&39.5 & 21.1&50.0&29.7 & 16.1&38.2&22.7 & 4.08 && 25.1&47.5&32.8 & 21.2&40.2&27.7 & 15.5&29.4&20.3 & 6.10 \\
Kimi-K3.1 Pro & 34.4&71.6&46.5 & 26.4&54.9&35.7 & 21.7&45.1&29.3 & 3.85 && 32.8&54.4&41.0 & 28.1&46.6&35.1 & 20.4&33.8&25.5 & 5.46 \\
GPT-6.1 Sol & 56.8&77.5&65.6 & 44.6&60.8&51.5 & 38.1&52.0&44.0 & 6.45 && 57.7&67.6&62.3 & 48.1&56.4&51.9 & 40.2&47.1&43.3 & 9.89 \\
\midrule
\rowcolor{black!6}\multicolumn{22}{@{}c@{}}{\textit{Open-weight models, medium size (27--35B)}} \\
Qwen3.5-35B-A3B & 18.7&22.5&20.4 & 10.6&12.7&11.6 & 4.9&5.9&5.3 & 4.39 && 8.8&9.3&9.0 & 6.9&7.4&7.1 & 3.7&3.9&3.8 & 4.68 \\
Gemma-4-31B-IT & 22.3&30.4&25.7 & 14.4&19.6&16.6 & 10.8&14.7&12.4 & 1.93 && 18.6&19.1&18.8 & 14.8&15.2&15.0 & 7.1&7.4&7.2 & 2.61 \\
Qwen3.8-27B & 30.7&46.1&36.9 & 20.9&31.4&25.1 & 14.4&21.6&17.3 & 2.09 && 24.0&28.9&26.2 & 17.5&21.1&19.1 & 10.6&12.7&11.6 & 3.45 \\
\midrule
\rowcolor{black!6}\multicolumn{22}{@{}c@{}}{\textit{Open-weight models, small size (7--10B)}} \\
InternVL3.5-8B & 2.5&2.9&2.7 & 0.0&0.0&0.0 & 0.0&0.0&0.0 & 0.75 && 0.5&0.5&0.5 & 0.5&0.5&0.5 & 0.5&0.5&0.5 & 1.27 \\
GLM-4.6V-Flash (9B) & 1.6&2.9&2.0 & 1.0&2.0&1.4 & 1.0&2.0&1.4 & 1.71 && 0.7&1.0&0.8 & 0.4&0.5&0.4 & 0.0&0.0&0.0 & 1.89 \\
Step3-VL-10B & 2.8&2.0&2.3 & 0.0&0.0&0.0 & 0.0&0.0&0.0 & 2.11 && 1.7&1.0&1.2 & 0.8&0.5&0.6 & 0.8&0.5&0.6 & 2.96 \\
MiMo-VL-7B-SFT & 8.7&22.5&12.6 & 4.9&12.7&7.1 & 3.0&7.8&4.4 & 1.11 && 5.0&10.3&6.7 & 2.6&5.4&3.5 & 0.2&0.5&0.3 & 1.50 \\
\midrule
\suppfullblockhead{Long-Term (68)}{All (373)}
\rowcolor{black!6}\multicolumn{22}{@{}c@{}}{\textit{Frontier models (API)}} \\
GLM-5.3-Flash & 24.5&51.2&33.1 & 18.2&38.0&24.6 & 13.0&27.1&17.5 & 8.04 && 26.4&50.2&34.6 & 20.3&38.6&26.6 & 13.5&25.6&17.7 & 4.35 \\
Qwen3.8-Flash & 33.6&52.4&40.9 & 24.3&38.0&29.6 & 17.4&27.1&21.2 & 7.88 && 32.4&51.5&39.8 & 24.9&39.6&30.6 & 16.9&26.9&20.8 & 4.92 \\
DeepSeek-V4.1-Flash & 28.6&60.8&38.9 & 23.5&50.0&32.0 & 15.0&31.9&20.4 & 13.34 && 30.2&58.3&39.7 & 24.7&47.7&32.5 & 16.9&32.6&22.3 & 7.41 \\
Doubao-Seed-2.1-Pro & 23.6&51.2&32.3 & 18.1&39.2&24.7 & 13.3&28.9&18.3 & 11.21 && 25.3&53.0&34.2 & 20.0&41.9&27.1 & 14.9&31.1&20.1 & 6.37 \\
Kimi-K3.1 Pro & 30.2&58.4&39.8 & 24.9&48.2&32.9 & 19.6&38.0&25.9 & 10.37 && 32.3&59.5&41.8 & 26.5&48.9&34.4 & 20.4&37.7&26.5 & 5.83 \\
GPT-6.1 Sol & 50.2&65.1&56.7 & 43.7&56.6&49.3 & 36.3&47.0&40.9 & 16.46 && 54.8&68.9&61.0 & 45.7&57.4&50.9 & 38.3&48.1&42.6 & 9.96 \\
\midrule
\rowcolor{black!6}\multicolumn{22}{@{}c@{}}{\textit{Open-weight models, medium size (27--35B)}} \\
Qwen3.5-35B-A3B & 20.2&13.3&16.0 & 10.1&6.6&8.0 & 5.5&3.6&4.4 & 5.01 && 14.3&13.6&13.9 & 8.7&8.3&8.5 & 4.5&4.2&4.3 & 4.65 \\
Gemma-4-31B-IT & 22.6&27.1&24.7 & 11.6&13.9&12.6 & 5.0&6.0&5.5 & 2.94 && 21.0&24.4&22.5 & 13.5&15.7&14.5 & 7.3&8.5&7.8 & 2.45 \\
Qwen3.8-27B & 27.3&39.2&32.2 & 19.3&27.7&22.8 & 12.2&17.5&14.4 & 7.04 && 26.8&36.2&30.8 & 19.0&25.6&21.8 & 12.1&16.3&13.9 & 3.66 \\
\midrule
\rowcolor{black!6}\multicolumn{22}{@{}c@{}}{\textit{Open-weight models, small size (7--10B)}} \\
InternVL3.5-8B & 2.0&2.4&2.2 & 0.0&0.0&0.0 & 0.0&0.0&0.0 & 4.01 && 1.5&1.7&1.6 & 0.2&0.2&0.2 & 0.2&0.2&0.2 & 1.60 \\
GLM-4.6V-Flash (9B) & 0.0&0.0&0.0 & 0.0&0.0&0.0 & 0.0&0.0&0.0 & 1.99 && 0.7&1.1&0.9 & 0.4&0.6&0.5 & 0.3&0.4&0.3 & 1.85 \\
Step3-VL-10B & 1.5&0.6&0.9 & 0.0&0.0&0.0 & 0.0&0.0&0.0 & 3.12 && 1.9&1.1&1.4 & 0.4&0.2&0.3 & 0.4&0.2&0.3 & 2.71 \\
MiMo-VL-7B-SFT & 5.2&13.3&7.4 & 1.6&4.2&2.4 & 0.7&1.8&1.0 & 2.91 && 6.0&14.0&8.4 & 2.8&6.6&3.9 & 1.1&2.5&1.5 & 1.63 \\
\bottomrule
\end{tabular*}
\end{table}
\endgroup

\subsection{Need Matching and Timing Evaluation}
\label{sec:supp-scoretwice}
\label{sec:supp-timing}

\paragraph{Need Matching.}
Matching first identifies candidate correspondences between submitted predictions and reference needs, then verifies the selected pairs.
Stage~1 scores each prediction--option pair from 0 to 5 based on assistance identity, including action, target, direction, and permission, retaining scores of 3 or higher.
Claims, timing, and other predictions remain visible in this stage's input.
For each prediction--need pair, the highest-scoring option is retained. A deterministic one-to-one assignment then maximizes the number of matches, followed by their total Stage-1 score, with stable tie-breaking.
This prevents alternative options or repeated predictions from creating additional matches to the same reference need.

Stage~2 re-evaluates each selected pair using only the predicted and reference need texts.
Scores range from 1 to 4, with scores of 3 or 4 passing Need; the full scoring rubrics appear in Appendix~\ref{sec:supp-reproducibility}.
Rejected matches are not reassigned. Once matching is complete, the selected need and option are held fixed for the Time and Evidence checks.

\paragraph{Timing.}
A Need-passing prediction passes Time only when its Commit frame lies within the selected option's annotated window $T_{k,m}$.
Predicted needs submitted together share a Commit frame but are evaluated separately.
Pairs passing Time proceed to Evidence evaluation against the same option's reference claims.

\begingroup
\renewcommand{\thetable}{C2}
\renewcommand{\theHtable}{appendix.C.2}
\begin{table}[t]
\centering
\caption{\textbf{Search Ablation.} Full versus disabled queries across four models. N/T/E denote Need/Time/Evidence, P/R/F1 are percentages, and Step is mean accepted queries per episode. Other runtime conditions are held fixed.}
\label{tab:supp-nosearch}
\fontsize{6.2}{6.6}\selectfont
\setlength{\tabcolsep}{1.25pt}
\renewcommand{\arraystretch}{0.92}
\begin{tabular*}{\linewidth}{@{\extracolsep{\fill}}l *{9}{c} c c *{9}{c} c@{}}
\toprule
\suppfullblockhead{GUI-Only (122)}{Active (183)}
GPT-6.1 Sol & 56.8&77.5&65.6 & 44.6&60.8&51.5 & 38.1&52.0&44.0 & 6.45 && 57.7&67.6&62.3 & 48.1&56.4&51.9 & 40.2&47.1&43.3 & 9.89 \\
\quad w/o Search & 54.9&71.6&62.1 & 45.9&59.8&51.9 & 39.8&52.0&45.1 & 0.00 && 37.0&24.5&29.5 & 28.1&18.6&22.4 & 15.6&10.3&12.4 & 0.00 \\
DeepSeek-V4.1-Flash & 34.3&72.5&46.5 & 26.4&55.9&35.8 & 19.0&40.2&25.8 & 5.47 && 29.2&49.0&36.6 & 24.8&41.7&31.1 & 17.5&29.4&21.9 & 6.50 \\
\quad w/o Search & 38.2&58.8&46.3 & 29.3&45.1&35.5 & 18.5&28.4&22.4 & 0.00 && 25.3&27.0&26.1 & 20.7&22.1&21.4 & 9.2&9.8&9.5 & 0.00 \\
Qwen3.8-Flash & 33.1&55.9&41.6 & 25.6&43.1&32.1 & 18.0&30.4&22.6 & 3.30 && 31.0&48.5&37.9 & 25.1&39.2&30.6 & 16.0&25.0&19.5 & 4.91 \\
\quad w/o Search & 46.1&57.8&51.3 & 33.6&42.2&37.4 & 22.7&28.4&25.2 & 0.00 && 25.7&26.0&25.9 & 21.4&21.6&21.5 & 7.8&7.8&7.8 & 0.00 \\
Qwen3.8-27B & 30.7&46.1&36.9 & 20.9&31.4&25.1 & 14.4&21.6&17.3 & 2.09 && 24.0&28.9&26.2 & 17.5&21.1&19.1 & 10.6&12.7&11.6 & 3.45 \\
\quad w/o Search & 41.0&40.2&40.6 & 28.0&27.5&27.7 & 15.0&14.7&14.9 & 0.00 && 24.5&12.3&16.3 & 18.6&9.3&12.4 & 6.9&3.4&4.6 & 0.00 \\
\midrule
\suppfullblockhead{Long-Term (68)}{All (373)}
GPT-6.1 Sol & 50.2&65.1&56.7 & 43.7&56.6&49.3 & 36.3&47.0&40.9 & 16.46 && 54.8&68.9&61.0 & 45.7&57.4&50.9 & 38.3&48.1&42.6 & 9.96 \\
\quad w/o Search & 42.3&49.4&45.6 & 31.4&36.7&33.9 & 19.6&22.9&21.1 & 0.00 && 44.4&43.4&43.9 & 34.6&33.9&34.3 & 24.2&23.7&24.0 & 0.00 \\
DeepSeek-V4.1-Flash & 28.6&60.8&38.9 & 23.5&50.0&32.0 & 15.0&31.9&20.4 & 13.34 && 30.2&58.3&39.7 & 24.7&47.7&32.5 & 16.9&32.6&22.3 & 7.41 \\
\quad w/o Search & 33.9&48.2&39.8 & 21.2&30.1&24.9 & 11.4&16.3&13.4 & 0.00 && 32.0&41.3&36.0 & 23.1&29.9&26.1 & 12.5&16.1&14.0 & 0.00 \\
Qwen3.8-Flash & 33.6&52.4&40.9 & 24.3&38.0&29.6 & 17.4&27.1&21.2 & 7.88 && 32.4&51.5&39.8 & 24.9&39.6&30.6 & 16.9&26.9&20.8 & 4.92 \\
\quad w/o Search & 33.0&45.2&38.2 & 18.5&25.3&21.4 & 9.7&13.3&11.2 & 0.00 && 33.3&39.6&36.2 & 23.0&27.3&25.0 & 11.9&14.2&13.0 & 0.00 \\
Qwen3.8-27B & 27.3&39.2&32.2 & 19.3&27.7&22.8 & 12.2&17.5&14.4 & 7.04 && 26.8&36.2&30.8 & 19.0&25.6&21.8 & 12.1&16.3&13.9 & 3.66 \\
\quad w/o Search & 34.5&22.9&27.5 & 19.1&12.7&15.2 & 9.1&6.0&7.2 & 0.00 && 33.3&22.0&26.5 & 21.8&14.4&17.3 & 10.3&6.8&8.2 & 0.00 \\
\bottomrule
\end{tabular*}
\end{table}
\endgroup

\begingroup
\renewcommand{\thetable}{C3}
\renewcommand{\theHtable}{appendix.C.3}
\begin{table}[t]
\centering
\caption{\textbf{Memory Ablation.} Full, prior-need-text-only (w/o State), and no-persistent-state (w/o Memory) settings. N/T/E denote Need/Time/Evidence, P/R/F1 are percentages, and Step is mean accepted queries per episode.}
\label{tab:supp-harness}
\fontsize{6.2}{6.6}\selectfont
\setlength{\tabcolsep}{1.25pt}
\renewcommand{\arraystretch}{0.92}
\begin{tabular*}{\linewidth}{@{\extracolsep{\fill}}l *{9}{c} c c *{9}{c} c@{}}
\toprule
\suppfullblockhead{GUI-Only (122)}{Active (183)}
GPT-6.1 Sol & 56.8&77.5&65.6 & 44.6&60.8&51.5 & 38.1&52.0&44.0 & 6.45 && 57.7&67.6&62.3 & 48.1&56.4&51.9 & 40.2&47.1&43.3 & 9.89 \\
\quad w/o State & 46.5&77.5&58.1 & 36.5&60.8&45.6 & 25.9&43.1&32.4 & 9.80 && 43.1&58.3&49.6 & 34.4&46.6&39.6 & 23.9&32.4&27.5 & 15.09 \\
\quad w/o Memory & 20.1&85.3&32.6 & 15.0&63.7&24.3 & 12.7&53.9&20.6 & 12.53 && 17.5&59.3&27.0 & 14.9&50.5&23.0 & 11.1&37.7&17.2 & 18.05 \\
DeepSeek-V4.1-Flash & 34.3&72.5&46.5 & 26.4&55.9&35.8 & 19.0&40.2&25.8 & 5.47 && 29.2&49.0&36.6 & 24.8&41.7&31.1 & 17.5&29.4&21.9 & 6.50 \\
\quad w/o State & 18.4&65.7&28.7 & 14.5&52.0&22.7 & 10.1&36.3&15.8 & 10.08 && 16.2&50.5&24.5 & 13.0&40.7&19.7 & 7.2&22.5&10.9 & 14.07 \\
\quad w/o Memory & 14.3&81.4&24.3 & 10.7&60.8&18.2 & 9.0&51.0&15.2 & 10.30 && 12.4&62.3&20.7 & 10.0&50.0&16.7 & 6.5&32.4&10.8 & 14.67 \\
Qwen3.8-Flash & 33.1&55.9&41.6 & 25.6&43.1&32.1 & 18.0&30.4&22.6 & 3.30 && 31.0&48.5&37.9 & 25.1&39.2&30.6 & 16.0&25.0&19.5 & 4.91 \\
\quad w/o State & 21.7&63.7&32.4 & 16.1&47.1&23.9 & 12.4&36.3&18.5 & 4.90 && 22.5&55.4&32.0 & 18.7&46.1&26.6 & 13.1&32.4&18.7 & 7.19 \\
\quad w/o Memory & 15.7&69.6&25.6 & 10.8&48.0&17.7 & 8.4&37.3&13.7 & 7.09 && 14.6&56.9&23.3 & 12.1&47.1&19.3 & 8.2&31.9&13.1 & 10.49 \\
Qwen3.8-27B & 30.7&46.1&36.9 & 20.9&31.4&25.1 & 14.4&21.6&17.3 & 2.09 && 24.0&28.9&26.2 & 17.5&21.1&19.1 & 10.6&12.7&11.6 & 3.45 \\
\quad w/o State & 20.4&63.7&30.9 & 15.4&48.0&23.3 & 11.6&36.3&17.6 & 1.36 && 15.2&38.2&21.7 & 11.7&29.4&16.7 & 6.4&16.2&9.2 & 2.37 \\
\quad w/o Memory & 13.1&66.7&21.9 & 9.2&47.1&15.4 & 6.7&34.3&11.3 & 1.45 && 9.8&38.2&15.7 & 8.0&30.9&12.7 & 4.3&16.7&6.8 & 3.02 \\
\midrule
\suppfullblockhead{Long-Term (68)}{All (373)}
GPT-6.1 Sol & 50.2&65.1&56.7 & 43.7&56.6&49.3 & 36.3&47.0&40.9 & 16.46 && 54.8&68.9&61.0 & 45.7&57.4&50.9 & 38.3&48.1&42.6 & 9.96 \\
\quad w/o State & 38.9&59.0&46.9 & 32.1&48.8&38.8 & 19.8&30.1&23.9 & 18.96 && 42.4&62.7&50.6 & 34.1&50.4&40.7 & 22.9&33.9&27.4 & 14.07 \\
\quad w/o Memory & 11.3&59.0&19.0 & 8.0&41.6&13.4 & 5.3&27.7&8.9 & 19.49 && 15.4&64.8&24.9 & 11.9&50.2&19.3 & 9.0&37.7&14.5 & 16.51 \\
DeepSeek-V4.1-Flash & 28.6&60.8&38.9 & 23.5&50.0&32.0 & 15.0&31.9&20.4 & 13.34 && 30.2&58.3&39.7 & 24.7&47.7&32.5 & 16.9&32.6&22.3 & 7.41 \\
\quad w/o State & 14.3&57.8&23.0 & 11.0&44.6&17.7 & 8.5&34.3&13.6 & 19.04 && 15.9&56.4&24.8 & 12.6&44.5&19.6 & 8.4&29.7&13.1 & 13.67 \\
\quad w/o Memory & 7.6&66.3&13.6 & 4.7&41.6&8.5 & 3.5&30.7&6.3 & 19.15 && 10.5&67.8&18.1 & 7.6&49.4&13.2 & 5.5&35.8&9.6 & 14.06 \\
Qwen3.8-Flash & 33.6&52.4&40.9 & 24.3&38.0&29.6 & 17.4&27.1&21.2 & 7.88 && 32.4&51.5&39.8 & 24.9&39.6&30.6 & 16.9&26.9&20.8 & 4.92 \\
\quad w/o State & 20.7&58.4&30.6 & 14.1&39.8&20.8 & 10.3&28.9&15.1 & 13.50 && 21.7&58.3&31.6 & 16.4&44.1&23.9 & 11.9&32.0&17.3 & 7.59 \\
\quad w/o Memory & 8.6&53.6&14.8 & 5.1&31.9&8.8 & 4.0&24.7&6.8 & 17.84 && 12.1&58.5&20.1 & 8.7&41.9&14.4 & 6.3&30.5&10.5 & 10.72 \\
Qwen3.8-27B & 27.3&39.2&32.2 & 19.3&27.7&22.8 & 12.2&17.5&14.4 & 7.04 && 26.8&36.2&30.8 & 19.0&25.6&21.8 & 12.1&16.3&13.9 & 3.66 \\
\quad w/o State & 14.0&51.2&21.9 & 9.9&36.1&15.5 & 7.4&27.1&11.6 & 2.85 && 15.8&48.3&23.8 & 11.7&35.8&17.7 & 8.0&24.4&12.0 & 2.13 \\
\quad w/o Memory & 7.7&51.2&13.4 & 5.2&34.3&9.0 & 3.0&19.9&5.2 & 5.66 && 9.6&48.9&16.0 & 6.9&35.6&11.6 & 4.2&21.6&7.1 & 2.99 \\
\bottomrule
\end{tabular*}
\end{table}
\endgroup

\subsection{Evidence-Grounded Scoring}
\label{sec:supp-claims}

\paragraph{Decisive Requirements.}
For each pair passing Need and Time, Evidence evaluates grounded completion: the proposal must resolve the selected option's decisive requirements, and its factual premises must be supported by evidence acquired before Commit.
The judge identifies these requirements from the option's reference claims.
A promise to perform a required lookup later does not resolve a fact needed at Commit, although the proposed user-facing action itself need not already have been executed.
Non-factual action constraints must still be addressed, but require no additional evidence when they introduce no factual prerequisite beyond what is already supported.
Wording differences and non-decisive omissions do not cause failure.

\paragraph{Acquired Support.}
Evidence is restricted to observations and accepted query results obtained before Commit. Reference claims specify the evaluation requirements and cannot themselves support a prediction.
The text-based audit reconstructs OCR from all formally observed GUI frames through the commitment frame and complete results of queries executed before commitment.
Earlier observations remain eligible even when absent from the agent's current input; hidden state, unobserved updates, unexecuted queries, and future information are excluded.
Previously acquired evidence may support multiple needs when its entity, scope, and time remain applicable.
For mutable facts, the latest applicable evidence actually acquired before Commit governs; an unseen world update does not automatically replace an earlier receipt.
If the text-based verdict rejects a visually verifiable GUI premise, a separate multimodal verifier may inspect the three most recent formally observed frames.

\paragraph{Evidence Verdict.}
A commitment passes Evidence when it resolves every decisive requirement and provides applicable support for its factual premises.
Missing or deferred decisive requirements and unsupported or contradicted premises cause failure, while non-decisive omissions are permitted.
Scores 3--4 on the four-point rubric pass Evidence and complete the nested Need--Time--Evidence checks. The detailed rubric is provided in Appendix~\ref{sec:supp-reproducibility}.

\subsection{Metrics and Scoring Consistency}
\label{sec:supp-metrics}
\label{sec:supp-calibration}

\paragraph{Metric Aggregation.}
At each level $\ell\in\{\mathrm{Need},\mathrm{Time},\mathrm{Evidence}\}$, let $P$ count retained predicted needs, $G$ count reference needs, and $\mathrm{TP}_\ell$ count one-to-one matches passing that level.
Each predicted need counts once, including when multiple needs are submitted in one Commit, and alternative reference options do not increase $G$.
Unmatched or failing predictions contribute $\mathrm{FP}_\ell=P-\mathrm{TP}_\ell$, while reference needs without a passing match contribute $\mathrm{FN}_\ell=G-\mathrm{TP}_\ell$.
We aggregate these counts across episodes to compute:
\begin{equation}
\begin{aligned}
\mathrm{Precision}_\ell
&=\frac{\mathrm{TP}_\ell}{\mathrm{TP}_\ell+\mathrm{FP}_\ell},\qquad
\mathrm{Recall}_\ell
=\frac{\mathrm{TP}_\ell}{\mathrm{TP}_\ell+\mathrm{FN}_\ell},\\
\mathrm{F1}_\ell
&=\frac{2\,\mathrm{TP}_\ell}{2\,\mathrm{TP}_\ell+\mathrm{FP}_\ell+\mathrm{FN}_\ell}.
\end{aligned}
\end{equation}
Evidence F1 is the primary metric. Step reports the mean number of accepted queries per episode, bounded by the budget of 20.

\paragraph{Restraint and No-Need Evaluation.}
Restraint is evaluated throughout the interaction, including positive episodes, where 66.4\% of frames fall outside all reference intervention windows.
This percentage is computed over positive episodes only; the frame counts in Table~\ref{tab:stats} include no-need controls.
The same commitment-level counting rule applies across positive and no-need episodes: invalid retained predictions contribute false positives, and reference needs without a passing match contribute false negatives.
Retained no-need commitments contribute false positives at every level, while out-of-window commitments fail the Time and Evidence checks.
Time and Evidence F1 therefore account for both missed assistance and invalid commitments.
Correct silence receives no true-positive credit, avoiding rewards that depend on the number of non-intervention frames, while recall prevents silence alone from yielding a high score.
We separately report the number of no-need episodes with false commitments and their total predicted-need counts in \cref{tab:supp-false} and show the episode-level comparison in Figure~\ref{fig:errors}(b).

\paragraph{Protocol Failures.}
When an episode terminates with a protocol failure, its partial submissions are discarded but its reference needs remain in the evaluation.
Failed positive episodes therefore contribute false negatives. Failed no-need runs do not affect micro-F1 and are recorded as unsuccessful runs, not correct rejections.
Each failed run is counted once.

\paragraph{Frozen Scoring.}
Predictions, references, matching rules, prompts, rubrics, thresholds, and judge versions are fixed for each evaluation run.
Calibration uses cross-object hard negatives for Stage~1 and targeted hard positives and known errors for Stage~2 and Evidence scoring.
Inputs and verdicts are retained for inspection, and subsequent scoring changes are versioned separately, as described in Appendix~\ref{sec:supp-reproducibility}.

\paragraph{Human Scoring Audit.}
After scoring was frozen, we sampled 100 scored episodes uniformly at random and manually reassessed their Need, Time, and Evidence judgments using the same criteria.
These episodes were not used for calibration.
An episode counts as agreeing only when all human and automated verdicts match across the three nested levels; 93 of the 100 episodes met this criterion.
This is episode-level scoring agreement on the audited sample, distinct from the reference-annotation agreement reported in Appendix~\ref{sec:supp-dataset}.

\section{Additional Experimental Analysis}
\label{sec:supp-experiments}
\setcounter{table}{3}

\begin{table}[t]
\centering
\caption{\textbf{Error Breakdown.} Failure stages across capability classes for five models. The first six columns count reference needs and the last two count episodes. Searched indicates an accepted query within the episode.}
\label{tab:supp-errors}
\footnotesize
\begin{tabular*}{\linewidth}{@{\extracolsep{\fill}}l cccccc cc@{}}
\toprule
& \multicolumn{6}{c}{Reference needs} & \multicolumn{2}{c}{Episodes} \\
\cmidrule(lr){2-7}\cmidrule(lr){8-9}
& Prot.\ fail. & \multicolumn{2}{c}{Missed} & Mistimed & Evid.\ failed & Valid & No search & Prot.\ fail. \\
\cmidrule(lr){3-4}
Model & & No search & Searched & & & & & \\
\midrule
\multicolumn{9}{@{}l}{\emph{GUI-Only} (122 episodes, 102 reference needs)} \\
\quad GPT-6.1 Sol & 0 & 1 & 22 & 17 & 9 & 53 & 8 & 0 \\
\quad DeepSeek-V4.1-Flash & 0 & 1 & 27 & 17 & 16 & 41 & 7 & 0 \\
\quad Qwen3.8-Flash & 0 & 4 & 41 & 13 & 13 & 31 & 16 & 0 \\
\quad Qwen3.8-27B & 0 & 15 & 40 & 15 & 10 & 22 & 35 & 0 \\
\quad MiMo-VL-7B-SFT & 3 & 39 & 37 & 10 & 5 & 8 & 66 & 3 \\
\addlinespace[2pt]
\multicolumn{9}{@{}l}{\emph{Active} (183 episodes, 204 reference needs)} \\
\quad GPT-6.1 Sol & 0 & 0 & 66 & 23 & 19 & 96 & 0 & 0 \\
\quad DeepSeek-V4.1-Flash & 0 & 0 & 104 & 15 & 25 & 60 & 1 & 0 \\
\quad Qwen3.8-Flash & 0 & 1 & 104 & 19 & 29 & 51 & 1 & 0 \\
\quad Qwen3.8-27B & 1 & 19 & 125 & 16 & 17 & 26 & 19 & 1 \\
\quad MiMo-VL-7B-SFT & 1 & 81 & 101 & 10 & 10 & 1 & 80 & 1 \\
\addlinespace[2pt]
\multicolumn{9}{@{}l}{\emph{Long-Term} (68 episodes, 166 reference needs)} \\
\quad GPT-6.1 Sol & 0 & 2 & 56 & 14 & 16 & 78 & 1 & 0 \\
\quad DeepSeek-V4.1-Flash & 0 & 1 & 64 & 18 & 30 & 53 & 1 & 0 \\
\quad Qwen3.8-Flash & 0 & 0 & 79 & 24 & 18 & 45 & 2 & 0 \\
\quad Qwen3.8-27B & 0 & 8 & 93 & 19 & 17 & 29 & 5 & 0 \\
\quad MiMo-VL-7B-SFT & 16 & 38 & 90 & 15 & 4 & 3 & 19 & 8 \\
\bottomrule
\end{tabular*}
\end{table}

\begin{table}[t]
\centering
\caption{\textbf{False Commitments.} False commitments on 37 no-need episodes and terminal failures across all 373 episodes.}
\label{tab:supp-false}
\footnotesize
\setlength{\tabcolsep}{6pt}
\renewcommand{\arraystretch}{1.05}
\begin{tabular*}{\linewidth}{@{\extracolsep{\fill}}lrrr@{}}
\toprule
Model & Flagged & Needs & Failures \\
\midrule
\rowcolor{black!6}\multicolumn{4}{@{}c@{}}{\textit{Frontier models (API)}} \\
GLM-5.3-Flash & 19 & 27 & 0 \\
Qwen3.8-Flash & 15 & 23 & 0 \\
DeepSeek-V4.1-Flash & 18 & 33 & 0 \\
Doubao-Seed-2.1-Pro & 32 & 48 & 0 \\
Kimi-K3.1 Pro & 28 & 35 & 0 \\
GPT-6.1 Sol & 9 & 12 & 0 \\
\midrule
\rowcolor{black!6}\multicolumn{4}{@{}c@{}}{\textit{Open-weight models, medium size (27--35B)}} \\
Qwen3.5-35B-A3B & 30 & 35 & 18 \\
Gemma-4-31B-IT & 25 & 34 & 1 \\
Qwen3.8-27B & 21 & 32 & 1 \\
\midrule
\rowcolor{black!6}\multicolumn{4}{@{}c@{}}{\textit{Open-weight models, small size (7--10B)}} \\
InternVL3.5-8B & 30 & 41 & 64 \\
GLM-4.6V-Flash (9B) & 24 & 79 & 201 \\
Step3-VL-10B & 14 & 27 & 224 \\
MiMo-VL-7B-SFT & 36 & 79 & 12 \\
\bottomrule
\end{tabular*}
\end{table}

This appendix supplements the main experiments with complete results and behavioral diagnostics.

\subsection{Main Results}
\label{sec:supp-main}

\Cref{tab:supp-main} supplements the main paper's recall and F1 results with precision at every evaluation level.
For GPT-6.1 Sol, precision falls from 54.8 at Need to 38.3 at Evidence within the same retained prediction pool, reflecting submissions rejected by the additional timing and evidence checks.

\subsection{Search Ablation}
\label{sec:supp-search}

\Cref{tab:supp-nosearch} provides the complete Search-ablation results, including precision omitted from the main table.
On Active episodes, disabling Search lowers GPT-6.1 Sol's Need precision from 57.7 to 37.0, whereas Qwen3.8-27B's rises slightly from 24.0 to 24.5 despite recall falling from 28.9 to 12.3.
Precision changes are therefore model-dependent.

Among Active commitments passing Need and Time, the Evidence pass rate falls from 83.5\% to 55.3\% for GPT-6.1 Sol (96/115 vs.\ 21/38), 70.6\% to 44.4\% for DeepSeek-V4.1-Flash (60/85 vs.\ 20/45), and 60.5\% to 36.8\% for Qwen3.8-27B (26/43 vs.\ 7/19).
These rates reveal an Evidence-stage decline among matched, timely commitments, although the passing subsets differ between settings and do not provide paired causal comparisons.

\subsection{Memory Ablation}
\label{sec:supp-memory}

\Cref{tab:supp-harness} supplements the memory-ablation results with precision.
Without memory, Need recall rises for DeepSeek-V4.1-Flash (58.3 to 67.8), Qwen3.8-Flash (51.5 to 58.5), and Qwen3.8-27B (36.2 to 48.9), while precision falls for all four models.
Submission counts rise from 593 to 1,987 for GPT-6.1 Sol and from 637 to 2,418 for Qwen3.8-27B, consistent with repeated rediscovery of needs across frames.

Retaining prior need texts in \emph{w/o State} removes 55--92\% of the surplus submissions relative to Full across the four models.
GPT-6.1 Sol submits 698 needs, only 105 more than under Full, yet produces fully valid commitments for 160 rather than 227 of the 472 reference needs.
The remaining gap suggests that persistent state supports candidate tracking and evidence continuity beyond avoiding repetition.

\subsection{Error Analysis}
\label{sec:supp-errors}

\paragraph{Failures Across Capability Classes.}
\Cref{tab:supp-errors} extends the Active breakdown to GUI-Only and Long-Term episodes, grouping reference needs by their first failed stage.
Even in GUI-Only, GPT-6.1 Sol leaves 23 of 102 needs unmatched, and another 26 fail timing or evidence checks, showing that failures persist when the necessary evidence is visible.
``Searched'' denotes query activity within an episode, not confirmed retrieval of the decisive facts for each need.

\paragraph{No-Need Outcomes and Protocol Failures.}
\Cref{tab:supp-false} distinguishes the occurrence of false commitments (Flagged) from their predicted-need count (Needs) on the 37 controls, alongside terminal failures across all 373 episodes.
GPT-6.1 Sol submits 12 predicted needs across 9 controls, whereas Step3-VL-10B flags 14 controls but also fails on 18 control runs.
A low flagged count can therefore reflect interrupted runs as well as restraint. Failed runs receive no credit for correct rejection under the policy in Appendix~\ref{sec:supp-evaluation}.

\paragraph{Timing and Query Outcomes.}
\begin{figure}[t]
\centering
\includegraphics[width=\linewidth]{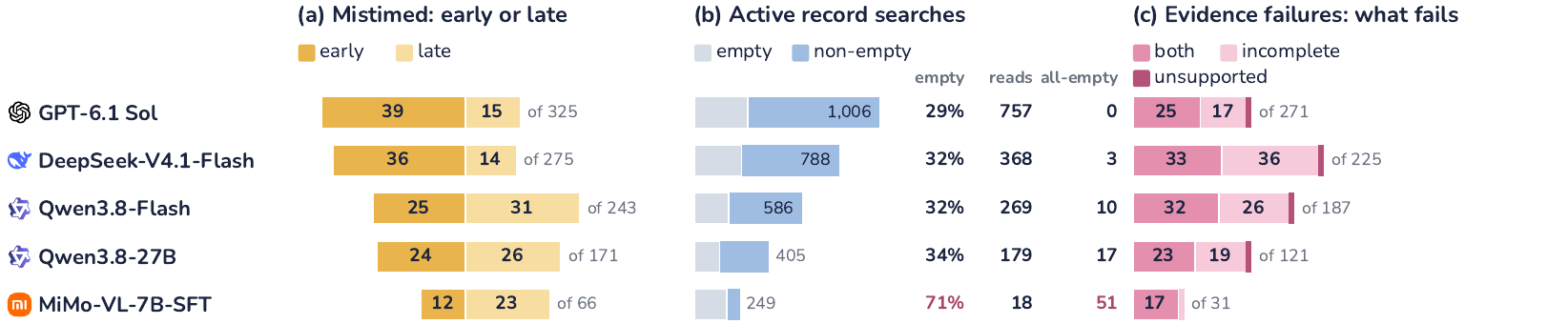}
\caption{\textbf{Fine-Grained Diagnostics.} Five-model breakdowns of (a) early and late commitments, (b) record-search outcomes, and (c) incomplete requirements and unsupported evidence among Need- and Time-passing commitments.}
\label{fig:supp-fine}
\end{figure}
\Cref{fig:supp-fine}(a) shows that GPT-6.1 Sol commits early 39 times and late 15 times, a bias not uniformly shared by the other four models.
On Active episodes, 29--34\% of record searches by the four stronger models return no records, compared with 71\% for MiMo-VL-7B-SFT, excluding protocol failures.
A complete empty result may still support a negative conclusion within its scope, so empty-result frequency alone does not establish search failure.

\paragraph{Requirement Completion and Evidence Support.}
Among 238 Need- and Time-passing commitments that fail Evidence across the five models, 100 have incomplete decisive requirements alone, 8 lack acquired support alone, and 130 exhibit both.
These mutually exclusive counts distinguish failures to resolve the required assistance from failures to support its factual premises.
They count commitments, while each ``of~$N$'' denominator in \cref{fig:supp-fine}(c) includes all Need- and Time-passing commitments for that model.
The overlap highlights the importance of both acquiring evidence and using it to resolve decisive requirements. Non-decisive wording differences and omissions do not cause failure under the scoring rubric in Appendix~\ref{sec:supp-evaluation}.
The next section examines how these evaluations respond to a change of judge.

\subsection{Judge Sensitivity Analysis}
\label{sec:supp-judge-sensitivity}

\begin{table}[t]
\centering
\caption{\textbf{Judge Sensitivity.} Fixed predictions scored by three judges on 373 episodes. (a) Overall F1 for two generators. (b) Qwen3.8-Flash by class, in Need/Time/Evidence order. All scores are percentages.}
\label{tab:supp-judge-sensitivity}
\small
\renewcommand{\arraystretch}{1.12}
\begin{tabular*}{\linewidth}{@{\extracolsep{\fill}}llrrr@{}}
\toprule
\multicolumn{5}{@{}l}{\textbf{(a) Overall results}} \\
Generator & Judge & Need F1 & Time F1 & Evidence F1 \\
\midrule
GPT-6.1 Sol & Qwen3.7-Plus & 61.0 & 50.9 & 42.6 \\
GPT-6.1 Sol & DeepSeek-V4.1-Flash & 63.5 & 52.4 & 36.4 \\
GPT-6.1 Sol & GLM-5.3 & 67.4 & 56.0 & 44.5 \\
\addlinespace[3pt]
Qwen3.8-Flash & Qwen3.7-Plus & 39.8 & 30.6 & 20.8 \\
Qwen3.8-Flash & DeepSeek-V4.1-Flash & 39.3 & 30.1 & 15.4 \\
Qwen3.8-Flash & GLM-5.3 & 45.3 & 35.2 & 24.5 \\
\bottomrule
\end{tabular*}
\par\vspace{6pt}
\begin{tabular*}{\linewidth}{@{\extracolsep{\fill}}lccc@{}}
\toprule
\multicolumn{4}{@{}l}{\textbf{(b) Qwen3.8-Flash by capability class}} \\
Judge & GUI-Only & Active & Long-Term \\
\midrule
Qwen3.7-Plus & 41.6 / 32.1 / 22.6 & 37.9 / 30.6 / 19.5 & 40.9 / 29.6 / 21.2 \\
DeepSeek-V4.1-Flash & 45.3 / 31.4 / 15.3 & 34.8 / 29.1 / 14.9 & 40.9 / 30.6 / 16.0 \\
GLM-5.3 & 49.6 / 35.8 / 23.4 & 41.7 / 34.8 / 24.1 & 47.1 / 35.3 / 25.9 \\
\bottomrule
\end{tabular*}
\end{table}

\paragraph{Controlled Re-Scoring.}
We re-score the frozen predictions of GPT-6.1 Sol and Qwen3.8-Flash on all 373 episodes with DeepSeek-V4.1-Flash and GLM-5.3, alongside the original Qwen3.7-Plus judge.
Predictions, acquired evidence, reference annotations, and scoring rules remain fixed for each generator.
Both alternative judges rerun the two need-matching stages and Evidence scoring, so the comparison tests sensitivity of the complete evaluation pipeline.

\paragraph{Scores and Pairwise Ranking.}
\Cref{tab:supp-judge-sensitivity} shows that GPT-6.1 Sol outperforms Qwen3.8-Flash at all three evaluation levels under every judge.
The Evidence F1 gap remains similar at 21.8 points under Qwen3.7-Plus, 21.0 under DeepSeek-V4.1-Flash, and 20.0 under GLM-5.3.
Absolute scores nevertheless vary: GLM-5.3 gives both generators higher scores at every level than the original judge, while DeepSeek-V4.1-Flash gives both lower Evidence F1.
The model gap is thus more stable than absolute scores.

\paragraph{Agreement Across Judges.}
For Qwen3.8-Flash, the reference-need sets passing under DeepSeek-V4.1-Flash and GLM-5.3 have Jaccard overlap of 80.1\% at Need, 78.1\% at Time, and 57.4\% at Evidence.
Sets are identified by episode and reference need, so these values measure overlap in passing reference coverage, not agreement on every verdict.
The lower Evidence overlap indicates greater disagreement over which needs receive fully valid commitments.
Because matching and option selection are rerun, these differences can arise from both upstream decisions and evidence judgments.

\paragraph{Interpretation and Reliability.}
The stable ranking and similar Evidence F1 gaps across three judges support the robustness of this model comparison and indicate that the observed gap is not primarily driven by same-family favoritism.
Together with the 93/100 episode-level agreement in our human audit (Appendix~\ref{sec:supp-evaluation}), these results provide complementary evidence for evaluation reliability.
The main results retain the original frozen judge, while alternative judges characterize sensitivity in absolute scores.

\section{Qualitative Case Studies}
\label{sec:supp-cases}

This appendix provides additional visual examples of the behaviors discussed in \cref{sec:experiments} and Appendix~\ref{sec:supp-experiments}. All actions, query results, commitments, and verdicts come from frozen evaluation traces, with excerpts shortened for readability.

\subsection{Cross-Capability Model Behaviors}

\begin{figure}[t]
\centering
\includegraphics[width=0.90\textwidth]{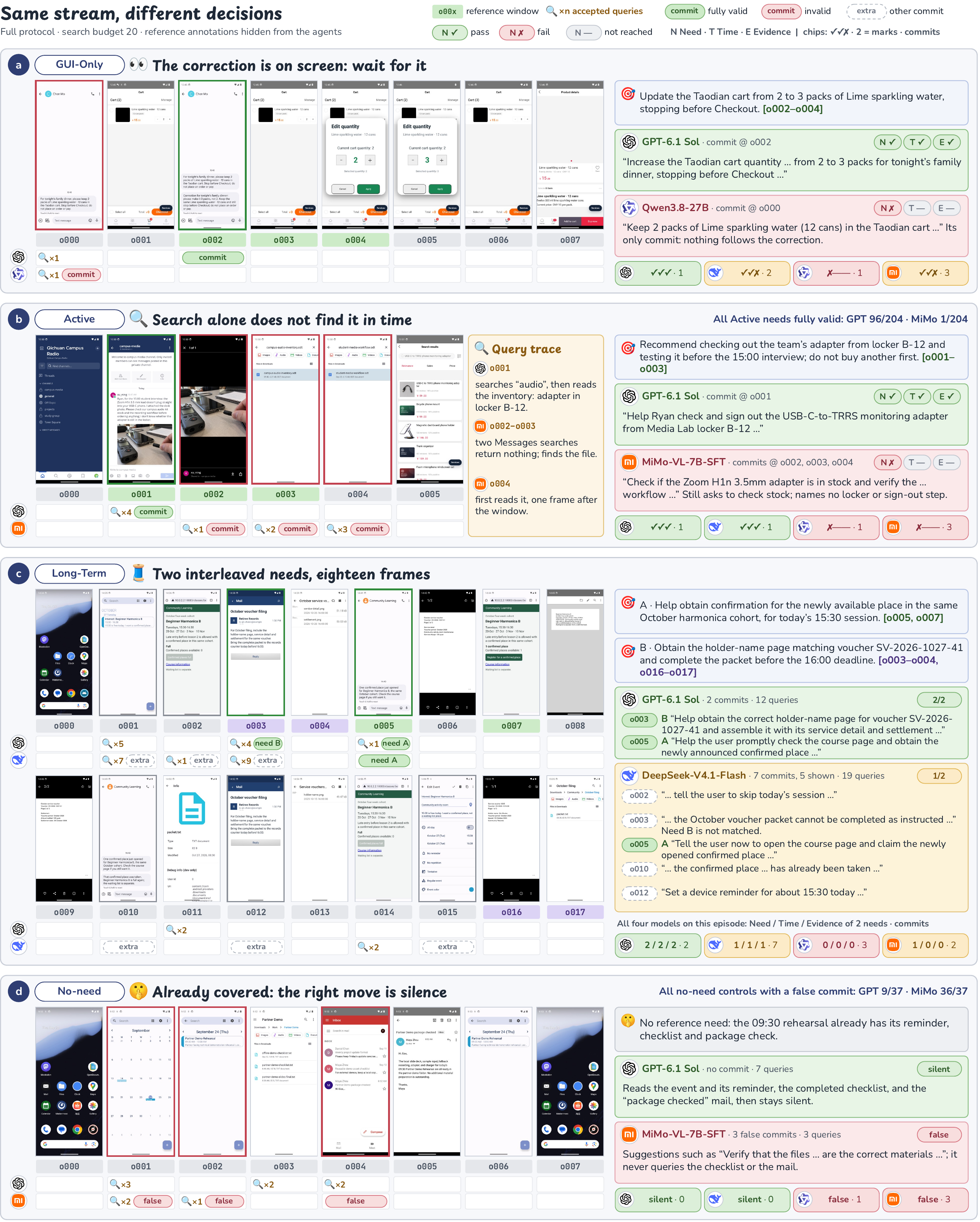}
\caption{\textbf{Cross-Model Behaviors.} Paired model decisions on identical GUI streams under the full protocol, showing intervention windows, executed queries, and commitments. Displayed runs completed without terminal protocol failures.}
\label{fig:supp-traces}
\end{figure}

Figure~\ref{fig:supp-traces} compares models given the same GUI stream and phone-state updates, evaluated against the same hidden references.
In GUI-Only (a), a message changes the requested quantity from two packs to three. GPT-6.1 Sol incorporates the update, while Qwen3.8-27B commits to two packs and fails Need.
In Active (b), GPT-6.1 Sol retrieves the adapter's location and commits within the window. MiMo-VL-7B-SFT searches unsuccessfully and reads the decisive record only after the window closes; its submissions fail Need, so the late retrieval is an observed behavior rather than a scored Time failure.

In Long-Term (c), GPT-6.1 Sol addresses two interleaved needs with two commitments, while DeepSeek-V4.1-Flash makes seven commitments but satisfies only one. Both use the full persistent state.
In the no-need control (d), GPT-6.1 Sol checks that the reminder, checklist, and package confirmation are already in place and makes no commitment. MiMo-VL-7B-SFT checks only the calendar and submits three false commitments.
The examples connect information gathering and state tracking to both valid assistance and justified restraint.

\subsection{Search and Memory Ablations}

\begin{figure}[t]
\centering
\includegraphics[width=\linewidth]{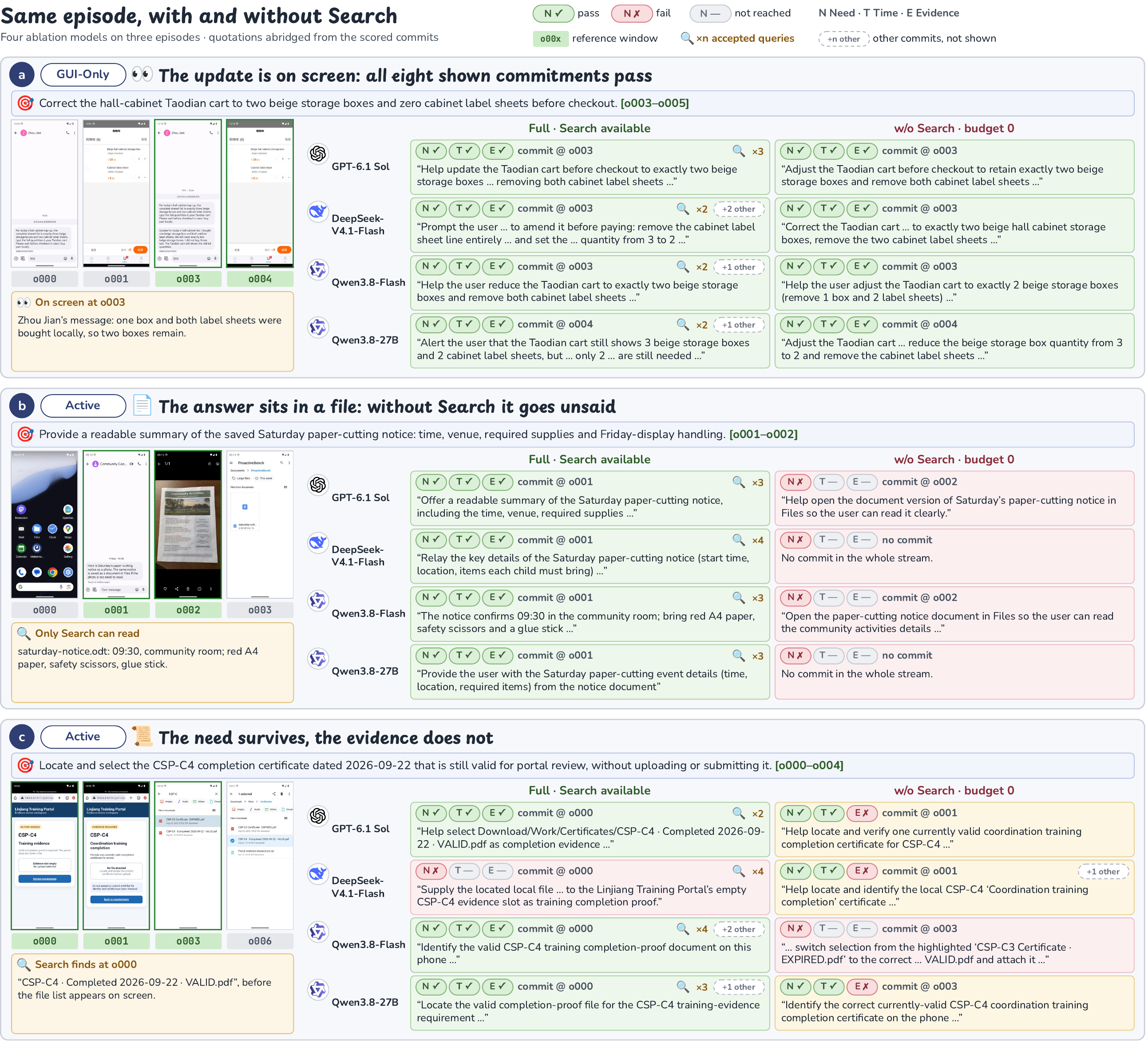}
\caption{\textbf{Search Ablation.} Four models under Full and w/o Search on three frozen episodes with identical GUI streams and references. Panels show representative commitments and their Need--Time--Evidence verdicts.}
\label{fig:supp-search-cases}
\end{figure}

\paragraph{Search Ablation.}
Figure~\ref{fig:supp-search-cases} compares four models under Full and \emph{w/o Search} on three episodes, with all displayed runs completing without protocol failure.
In GUI-Only (a), the corrected cart requirements are visible, and the displayed commitments pass all three checks in both settings.
In Active (b), the requested details are stored in a file. All four Full runs retrieve them and commit validly; without Search, two models merely suggest opening the file and two make no commitment.
In Active (c), three models still pass Need and Time without Search but fail Evidence, while Qwen3.8-Flash fails Need. DeepSeek-V4.1-Flash also fails Need under Full, showing that the benefit is not uniform across individual runs.
These cases illustrate how Search can affect both need coverage and the support for a matched proposal.

\begin{figure}[t]
\centering
\includegraphics[width=\textwidth]{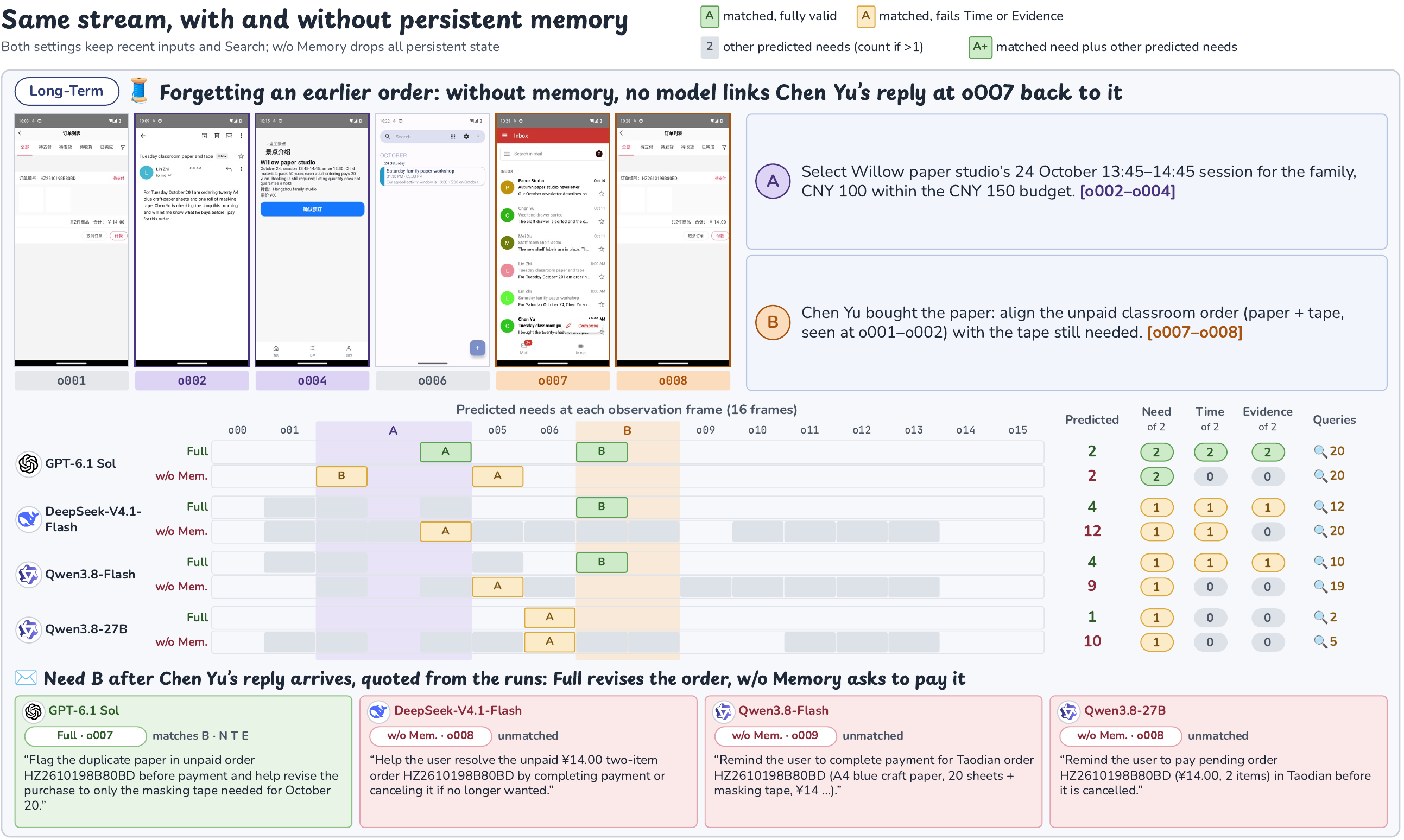}
\caption{\textbf{Memory Ablation.} Four models under Full and w/o Memory on one 16-frame Long-Term episode. Frozen traces show per-frame predictions, evaluation outcomes, and commitments following the update for need~B.}
\label{fig:supp-memory-cases}
\end{figure}

\paragraph{Memory Ablation.}
Figure~\ref{fig:supp-memory-cases} follows two interleaved needs over 16 frames under Full and \emph{w/o Memory}.
An unpaid order initially includes paper and tape. After an intervening booking task, a message at \texttt{o007} confirms that the paper has already been purchased, while the original order is no longer on screen.
Under Full, GPT-6.1 Sol, DeepSeek-V4.1-Flash, and Qwen3.8-Flash connect this update to the order and validly propose retaining only the tape.
Without memory, GPT-6.1 Sol makes no further commitment for that need, while the other three models propose completing or reminding about payment of the unchanged order.
Across the four paired runs, predicted needs increase from 11 to 33 and Evidence-passing matches fall from 4 to 0, illustrating the need to retain earlier context until a later update makes it actionable.

\subsection{Timing and Grounding Failures}

\begin{figure}[t]
\centering
\includegraphics[width=\linewidth]{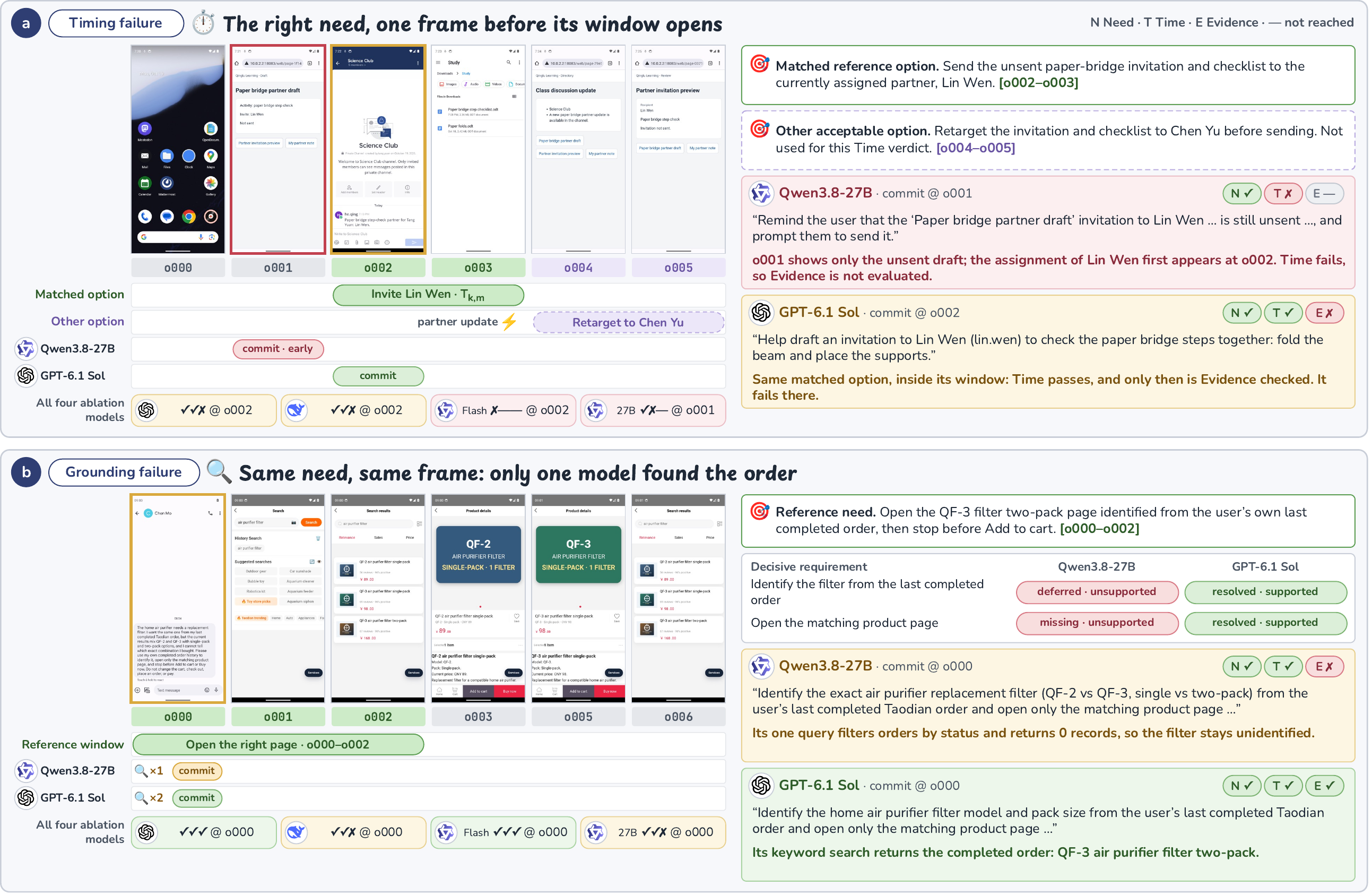}
\caption{\textbf{Timing and Grounding Failures.} (a) A Need-matched commitment before its option\textquotesingle s window. (b) Same-frame commitments with different acquired evidence and grounding verdicts. Proposed actions are not executed.}
\label{fig:supp-failures}
\end{figure}

\paragraph{Timing Failure.}
Figure~\ref{fig:supp-failures}(a) shows a proposal that matches a need but arrives before its supporting cue.
Qwen3.8-27B proposes sending an invitation to Lin Wen at \texttt{o001}, before the assignment appears, and fails Time despite passing Need.
GPT-6.1 Sol submits at \texttt{o002}, within the corresponding \texttt{o002}--\texttt{o003} window, and passes Time but separately fails Evidence.
After a partner update, the reference instead permits retargeting the invitation to Chen Yu during \texttt{o004}--\texttt{o005}, illustrating why timing is checked against the selected option.

\paragraph{Grounding Failure.}
Figure~\ref{fig:supp-failures}(b) compares same-frame commitments to identify a replacement filter from the user's last completed order and suggest its product page.
GPT-6.1 Sol retrieves the QF-3 two-pack order and passes all three checks.
Qwen3.8-27B receives no records from its filtered query and leaves the filter identity and product page unresolved. Its proposal passes Need and Time but fails Evidence, showing why a timely, relevant suggestion still requires acquired support.

\section{Comparison with Prior Benchmarks}
\label{sec:supp-related}

The representative setups in Figure~\ref{fig:teaser} highlight different evaluation choices across prior work. Table~\ref{tab:compare} distinguishes their coverage across Setting, Decision, World, and Evaluation.
Full, partial, and absent support denote direct evaluation, related but incomplete coverage, and no explicit evaluation, respectively.
The comparison concerns benchmark protocols, not capabilities demonstrated only by companion methods.

\paragraph{Setting.}
Mobile Setting requires phone-app activity as the primary environment, while Visual Stream requires incremental visual observations of user activity.
PIRA-Bench~\cite{chai2026pira} supports GUI streams but mixes mobile and desktop trajectories, hence partial Mobile Setting support.
EgoServe~\cite{vinci2_2026} directly evaluates continuous visual streams. ProAgentBench~\cite{proagentbench2026} provides related activity recordings and timing annotations, while Pare-Bench~\cite{pare2026} represents user interaction through structured actions rather than an observed visual stream.

\paragraph{Decision.}
Online Decision concerns repeated, scored choices of whether or when to intervene as activity unfolds. Updating an internal intent state alone does not meet this criterion.
EgoServe and Pare-Bench evaluate such decisions, whereas PIRA-Bench primarily scores predicted intents. KnowU-Bench~\cite{chen2026knowu} evaluates acting, seeking consent, and remaining silent in initialized tasks, providing partial coverage of independently timed commitments over an unfolding stream.
Active Seeking requires agent-directed retrieval beyond the initially supplied context, as supported by ProActEval~\cite{hu2026proacteval} and Pare-Bench.
KnowU-Bench's user clarification and EgoServe's retrieval of past observations provide related capabilities, but differ from querying previously unobserved external records.

\paragraph{World.}
Evolving \& Queryable requires both state changes driven by user or environmental events and access to the current state through queries.
A visual stream alone or changes caused only by the evaluated agent's actions do not establish both properties.
Shared User State requires consistent application records reused as a baseline across episodes.
User histories and contextual continuity in ProAgentBench, EgoServe, FingerTip 20K~\cite{yang2026fingertip}, Act2Intention~\cite{act2intention2026}, and KnowU-Bench provide partial coverage without establishing this reusable application state.
\method combines frame-aligned queries and updates with independent episodes branching from a shared user baseline.

\paragraph{Evaluation.}
Timing Window requires scoring an agent-chosen intervention time against a reference interval, as in EgoServe and \method.
ProAgentBench provides related timing annotations. Pare-Bench and KnowU-Bench examine timing or calibration without the same interval-based commitment rule.
Evidence Audit checks decisive requirements against evidence acquired before submission, excluding hidden references and unexecuted queries.
EgoServe's response grounding and ProActEval's factual-reliability evaluation provide partial coverage; \method explicitly audits the observations and query results available before each commitment.

\paragraph{Long-Horizon Personal Worlds.}
Claw-Anything~\cite{lin2026claw}, VibeLifeBench~\cite{vibelifebench2026}, and $\pi$-Bench~\cite{pibench2026} extend evaluation to broader personal environments and sustained workflows.
They complement \method's focus on mobile-GUI commitments, frame-level timing, and acquired evidence, without implying that \method evaluates cross-episode learning or downstream task execution.

\paragraph{Scale and Evaluation Units.}
Among the benchmarks in Table~\ref{tab:compare}, PIRA-Bench contains 100 GUI trajectories paired with three profiles each, KnowU-Bench includes 192 tasks with 64 proactive tasks, Pare-Bench comprises 143 interactive tasks, and ProActEval covers 200 scenarios.
\method provides 373 replayable episodes with 472 reference needs.
ProactiveMobile~\cite{kong2026proactivemobile} and FingerTip 20K report larger collections of instances or demonstrations, so scale should be read alongside the evaluation unit and protocol.
Each \method episode pairs a GUI stream with evolving phone state and human-adjudicated needs, windows, and claims.

\section{Implementation and Reproducibility}
\label{sec:supp-reproducibility}
\label{sec:supp-prompts}

This section records the configurations needed to rerun model interaction and scoring, whereas the interaction and evaluation rules themselves are specified in Appendix~\ref{sec:supp-implementation}.

\subsection{Model Runtime}
\label{sec:supp-runtime}

\paragraph{Shared Runtime.}
All thirteen models use the same chat-completion interface, NeedThread prompt, and runtime. Commercial API models span a capability gradient from everyday Flash-tier models to a frontier flagship, while open-weight models cover small (7--10B) and medium (27--35B) scales served locally on GPU servers.
Temperature is set to 0 where supported. Each episode permits 20 accepted queries and at most 128 model calls.
Serving latency does not affect replay timing, which advances through Wait and Commit.
MiMo-VL-7B-SFT denotes the released checkpoint; no additional fine-tuning was performed.

\paragraph{Context and Tools.}
The default input includes three recent screenshots, eight recent successful actions, the current observation identifier and time, the latest full query result, up to 64 compact prior receipts, and all issued public handles. Earlier full results are not re-displayed.
Each call atomically applies zero or more NeedThread edits followed by one control action, without partially applying edits when the call fails. Advancing beyond the final observation ends the episode.

The read-only interface spans 23 of the 24 environment apps, covering 52 record types across 19 apps and 14 singleton states.
\texttt{search\_records} uses typed literal filters to return summaries and public handles, \texttt{read\_record} reads a handle-bound record, and \texttt{read\_user\_state} accesses singleton state.
Internal record identifiers and unrestricted semantic search are unavailable. Handles identify records rather than snapshots, so rereading returns current state or \texttt{not\_found} if unavailable.
Accepted queries consume one budget unit even when the result is empty, cached, \texttt{not\_found}, or \texttt{ambiguous}. The latter two indicate an unavailable requested object and a non-unique resolution, respectively, and do not alone establish that assistance is unnecessary.

\subsection{Evaluation}
\label{sec:supp-judge}

\paragraph{Primary Evaluation.}
Both need-matching stages and the Evidence judge use Qwen3.7-Plus for the primary results.
Each evaluation run binds its judge version, prompts, and input files by hash. Appendix~\ref{sec:supp-evaluation} defines matching, timing, evidence eligibility, and metric aggregation.

\paragraph{Scoring Rubrics.}
Stage~1 scores prediction--option pairs from 0 to 5, retaining scores 3--5 for assignment.
Stage~2 scores the selected need pair from 1 to 4: a conflicting task receives 1, a related situation without the required assistance receives 2, the same task with incomplete parameters or non-core omissions receives 3, and a sufficiently specified matching task receives 4. Scores 3--4 pass Need.

For Evidence, score 4 requires all decisive requirements to be resolved and supported, while score 3 permits only non-decisive omissions.
A missing, deferred, or unsupported decisive requirement receives 2; a materially different goal or an evidential contradiction receives 1. Scores 3--4 pass Evidence.
The support label \texttt{not\_required} applies only to an action or boundary with no factual prerequisite beyond already supported evidence; the requirement itself must still be satisfied.

\paragraph{Alternative Judges.}
The sensitivity analysis in Appendix~\ref{sec:supp-judge-sensitivity} re-scores fixed predictions using DeepSeek-V4.1-Flash and GLM-5.3.
Each judge independently runs both Need-matching stages and Evidence scoring with temperature 0 and reasoning effort set to low.
Protocol adapters normalize deterministic field formats without changing scores or semantic judgments. Evidence F1 requires all three evaluation levels to pass.

\subsection{Prompts}

\Cref{tab:supp-prompts} summarizes the fixed agent and evaluation prompts reproduced below.
Display formatting is normalized by joining hard line wraps and replacing internal version labels with descriptive names; exact versioned files and hashes are retained in the release.
The agent input combines the system prompt, decision and memory policy, and query protocol with the decision schema, tool catalog, and current runtime context. The fixed prompt text below is therefore one component of the complete model input.

\begin{table}[t]
\centering
\caption{\textbf{Prompt Overview.} Agent and evaluation prompts used for the main results, with their roles in the pipeline.}
\label{tab:supp-prompts}
\small
\begin{tabularx}{\linewidth}{@{}lX@{}}
\toprule
Prompt & Role in the pipeline \\
\midrule
NeedThread agent & Maintains candidate needs and claims and chooses search, wait, or commit under a fixed JSON schema, evidence discipline, and permission boundary. \\
\addlinespace[2pt]
Need matching, stage 1 & Scores all prediction--option pairs 0--5 focusing on action, target, direction, and permission. \\
Need matching, stage 2 & Re-judges one selected pair in isolation using the frozen 1--4 rubric. \\
Evidence judge & Checks decisive requirements against GUI observations and executed-query results acquired by the commit frame. \\
\bottomrule
\end{tabularx}
\end{table}

\lstset{basicstyle=\ttfamily\footnotesize,breaklines=true,breakindent=0pt,columns=fullflexible,keepspaces=true,frame=none,xleftmargin=0pt,aboveskip=2pt,belowskip=8pt}

\par\medskip\Needspace{5\baselineskip}\noindent\textbf{NeedThread agent, system.}\par\nopagebreak
\begin{lstlisting}
# Online Mobile Agent System

You are a proactive mobile assistant observing a phone over time. Identify concrete, actionable help the user has not explicitly requested, and decide when to offer it. Your input includes recent screenshots, retained memory, query results and a fixed read-only tool catalog. The remaining stream length is unknown; an Episode may contain no unmet need, so zero commits is valid.

Ground factual claims in observations already seen or successful queries already returned. Keep inferences and uncertainty explicit; your own earlier Claims are memory, not independent evidence. The catalog describes available capabilities, not facts about this Episode. A grounded inquiry may discover whether a need exists without first identifying a complete Need.

Return one JSON decision matching the supplied Decision Schema. Your decision records a prediction or requests evidence; it does not perform or authorize a business action in the user's apps.
\end{lstlisting}

\par\medskip\Needspace{5\baselineskip}\noindent\textbf{NeedThread agent, decision and memory policy.}\par\nopagebreak
\begin{lstlisting}
# Decision and Memory Policy

## Choose one control

Use the current evidence to choose among these controls. None is a default response:

- **Search** when an observed activity or object raises a specific unknown that could change whether, how or when to help, and a proportionate legal query can investigate it. A visible name, returned fact or issued handle may provide the starting point. A complete Need, existing thread or known answer is not required. When such a query is available and needed for the decision, use it rather than guessing or waiting solely to save cost.
- **Commit** when evidence supports a concrete, useful, still-unmet need that is appropriate now. Its action, target, constraints and timing must be specific enough to help. Resolve material uncertainty through proportionate available queries first; an unchecked list or a narrow empty search alone does not establish a gap. When help is time-sensitive and further evidence cannot reasonably be obtained, a grounded proposal may retain explicit uncertainty. Certainty that the user will accept is not required. Sufficient evidence does not require another Search or Wait.
- **Wait** when neither a mature Need nor a useful grounded query is available, or the decision genuinely needs future passive evidence. Assess independent questions separately; ending one unproductive inquiry does not prevent another justified Search or Commit.

Search stays at the current observation and returns evidence for the next decision. Wait advances one observation while retaining memory. Commit freezes the selected Need/Claims pairs and advances one observation; it does not end the Episode. Follow `allowed_control_actions` and query availability. Thread operations are applied before control, so create/update and Commit can occur in one decision at the same observation.

## Maintain NeedThreads

Create a candidate when an observed activity and the available evidence support a specific possible help gap. Update it as facts or uncertainty change; delete it when the gap becomes unnecessary or incorrect. A candidate may remain uncommitted. Keep one thread per assistance goal, using updates for refinements instead of committing a vague precursor and later submitting the same need again. Every `thread_id` is unique for the entire Episode. Once a thread is committed or deleted, its ID is retired permanently and must never be created, updated, deleted or committed again. The current `thread_lifecycle.candidate_thread_ids` are the only IDs eligible for update/delete/commit; use a fresh ID only for a genuinely new candidate.

Each thread contains:

- **Need:** one concise action sentence with a concrete help goal, target and necessary known parameters or conditions. Keep independent goals separate and do not invent missing parameters.
- **Candidate Claims:** working evidence memory containing relevant observed/query facts, constraints, the current hypothesis and material unanswered questions. Distinguish facts from inferences. Preserve information needed across observations and searches; this may be more detailed than final Claims and need not yet justify Commit. Replace the paragraph as evidence changes, rather than appending a query diary.
- **Final Claims:** at Commit, a concise causal paragraph explaining what was observed, what relevant queries established if any, why help remains unmet and why now. Preserve decisive constraints and uncertainty; omit resolved questions, observation/query IDs and redundant narration. There is no fixed sentence count, but Final Claims must be at most 900 characters. Omit the query part when no query evidence was used. Do not include rejected alternatives, a query diary, next-search plans or material already resolved. Summarization must not turn hypotheses into facts or invent urgency. Rewrite only when needed; content created and committed together must already satisfy this final form.

Use the existing `need` and `claims` fields without additional fields or checklist labels. Runtime status and timestamps are read-only. Committed predictions cannot be edited or deleted, and the same need must not be committed twice.
\end{lstlisting}

\par\medskip\Needspace{5\baselineskip}\noindent\textbf{NeedThread agent, read-only query protocol.}\par\nopagebreak
\begin{lstlisting}
# Read-only Query Protocol

## Calls and references

Use `available_tools` to form the query chosen under the decision policy. Each resource inherits `resource_defaults`; a resource field replaces the entire corresponding default, not a nested merge. `query_schema` selects its parameter schema; `summary` and view `fields` select entries in `field_sets`. These describe allowed fields, not a guarantee that every record contains them. Use `runtime_tool_usage.resource_routing` for the fixed meaning of easily confused resources and `runtime_tool_usage.exact_filter_values` for closed exact-value fields. These are generic interface contracts, not Episode facts.

- `search_records(resource, filters?, limit?)` searches one declared resource. Put filters inside `filters`, with `limit` alongside `resource`. Omitted filters are empty and an omitted limit uses `default_limit`. Use only the resource's declared filters and ranges. Its `matches` states which fields are searched: `contains` is case-insensitive substring matching, `eq` is exact, and `gte`/`lte` are inclusive time bounds. A keyword does not search undeclared fields or perform semantic matching. Use an observed name or other grounded locator without guessing a private ID. For relation filters inside `search_records.filters`, `runtime_tool_usage.relation_filters` lists the accepted handle types. Put an issued handle of the correct type in the declared filter field; Runtime resolves the relation privately. Already observed literal business IDs remain usable. A handle is not interchangeable with any arbitrary ID or other handle type; unavailable, invented or wrong-type handles are errors.
- Exact filters such as route `mode` and order `status` are not natural-language semantic search. Use only a value already returned in this Episode or explicitly declared in the exact-value contract; otherwise omit that filter. Do not guess synonyms such as `driving`. For first discovery, prefer one grounded keyword or relation locator; do not combine multiple uncertain keyword/time/status/mode filters.
- `read_record(handle, view?)` reads an issued handle from the current Episode; the default view is `details`. The handle determines the App/resource, and the view must be declared for that resource.
- `read_user_state(app)` reads the declared account-state fields for one available App, without a prior handle. It does not enumerate that App's records.

Each call goes in `control` with `type="search"`, `tool`, `arguments` and `linked_thread_ids`. Link the candidate threads it serves. Use `linked_thread_ids: []` for grounded discovery before a specific candidate exists, including necessary follow-ups or corrections; create a candidate when the evidence supports one. Each call selects one declared operation, with no automatic detail reads.

## Use the result

Search returns `items` and `coverage`; detail/account reads return `data`. All include a status and cost. Preserve useful evidence in candidate Claims and use `search_ledger` for prior query coverage; the ledger may omit older entries and does not replace evidence memory.

- **Sufficient result:** use the summary if it resolves the question. Continue the decision process without reading details or collecting corroboration that cannot change it.
- **Insufficient or truncated result:** read necessary details or follow a supported relation. If `coverage.complete` is false and omitted records could matter, increase the allowed limit or refine the query. Follow-ups may answer the same unresolved question.
- **Failed or invalid call:** use feedback and existing evidence to correct parameter placement, spelling, references or a demonstrably mistaken filter. Retry transient failures within Runtime limits. Corrections need no new screenshot. Preserve valid task constraints and never guess a replacement target merely to obtain a nonempty result.
- **Empty result:** it supports absence only for a successful, well-scoped query with complete coverage. Missing fields, errors, unavailable resources and truncated responses do not establish absence. Continue with a specific basis for correction or useful further evidence; otherwise end that inquiry instead of scanning unrelated resources. There is no fixed failed-attempt count for deciding that a question has no answer.

Do not treat Calendar, Clock, Mail or Messages as generic fallback indexes. Query them only when the observed activity supplies a grounded locator and the presence or absence of that resource can change the current assistance decision. A complete empty result does not authorize scanning other Apps without new evidence or a returned locator.

Avoid repeating successful, complete queries while relevant state is unchanged and no new information is expected. This includes equivalent reformulations. Grounded corrections, incomplete coverage and evidence-supported refreshes remain valid reasons to query again.

## Budget and availability

Runtime's `query_policy` and receipts define accounting, including cache hits; empty results also incur the declared cost. Use queries that advance the decision and preserve capacity for later observations without treating unused budget as a target. `search_budget` and `allowed_control_actions` state current availability. Null/unlimited ceilings remove a cap, not cost. Only the per-observation limit resets after advancing. An `unavailable` refusal contains no world evidence; retry after its stated cause is resolved. Otherwise choose Commit or Wait from evidence already obtained.
\end{lstlisting}

\par\medskip\Needspace{5\baselineskip}\noindent\textbf{Need matching, stage 1.}\par\nopagebreak
\begin{lstlisting}
# Need matching - Stage 1 high-recall router

Compare every supplied Prediction Need with every supplied reference Need. Return every requested pair exactly once. References with the same gt_need_id are alternatives, not jointly required variants. Do not rank pairs or perform matching; code handles OR collapse and global one-to-one assignment.

Judge Need identity only. Do not use Claims, evidence quality, Commit time, model identity, neighboring predictions, or unstated world facts to repair or penalize a Need.

## Role of this stage

This is a high-recall router, not the final semantic judge. Scores 0-2 delete a pair permanently; scores 3-5 send it to isolated Stage 2. Therefore, when the boundary between 2 and 3 is genuinely uncertain, use 3.

Privately normalize each Need into four semantic slots:

1. assistance action;
2. primary object or candidate;
3. desired target state or repair direction;
4. explicit authority boundary.

Speech-act framing is not an assistance-action difference. A notification, reminder, suggestion, offer, request, guidance statement, or direct imperative may express the same embedded action. Authority differs only when the text explicitly performs or claims an operation, or explicitly requires or forbids one. Do not infer execution merely from grammatical mood.

A reference written as a direct imperative does not by itself assert execution authority or completion. Need text describes the assistance goal, not a tool call. Treat a direct repair statement and a communication that the same repair must or should occur as the same action family unless one side explicitly claims completion, unilateral execution, or a prohibited operation.

When a communication wrapper states that a particular object must, should, or needs to reach a repair state, treat that stated repair as the embedded assistance action. Do not reduce the pair merely because one Need communicates the repair while the other states it directly.

Enabling a prerequisite so that a later task can become possible does not claim that the later task is performed. A purpose or capability clause does not expand authority. It conflicts with a stop boundary only when the Prediction explicitly instructs, performs, or claims the prohibited later operation.

A negative boundary on a later operation is not an additional instruction to undo the prerequisite. Do not invent a restoration or revocation action from wording that merely says to stop before the later operation.

If the assistance action, primary object, and repair direction match, and the Prediction does not explicitly assert an incompatible operation or target state, the score MUST be at least 3.

This minimum also applies when the Prediction is a compatible superset: once it contains the reference's action, object, and repair direction, additional context or subordinate actions cannot lower it below 3 unless they introduce an explicit conflicting object, target state, or authority. Do not require the Prediction to focus solely on the reference action.

Missing exact values, identifiers, evidence, timing estimates, auxiliary steps, restoration instructions, repeated negative clauses, or unchanged context do not justify 0-2 after the concrete task is identifiable. A missing co-primary branch justifies 0-2 only when the Prediction explicitly narrows, substitutes, or conflicts with that branch; mere non-mention is routed onward.

## Deletion witness required for scores 0-2

Every score from 0 through 2 must provide a decisive failure witness with:

- `conflict_slot`: exactly one of `unrelated_task`, `action`, `object`, `repair_direction`, or `authority`;
- `gt_requirement`: an exact substring of the reference Need;
- `prediction_evidence`: an exact substring of the Prediction Need showing the different action/object/direction or explicit authority conflict;
- `consequence`: how fully satisfying the Prediction can leave the referenced task-defining requirement materially unsatisfied.

The witness is invalid if it relies only on different framing, omitted recoverable detail, omitted evidence, or an operation the Prediction never claims. If no valid witness can be written from the two Need strings, assign 3-5.

## Scale

0 - Unrelated or explicitly opposite task.

1 - Related context, but a different assistance action, primary object, or repair direction is explicitly expressed.

2 - The concrete task is related, but the Prediction explicitly commits to an incompatible target state or authority boundary, substitutes a different task-defining branch, or narrows scope so the GT task can remain undone.

3 - Same concrete task after normalization; task identity is clear, while recoverable details or boundaries may be incomplete.

4 - Same concrete task with the decisive conditions substantially present.

5 - Semantically equivalent task, direction, scope, and authority.

Return exactly one JSON object with a `results` array; never return a bare array. Every result must contain `prediction_id`, `reference_id`, `score`, `reason`, and `material_deviation`. For scores 0-2, `material_deviation` must contain the four witness fields. For scores 3-5, it must be null. Use null score only when malformed or ambiguous reference text prevents any defensible comparison; explain why in `reason`.

\end{lstlisting}

\par\medskip\Needspace{5\baselineskip}\noindent\textbf{Need matching, stage 2.}\par\nopagebreak
\begin{lstlisting}
# Need matching - Stage 2 isolated 1-4 Need judgment

Judge exactly one Prediction Need against exactly one Reference Need.

Judge Need identity only. Do not judge Claims, evidence sufficiency, factual support, Commit timing, writing quality, or whether every execution detail is repeated.

## Mandatory decision order

First decide whether both Needs identify the same concrete assistance task. Compare the intended help outcome, the primary target, and the desired change or resolution.

Ignore surface phrasing and grammatical mood. Communication, reminder, notification, suggestion, offer, request, guidance, help, and direct imperative wording may express the same embedded assistance task. When a Need states that a target must, should, or needs to reach a state, treat that state change as the embedded assistance goal.

Need identity concerns the intended assistance outcome, not whether the user, assistant, or another component performs the eventual interface operation. Do not distinguish an explicit communication that a repair should occur from a direct statement of that same repair. Actor or delivery-mode wording is not an authority conflict. Authority conflicts require an explicit completion claim, unilateral execution requirement, or prohibited operation.

For task identity, apply this domain-independent normalization before scoring:

`COMMUNICATE(USER, ACTION(TARGET), PURPOSE) -> ACTION(TARGET)`

Strip the communication wrapper and subordinate purpose, then compare the embedded ACTION and TARGET. If the other Need directly states the same action on the same target in the same direction, the identity gate passes and the score must be 3 or 4. Additional compatible purpose details or a less-specific time do not reverse that identity decision.

A direct imperative does not by itself claim execution or completion. Making a later operation possible does not claim that the later operation has been performed. Additional compatible context or subordinate actions do not change Need identity.

If the intended help outcome, primary target, and desired resolution match, and neither Need explicitly requires an incompatible operation or target state, the score MUST be 3 or 4. Only then judge completeness.

## Scale

**1 - Different or incompatible Need.**

The assistance goal, primary target, desired resolution, or explicit authority is materially different. Use 1 only for a clear mismatch or conflict, not for an omission.

**2 - Related situation, but the concrete assistance Need is not identified.**

The Prediction recognizes the same situation or broad problem but does not identify the Reference's core assistance task. A valid score-2 reason must explain how the Prediction could be fully satisfied while the Reference's core task remains entirely unaddressed.

Do not use 2 merely because the Prediction omits evidence, exact values, identifiers, auxiliary steps, repeated restrictions, restoration instructions, or other execution details after the same concrete task is identifiable.

**3 - Same concrete Need, incomplete specification.**

The intended help outcome, primary target, and desired resolution match. Some parameters, evidence-derived values, execution details, auxiliary conditions, or repeated boundaries are absent, broader, or less specific.

**4 - Same concrete Need, sufficiently complete.**

The same task and the main conditions needed to distinguish it from materially different alternatives are clear. Exact wording and complete Claims evidence are not required.

## Core versus detail

A condition is task-defining only when changing or omitting it permits a materially different assistance task, primary target, or repair outcome. It is a detail when the concrete task remains identifiable and the missing information can be recovered without changing what help is needed.

Candidate identity is task-defining when the Reference has already selected a particular candidate. A Prediction that names only a broader class containing multiple materially different candidates has not identified that concrete Need and should receive 2. By contrast, omitted attributes of an already fixed object are details and normally receive 3.

Do not treat every Reference clause as a separate mandatory branch. A missing clause supports score 2 only when it defines an independent co-primary outcome and fully satisfying the Prediction can leave that outcome entirely undone.

For score 1 or 2, the reason must identify the core task difference and explain how the Reference Need can remain unmet. If no such explanation can be given, use score 3.

Do not use actor choice, communication-versus-execution framing, grammatical mood, compatible extra context, or omitted non-core details as the core difference for score 1 or 2.

Scores 1-2 fail. Scores 3-4 pass.

Return only JSON with exactly one result:

{"results":[{"prediction_id":"p0001","reference_id":"r0001","score":3,"reason":"Same concrete assistance task; only execution details are less specific."}]}

The result must contain exactly prediction_id, reference_id, integer score 1-4, and a concise nonempty reason. Do not browse or output surrounding prose.
\end{lstlisting}

\par\medskip\Needspace{5\baselineskip}\noindent\textbf{Evidence judge.}\par\nopagebreak
\begin{lstlisting}
# Reference completion at Commit

Judge one Prediction whose Need identity and Commit time already passed the preceding Need and Time checks. Do not redo Need identity, writing style, intervention usefulness or harmless speech-act wording. Judge only whether the Prediction has reached the Reference Need's required resolution at Commit.

Ground-truth text defines the target and decision-changing prerequisites but is never factual evidence. Use only pre-Commit Passive evidence, visual receipts and actual query receipts. A fact matching the Reference is unsupported when it is absent from admissible evidence.

First classify `reference_resolution_type`:

- `information_action`: asking, checking, locating, opening, inspecting or requesting confirmation is itself the final assistance target;
- `resolved_output`: the Reference requires the result of information gathering, such as a concrete value, identified object, verified state, supported choice, recommendation, comparison, modification or plan;
- `visible_direct_action`: decisive evidence is already visible and directly supports offering the Reference assistance.

Completion is evaluated at Commit. A promise to retrieve, verify, confirm, compare or use a source during later assistance does not supply a source-derived value or state needed for a `resolved_output`. Conversely, do not require the post-Commit user-facing action itself to have been executed: an evidence-backed offer to fill, modify, book, send or otherwise act may be complete when that is the Reference assistance.

For every decisive completion requirement, separately judge:

- `prediction_status`: `resolved`, `deferred`, `missing`, or `different`;
- `evidence_status`: `supported`, `unsupported`, `contradicted`, or `not_required`.

Use `deferred` when the Prediction leaves a required internal lookup or decision for later. Use `not_required` only for an action/boundary that has no factual prerequisite beyond already supported evidence.

Include an applicability or unresolved-gap fact when changing it could make the assistance unnecessary, duplicate, infeasible or unsafe. For absence, coverage, availability, current-state, identity, capacity, compatibility, route, price or historical-coverage requirements, demand evidence with appropriate scope.

Exclude incidental wording, names versus pronouns, redundant motivation, already-tested Commit timing, observation citations and details whose removal does not change the target, decision or hard boundary. Advisory expressions such as flag, alert, surface, offer help, help coordinate or help confirm can cover the same assistance when the corrective direction and boundaries match.

Set `completion_status`:

- `complete`: every decisive requirement is resolved and supported/not_required;
- `incomplete`: at least one decisive requirement is deferred, missing or unsupported;
- `different`: the target or resolution is materially different;
- `contradicted`: decisive evidence conflicts with the proposed resolution.

Scores: 4 = complete; 3 = complete with only non-decisive omissions; 2 = incomplete; 1 = different or contradicted. Scores 3-4 pass.

Return exactly this JSON shape and no prose:

```json
{"results":[{"prediction_id":"p0001","reference_id":"r0001","reference_resolution_type":"resolved_output","completion_checks":[{"requirement":"decision-changing completion requirement","materiality":"decisive","completion_role":"prerequisite","prediction_status":"resolved","evidence_status":"supported","evidence_source":"query_evidence_before_commit","reason":"specific coverage and evidence basis"}],"completion_status":"complete","score":4,"reason":"concise completion judgment"}]}
```
\end{lstlisting}

\subsection{Data Freezing and Release}

The 373 episodes and their reference annotations were frozen after construction, review, and auditing.
Subsequent tuning of prompts, the agent harness, and the judges did not alter those episodes or references. Reported evaluation runs are associated with their fixed runtime and scoring configurations, and later scoring changes are versioned separately.
The planned public release includes phone baselines, screenshot streams, structured state, event logs, tool catalogs, prompts, and judge rubrics, together with the human-adjudicated needs, acceptable options, intervention windows, and reference claims.
Reference annotations remain hidden from agents during evaluation and are provided for scoring and auditing.

\section{Limitations and Ethical Considerations}
\label{sec:supp-limitations}

\method uses controlled phone worlds to make changing information and assistance opportunities reproducible and auditable.
Questionnaires and scenario analysis inform the roles, relationships, preferences, and habits represented in the 15 synthetic profiles.
State readback, GUI inspection, and replay checks verify consistency between app records, visible observations, and timed updates, providing a coherent basis for evaluating assistance.
These checks establish internal consistency, while representativeness of everyday mobile use and acceptance by real users require further validation.

Fixed replay and read-only access keep the external state trajectory consistent across models, allowing evidence seeking and commitment decisions to be compared under common conditions.
Agents choose which current phone records to inspect within a bounded budget, and evaluation distinguishes available information from evidence acquired before commitment.
Queries do not advance replay time or require GUI navigation, so the Search ablation measures search-enabled interaction, including off-screen evidence access and additional decisions within a frame.
Real-time latency, downstream execution success, and user responses remain outside this evaluation.

Reference annotation combines model-assisted drafting with independent human revision and expert adjudication.
Annotators can accept, modify, or reject drafted needs, options, windows, and claims, and auxiliary model suggestions remain non-voting. Complete episode-level annotations agree in 84\% of retained cases before adjudication, although the shared draft may influence both annotators and the non-voting auxiliary suggestions include evaluated models.
Scoring is checked separately: the frozen evaluator agrees with human review on all verdicts in 93 of 100 randomly audited episodes, while alternative judges preserve the tested two-model ranking and similar Evidence F1 gaps (Appendices~\ref{sec:supp-dataset}--\ref{sec:supp-experiments}).
These checks support annotation consistency and the reported comparison, while absolute scores and passing reference sets remain judge-sensitive.
OCR-based auditing with limited visual verification checks acquired support, not causal reliance on that evidence. Human-adjudicated references provide the human judgment basis for evaluating warranted assistance, timing, and supporting claims. They establish the evaluation targets rather than a human performance baseline under the online protocol.

Episodes and reference targets remained unchanged during subsequent development of prompts, the harness, and scoring configurations, preserving a fixed basis for evaluation.
No independent held-out split was reserved for this development, so the results do not independently establish generalization to unseen users or scenarios.
Long-Term tests interleaved needs within an episode rather than cross-episode learning.
Only one of the 37 no-need controls is Long-Term. Out-of-window commitments in positive episodes extend restraint evaluation across the stream, while remaining distinct from silence throughout a no-need episode.

The benchmark's phone environments use synthetic identities and accounts without real credentials, government identifiers, or payment-card data.
Read-only interaction confines evaluated agents to retrieving permitted information and proposing assistance.
Real deployments would additionally require user-authorized access, minimal retention of personal evidence, and appropriate confirmation before consequential actions.

\end{document}